\documentclass[11pt,a4paper,onecolumn]{personalarxiv}
\usepackage{mathtools,bm,multirow,array}
\setcitestyle{numbers,sort&compress}
\usepackage{algorithm}
\usepackage[noend]{algpseudocode}
\theoremstyle{plain}

\newtheorem{proposition}{Proposition}

\theoremstyle{definition}

\theoremstyle{remark}

\usepackage{pifont}
\usepackage{subcaption}
\usepackage{wrapfig}
\usepackage{tikz}
\usetikzlibrary{arrows.meta,positioning,calc,decorations.pathreplacing,shapes.geometric}
\usepackage{pgfplots}
\pgfplotsset{compat=1.17}
\usepgfplotslibrary{groupplots}
\setlist{nosep,leftmargin=*}
\usepackage[capitalise,noabbrev]{cleveref}
\crefname{designrule}{Rule}{Rules}
\Crefname{designrule}{Rule}{Rules}
\definecolor{cdblue}{HTML}{2A78D6}
\definecolor{cdorange}{HTML}{EB6834}
\definecolor{cdgreen}{HTML}{1BAF7A}
\definecolor{cdgray}{HTML}{8A8984}
\definecolor{cdink}{HTML}{52514E}
\definecolor{cdpurple}{HTML}{8E5BC9}
\definecolor{cdred}{HTML}{C8364A}
\newcommand{\E}{\mathbb{E}}
\newcommand{\KL}{\mathrm{KL}}
\newcommand{\xhat}{\hat{x}}
\newcommand{\xbar}{\bar{x}}
\newcommand{\snap}[1]{{\fontsize{7.4}{8.6}\selectfont\raggedright #1}}

\newcommand{\bef}[1]{{\footnotesize\textcolor{black!45}{#1}}}
\newcommand{\lk}[1]{{\setlength{\fboxsep}{1.6pt}\colorbox{cdblue}{\footnotesize\strut\textcolor{white}{\textbf{#1}}}}}
\newcommand{\nlk}[1]{{\setlength{\fboxsep}{1.6pt}\colorbox{white}{\footnotesize\strut #1}}}

\newcommand{\fin}[1]{\textcolor{cdblue}{\textbf{#1}}}
\newcommand{\ppl}[2]{#1\,{\scriptsize@#2}}

\usepackage{placeins}

\def\Flocknat{(-4.600,0.0000) (-4.550,0.0023) (-4.500,0.0023) (-4.450,0.0068) (-4.400,0.0091) (-4.350,0.0114) (-4.300,0.0160) (-4.250,0.0205) (-4.200,0.0274) (-4.150,0.0297) (-4.100,0.0320) (-4.050,0.0365) (-4.000,0.0411) (-3.950,0.0525) (-3.900,0.0594) (-3.850,0.0594) (-3.800,0.0639) (-3.750,0.0708) (-3.700,0.0776) (-3.650,0.0913) (-3.600,0.1027) (-3.550,0.1096) (-3.500,0.1233) (-3.450,0.1575) (-3.400,0.1621) (-3.350,0.1781) (-3.300,0.1986) (-3.250,0.2055) (-3.200,0.2237) (-3.150,0.2443) (-3.100,0.2534) (-3.050,0.2831) (-3.000,0.3082) (-2.950,0.3333) (-2.900,0.3562) (-2.850,0.3790) (-2.800,0.4132) (-2.750,0.4338) (-2.700,0.4612) (-2.650,0.4909) (-2.600,0.5251) (-2.550,0.5548) (-2.500,0.5913) (-2.450,0.6210) (-2.400,0.6735) (-2.350,0.7032) (-2.300,0.7374) (-2.250,0.7511) (-2.200,0.7808) (-2.150,0.8151) (-2.100,0.8356) (-2.050,0.8721) (-2.000,0.8881) (-1.950,0.9155) (-1.900,0.9384) (-1.850,0.9566) (-1.800,0.9658) (-1.750,0.9726) (-1.700,0.9772) (-1.650,0.9840) (-1.600,0.9863)}
\def\Fmednat{-2.64}
\def\Flockroll{(-4.600,0.0022) (-4.550,0.0045) (-4.500,0.0045) (-4.450,0.0067) (-4.400,0.0089) (-4.350,0.0156) (-4.300,0.0179) (-4.250,0.0201) (-4.200,0.0268) (-4.150,0.0268) (-4.100,0.0268) (-4.050,0.0312) (-4.000,0.0357) (-3.950,0.0424) (-3.900,0.0536) (-3.850,0.0536) (-3.800,0.0580) (-3.750,0.0647) (-3.700,0.0647) (-3.650,0.0781) (-3.600,0.0848) (-3.550,0.0938) (-3.500,0.0982) (-3.450,0.1161) (-3.400,0.1317) (-3.350,0.1451) (-3.300,0.1518) (-3.250,0.1674) (-3.200,0.1853) (-3.150,0.2165) (-3.100,0.2366) (-3.050,0.2723) (-3.000,0.3036) (-2.950,0.3237) (-2.900,0.3594) (-2.850,0.3929) (-2.800,0.4040) (-2.750,0.4263) (-2.700,0.4933) (-2.650,0.5335) (-2.600,0.5692) (-2.550,0.6272) (-2.500,0.6875) (-2.450,0.7277) (-2.400,0.7679) (-2.350,0.7924) (-2.300,0.8259) (-2.250,0.8460) (-2.200,0.8616) (-2.150,0.8705) (-2.100,0.9018) (-2.050,0.9241) (-2.000,0.9330) (-1.950,0.9464) (-1.900,0.9576) (-1.850,0.9688) (-1.800,0.9732) (-1.750,0.9799) (-1.700,0.9866) (-1.650,0.9888) (-1.600,0.9911)}
\def\Fmedroll{-2.69}
\def\Flockext{(-4.600,0.0040) (-4.550,0.0080) (-4.500,0.0120) (-4.450,0.0140) (-4.400,0.0160) (-4.350,0.0200) (-4.300,0.0240) (-4.250,0.0240) (-4.200,0.0240) (-4.150,0.0240) (-4.100,0.0240) (-4.050,0.0281) (-4.000,0.0321) (-3.950,0.0321) (-3.900,0.0361) (-3.850,0.0361) (-3.800,0.0361) (-3.750,0.0441) (-3.700,0.0501) (-3.650,0.0661) (-3.600,0.0802) (-3.550,0.0982) (-3.500,0.1543) (-3.450,0.2204) (-3.400,0.2806) (-3.350,0.3607) (-3.300,0.4509) (-3.250,0.5451) (-3.200,0.6032) (-3.150,0.6994) (-3.100,0.7595) (-3.050,0.7916) (-3.000,0.8437) (-2.950,0.8557) (-2.900,0.8778) (-2.850,0.8858) (-2.800,0.8878) (-2.750,0.8958) (-2.700,0.9038) (-2.650,0.9098) (-2.600,0.9178) (-2.550,0.9279) (-2.500,0.9439) (-2.450,0.9499) (-2.400,0.9559) (-2.350,0.9639) (-2.300,0.9719) (-2.250,0.9760) (-2.200,0.9760) (-2.150,0.9760) (-2.100,0.9820) (-2.050,0.9820) (-2.000,0.9860) (-1.950,0.9900) (-1.900,0.9900) (-1.850,0.9900) (-1.800,0.9940) (-1.750,0.9980) (-1.700,0.9980) (-1.650,0.9980) (-1.600,0.9980)}
\def\Fmedext{-3.28}
\def\reconreal{(-5.000,0.0657) (-4.900,0.0665) (-4.800,0.0681) (-4.700,0.0697) (-4.600,0.0710) (-4.500,0.0724) (-4.400,0.0744) (-4.300,0.0764) (-4.200,0.0788) (-4.100,0.0819) (-4.000,0.0850) (-3.900,0.0894) (-3.800,0.0941) (-3.700,0.1000) (-3.600,0.1067) (-3.500,0.1154) (-3.400,0.1248) (-3.300,0.1365) (-3.200,0.1524) (-3.100,0.1719) (-3.000,0.1945) (-2.900,0.2289) (-2.800,0.2730) (-2.700,0.3259) (-2.600,0.3916) (-2.500,0.4682) (-2.400,0.5503) (-2.300,0.6323) (-2.200,0.7087) (-2.100,0.7787) (-2.000,0.8347) (-1.900,0.8820) (-1.800,0.9194) (-1.700,0.9480) (-1.600,0.9678) (-1.500,0.9808) (-1.400,0.9896)}
\def\reconnat{(-5.000,0.0673) (-4.900,0.0682) (-4.800,0.0693) (-4.700,0.0701) (-4.600,0.0715) (-4.500,0.0734) (-4.400,0.0759) (-4.300,0.0787) (-4.200,0.0813) (-4.100,0.0839) (-4.000,0.0879) (-3.900,0.0914) (-3.800,0.0972) (-3.700,0.1028) (-3.600,0.1104) (-3.500,0.1194) (-3.400,0.1292) (-3.300,0.1412) (-3.200,0.1575) (-3.100,0.1801) (-3.000,0.2073) (-2.900,0.2405) (-2.800,0.2797) (-2.700,0.3302) (-2.600,0.3852) (-2.500,0.4478) (-2.400,0.5150) (-2.300,0.5848) (-2.200,0.6517) (-2.100,0.7141) (-2.000,0.7734) (-1.900,0.8283) (-1.800,0.8743) (-1.700,0.9137) (-1.600,0.9442) (-1.500,0.9651) (-1.400,0.9791)}
\def\reconroll{(-5.000,0.0670) (-4.900,0.0681) (-4.800,0.0694) (-4.700,0.0704) (-4.600,0.0717) (-4.500,0.0737) (-4.400,0.0760) (-4.300,0.0781) (-4.200,0.0805) (-4.100,0.0831) (-4.000,0.0871) (-3.900,0.0906) (-3.800,0.0958) (-3.700,0.1021) (-3.600,0.1098) (-3.500,0.1200) (-3.400,0.1324) (-3.300,0.1467) (-3.200,0.1664) (-3.100,0.1936) (-3.000,0.2273) (-2.900,0.2673) (-2.800,0.3178) (-2.700,0.3784) (-2.600,0.4484) (-2.500,0.5248) (-2.400,0.6003) (-2.300,0.6743) (-2.200,0.7415) (-2.100,0.7975) (-2.000,0.8441) (-1.900,0.8842) (-1.800,0.9192) (-1.700,0.9447) (-1.600,0.9653) (-1.500,0.9784) (-1.400,0.9867)}
\def\reconours{(-5.000,0.0585) (-4.900,0.0598) (-4.800,0.0610) (-4.700,0.0623) (-4.600,0.0637) (-4.500,0.0653) (-4.400,0.0668) (-4.300,0.0689) (-4.200,0.0706) (-4.100,0.0736) (-4.000,0.0775) (-3.900,0.0815) (-3.800,0.0875) (-3.700,0.0948) (-3.600,0.1049) (-3.500,0.1212) (-3.400,0.1425) (-3.300,0.1675) (-3.200,0.2028) (-3.100,0.2489) (-3.000,0.3079) (-2.900,0.3735) (-2.800,0.4519) (-2.700,0.5355) (-2.600,0.6161) (-2.500,0.6913) (-2.400,0.7585) (-2.300,0.8156) (-2.200,0.8597) (-2.100,0.8950) (-2.000,0.9225) (-1.900,0.9435) (-1.800,0.9597) (-1.700,0.9734) (-1.600,0.9823) (-1.500,0.9893) (-1.400,0.9943)}
\def\confAours{(-3.637,0.1062) (-3.583,0.1129) (-3.529,0.1274) (-3.475,0.1417) (-3.421,0.1599) (-3.367,0.1846) (-3.314,0.2158) (-3.260,0.2556) (-3.206,0.3055) (-3.152,0.3632) (-3.098,0.4361) (-3.044,0.5152) (-2.990,0.5886) (-2.936,0.6613) (-2.882,0.7262) (-2.828,0.7813) (-2.774,0.8266) (-2.720,0.8630) (-2.666,0.8903) (-2.612,0.9111) (-2.558,0.9293) (-2.504,0.9436) (-2.450,0.9552) (-2.396,0.9644) (-2.342,0.9722) (-2.288,0.9777) (-2.234,0.9824) (-2.180,0.9866) (-2.126,0.9898) (-2.072,0.9924) (-2.018,0.9941) (-1.964,0.9956)}
\def\confBours{(-3.637,0.1083) (-3.583,0.1132) (-3.529,0.1190) (-3.475,0.1258) (-3.421,0.1349) (-3.367,0.1484) (-3.314,0.1646) (-3.260,0.1811) (-3.206,0.2030) (-3.152,0.2288) (-3.098,0.2571) (-3.044,0.2880) (-2.990,0.3251) (-2.936,0.3697) (-2.882,0.4130) (-2.828,0.4557) (-2.774,0.4973) (-2.720,0.5397) (-2.666,0.5854) (-2.612,0.6300) (-2.558,0.6718) (-2.504,0.7088) (-2.450,0.7457) (-2.396,0.7794) (-2.342,0.8078) (-2.288,0.8328) (-2.234,0.8544) (-2.180,0.8738) (-2.126,0.8918) (-2.072,0.9080) (-2.018,0.9218) (-1.964,0.9337)}
\def\confAnat{(-4.202,0.0803) (-3.900,0.0918) (-3.723,0.1031) (-3.595,0.1148) (-3.496,0.1256) (-3.414,0.1379) (-3.344,0.1517) (-3.283,0.1648) (-3.228,0.1782) (-3.179,0.1927) (-3.134,0.2073) (-3.093,0.2214) (-3.054,0.2355) (-3.018,0.2499) (-2.984,0.2640) (-2.952,0.2782) (-2.922,0.2925) (-2.893,0.3071) (-2.865,0.3222) (-2.839,0.3375) (-2.813,0.3524) (-2.788,0.3671) (-2.764,0.3819) (-2.741,0.3968) (-2.719,0.4114) (-2.697,0.4256) (-2.675,0.4396) (-2.654,0.4534) (-2.634,0.4671) (-2.613,0.4806) (-2.593,0.4939) (-2.574,0.5069) (-2.555,0.5193) (-2.536,0.5316) (-2.517,0.5435) (-2.498,0.5552) (-2.480,0.5669) (-2.461,0.5786) (-2.443,0.5900) (-2.424,0.6012) (-2.406,0.6125) (-2.388,0.6236) (-2.370,0.6348) (-2.351,0.6461) (-2.332,0.6575) (-2.314,0.6687) (-2.295,0.6799) (-2.275,0.6910) (-2.256,0.7023) (-2.236,0.7134) (-2.215,0.7247) (-2.194,0.7360) (-2.172,0.7475) (-2.150,0.7593) (-2.126,0.7715) (-2.101,0.7840) (-2.074,0.7972) (-2.044,0.8109) (-2.012,0.8255) (-1.976,0.8416) (-1.933,0.8596) (-1.878,0.8805) (-1.797,0.9084)}
\def\confBnat{(-4.202,0.0801) (-3.900,0.0914) (-3.723,0.1021) (-3.595,0.1142) (-3.496,0.1279) (-3.414,0.1406) (-3.344,0.1533) (-3.283,0.1650) (-3.228,0.1768) (-3.179,0.1892) (-3.134,0.2023) (-3.093,0.2152) (-3.054,0.2274) (-3.018,0.2394) (-2.984,0.2520) (-2.952,0.2667) (-2.922,0.2802) (-2.893,0.2939) (-2.865,0.3072) (-2.839,0.3213) (-2.813,0.3358) (-2.788,0.3498) (-2.764,0.3640) (-2.741,0.3781) (-2.719,0.3918) (-2.697,0.4055) (-2.675,0.4189) (-2.654,0.4329) (-2.634,0.4463) (-2.613,0.4590) (-2.593,0.4723) (-2.574,0.4854) (-2.555,0.4982) (-2.536,0.5118) (-2.517,0.5252) (-2.498,0.5379) (-2.480,0.5511) (-2.461,0.5628) (-2.443,0.5747) (-2.424,0.5865) (-2.406,0.5986) (-2.388,0.6107) (-2.370,0.6229) (-2.351,0.6361) (-2.332,0.6493) (-2.314,0.6627) (-2.295,0.6754) (-2.275,0.6879) (-2.256,0.7005) (-2.236,0.7128) (-2.215,0.7257) (-2.194,0.7380) (-2.172,0.7502) (-2.150,0.7627) (-2.126,0.7758) (-2.101,0.7888) (-2.074,0.8023) (-2.044,0.8163) (-2.012,0.8323) (-1.976,0.8487) (-1.933,0.8663) (-1.878,0.8868) (-1.797,0.9134)}
\def\confAroll{(-4.202,0.0802) (-3.900,0.0921) (-3.723,0.1041) (-3.595,0.1158) (-3.496,0.1289) (-3.414,0.1441) (-3.344,0.1598) (-3.283,0.1757) (-3.228,0.1941) (-3.179,0.2130) (-3.134,0.2321) (-3.093,0.2529) (-3.054,0.2704) (-3.018,0.2939) (-2.984,0.3156) (-2.952,0.3350) (-2.922,0.3559) (-2.893,0.3769) (-2.865,0.4002) (-2.839,0.4221) (-2.813,0.4423) (-2.788,0.4629) (-2.764,0.4799) (-2.741,0.4951) (-2.719,0.5113) (-2.697,0.5262) (-2.675,0.5403) (-2.654,0.5582) (-2.634,0.5742) (-2.613,0.5876) (-2.593,0.6013) (-2.574,0.6128) (-2.555,0.6245) (-2.536,0.6373) (-2.517,0.6499) (-2.498,0.6600) (-2.480,0.6708) (-2.461,0.6832) (-2.443,0.6945) (-2.424,0.7042) (-2.406,0.7136) (-2.388,0.7220) (-2.370,0.7316) (-2.351,0.7402) (-2.332,0.7489) (-2.314,0.7569) (-2.295,0.7651) (-2.275,0.7737) (-2.256,0.7823) (-2.236,0.7901) (-2.215,0.7986) (-2.194,0.8071) (-2.172,0.8154) (-2.150,0.8246) (-2.126,0.8331) (-2.101,0.8420) (-2.074,0.8513) (-2.044,0.8612) (-2.012,0.8718) (-1.976,0.8833) (-1.933,0.8964) (-1.878,0.9117) (-1.797,0.9317)}
\def\confBroll{(-4.202,0.0801) (-3.900,0.0913) (-3.723,0.1012) (-3.595,0.1110) (-3.496,0.1212) (-3.414,0.1339) (-3.344,0.1476) (-3.283,0.1612) (-3.228,0.1747) (-3.179,0.1886) (-3.134,0.2035) (-3.093,0.2180) (-3.054,0.2329) (-3.018,0.2470) (-2.984,0.2655) (-2.952,0.2791) (-2.922,0.2918) (-2.893,0.3060) (-2.865,0.3211) (-2.839,0.3378) (-2.813,0.3539) (-2.788,0.3715) (-2.764,0.3892) (-2.741,0.4063) (-2.719,0.4243) (-2.697,0.4389) (-2.675,0.4531) (-2.654,0.4679) (-2.634,0.4820) (-2.613,0.4955) (-2.593,0.5101) (-2.574,0.5239) (-2.555,0.5385) (-2.536,0.5527) (-2.517,0.5672) (-2.498,0.5817) (-2.480,0.5950) (-2.461,0.6069) (-2.443,0.6193) (-2.424,0.6323) (-2.406,0.6452) (-2.388,0.6582) (-2.370,0.6708) (-2.351,0.6837) (-2.332,0.6973) (-2.314,0.7106) (-2.295,0.7241) (-2.275,0.7372) (-2.256,0.7496) (-2.236,0.7616) (-2.215,0.7728) (-2.194,0.7838) (-2.172,0.7949) (-2.150,0.8064) (-2.126,0.8185) (-2.101,0.8301) (-2.074,0.8411) (-2.044,0.8530) (-2.012,0.8657) (-1.976,0.8795) (-1.933,0.8942) (-1.878,0.9112) (-1.797,0.9343)}

\def\splitnatnosc{(4.3191,134.52)}
\def\splitTnosc{(4.3191,134.52) (4.2815,112.79) (4.2463,99.24) (4.2091,88.56) (4.1674,77.92) (4.0748,61.99)}
\def\splitAnosc{(4.3294,142.86) (4.3297,143.59) (4.3214,135.30) (4.3047,116.99)}
\def\splitBnosc{(4.2805,88.63) (4.2517,67.24) (4.1955,46.12) (4.1099,30.79)}
\def\splitABnosc{(4.2243,55.89) (4.1264,38.23)}
\def\splitnatflm{(4.2866,87.12)}
\def\splitTflm{(4.2866,87.12) (4.2360,74.76) (4.1839,64.81) (4.1388,59.05) (4.0940,55.29) (3.9891,47.76)}
\def\splitAflm{(4.3055,89.56) (4.3034,86.78) (4.2939,84.86) (4.2655,79.93)}
\def\splitBflm{(4.2249,62.13) (4.1867,49.47) (4.1331,39.65) (4.0354,29.01)}
\def\splitABflm{(4.1486,42.98) (4.0511,32.96)}
\def\rhoJ{(-4.852,0.0022) (-4.664,0.0084) (-4.465,0.0214) (-4.277,0.0428) (-4.077,0.0805) (-3.889,0.1444) (-3.702,0.2603) (-3.502,0.4869) (-3.314,1.0014) (-3.115,2.0574) (-2.927,3.6924) (-2.727,5.6026) (-2.540,6.1020) (-2.352,5.9521) (-2.152,6.3427) (-1.964,9.8139) (-1.765,8.0060) (-1.577,8.6209) (-1.377,8.8107)}
\def\diagJ{(-4.664,0.4430) (-4.465,0.4040) (-4.277,0.3840) (-4.077,0.3930) (-3.889,0.3690) (-3.702,0.3460) (-3.502,0.2890) (-3.314,0.2020) (-3.115,0.1520) (-2.927,0.1200) (-2.727,0.1220) (-2.540,0.1730) (-2.352,0.2730) (-2.152,0.4550) (-1.964,0.5350) (-1.765,0.7670) (-1.577,0.9940) (-1.377,1.0000)}
\def\wcalls{(-7.425,0.0010) (-7.275,0.0000) (-7.125,0.0000) (-6.975,0.0000) (-6.825,0.0000) (-6.675,0.0000) (-6.525,0.0000) (-6.375,0.0000) (-6.225,0.0000) (-6.075,0.0000) (-5.925,0.0000) (-5.775,0.0000) (-5.625,0.0000) (-5.475,0.0000) (-5.325,0.0010) (-5.175,0.0000) (-5.025,0.0010) (-4.875,0.0010) (-4.725,0.0020) (-4.575,0.0029) (-4.425,0.0029) (-4.275,0.0049) (-4.125,0.0059) (-3.975,0.0098) (-3.825,0.0127) (-3.675,0.0176) (-3.525,0.0244) (-3.375,0.0342) (-3.225,0.0459) (-3.075,0.0605) (-2.925,0.0791) (-2.775,0.0977) (-2.625,0.1152) (-2.475,0.1270) (-2.325,0.1240) (-2.175,0.1055) (-2.025,0.0723) (-1.875,0.0361) (-1.725,0.0127) (-1.575,0.0020) (-1.425,0.0010)}
\def\wlocknat{(-7.425,0.0000) (-7.275,0.0000) (-7.125,0.0000) (-6.975,0.0000) (-6.825,0.0000) (-6.675,0.0000) (-6.525,0.0000) (-6.375,0.0000) (-6.225,0.0000) (-6.075,0.0000) (-5.925,0.0000) (-5.775,0.0000) (-5.625,0.0000) (-5.475,0.0000) (-5.325,0.0684) (-5.175,0.0000) (-5.025,0.0083) (-4.875,0.0025) (-4.725,0.0052) (-4.575,0.0073) (-4.425,0.0070) (-4.275,0.0122) (-4.125,0.0111) (-3.975,0.0208) (-3.825,0.0218) (-3.675,0.0275) (-3.525,0.0343) (-3.375,0.0367) (-3.225,0.0539) (-3.075,0.0697) (-2.925,0.0787) (-2.775,0.0834) (-2.625,0.0876) (-2.475,0.0946) (-2.325,0.0826) (-2.175,0.0691) (-2.025,0.0529) (-1.875,0.0330) (-1.725,0.0179) (-1.575,0.0064) (-1.425,0.0072)}
\def\wlockext{(-7.425,0.0000) (-7.275,0.0000) (-7.125,0.0000) (-6.975,0.0000) (-6.825,0.0000) (-6.675,0.0000) (-6.525,0.0000) (-6.375,0.0000) (-6.225,0.0000) (-6.075,0.0000) (-5.925,0.0000) (-5.775,0.0000) (-5.625,0.0000) (-5.475,0.0000) (-5.325,0.0278) (-5.175,0.0000) (-5.025,0.0113) (-4.875,0.0040) (-4.725,0.0051) (-4.575,0.0036) (-4.425,0.0031) (-4.275,0.0031) (-4.125,0.0047) (-3.975,0.0110) (-3.825,0.0317) (-3.675,0.1128) (-3.525,0.2281) (-3.375,0.2495) (-3.225,0.1403) (-3.075,0.0472) (-2.925,0.0400) (-2.775,0.0315) (-2.625,0.0219) (-2.475,0.0134) (-2.325,0.0075) (-2.175,0.0020) (-2.025,0.0003) (-1.875,0.0001) (-1.725,0.0000) (-1.575,0.0000) (-1.425,0.0000)}

\def\syncnlock{14}\def\synclama{-3.24}\def\synclamb{-3.20}

\def\morelmppl{(8,40.77066) (16,31.56887) (32,29.50055) (64,29.05386) (128,28.48544) (256,28.23313)}
\def\moreowtppl{(8,26.54388) (16,18.81530) (32,17.38021) (64,16.69532) (128,16.91978) (256,17.55681)}
\def\moreowtrep{(8,1.81233) (16,3.54929) (32,4.32786) (64,6.38582) (128,8.49963) (256,11.10584)}
\def\morelmreal{(16,7.8) (32,15.1) (64,13.0) (128,17.2) (256,14.6)}
\def\morelmrealt{(16,56.3) (32,62.0) (64,70.3) (128,76.0) (256,69.8)}

\newcommand{\snaprowsflow}{$-3.4$ & \snap{. \fin{the} . , the . \fin{,} the the . \fin{,} \dots} & \snap{. \fin{the} . , the . \fin{,} the the . \fin{,} \dots} \\
$-3.1$ & \snap{. \fin{the} . , a . \fin{,} the the . \fin{,} \dots} & \snap{. \fin{the} , , a . \fin{,} the the . \fin{,} \dots} \\
$-2.7$ & \snap{. \fin{the} it was a . \fin{,} the the web \fin{,} \dots} & \snap{with \fin{the} , of a . \fin{,} the the web \fin{,} \dots} \\
$-2.5$ & \snap{with \fin{the} , " a . \fin{,} \fin{for} his record \fin{,} \dots} & \snap{with \fin{the} \fin{coffee} from a . \fin{,} for the record \fin{,} \dots} \\}
\newcommand{\snaprowsours}{$-3.4$ & \snap{. \fin{the} . , the . \fin{,} the the . \fin{,} \dots} & \snap{palm orlando \fin{,} \fin{fl} \fin{\textperiodcentered{}a} \fin{.} \fin{,} \fin{march} \fin{1} \fin{(} \fin{up} \dots} \\
$-3.1$ & \snap{. \fin{the} . , a . \fin{,} the the . \fin{,} \dots} & \snap{\fin{fort} \fin{lauderdale} \fin{,} \fin{fl} \fin{\textperiodcentered{}a} \fin{.} \fin{,} \fin{march} 29 \fin{(} \fin{up} \dots} \\
$-2.7$ & \snap{. \fin{the} it was a . \fin{,} the the web \fin{,} \dots} & \snap{\fin{fort} \fin{lauderdale} \fin{,} \fin{fl} \fin{\textperiodcentered{}a} \fin{.} \fin{,} \fin{march} 29 \fin{(} \fin{up} \dots} \\
$-2.5$ & \snap{with \fin{the} , " a . \fin{,} \fin{for} his record \fin{,} \dots} & \snap{\fin{fort} \fin{lauderdale} \fin{,} \fin{fl} \fin{\textperiodcentered{}a} \fin{.} \fin{,} \fin{march} \fin{1} \fin{(} \fin{up} \dots} \\}

\newcommand{\sampnat}{{/L/A/2HL Defense: Defence/Toots Down: W/A/B Height: A/A \#3: 6'4'' Position: IPW/KHL Acquired Acquired, the 19th overall in the 2003 NHL Entry Draft, Pittsburgh Bruins 2-4 Was in the Draft \#35, the 5th overall in the 2007 NHL Draft Weight: 174 pound (64, 208 lbs, 2005) STATM: Haigno is one of the top prospects in the 2016 United States Entry Prospects. A freshman at Dartmouth, Haigno wasn't \dots}}
\newcommand{\sampour}{{IMADAN: (RW) Hitizenship: Right Wing Height: 6'11''1 (185 cm --- 180 lbs) Acquired: 4/5 Scouting: QMJHL Alexander Nylander was originally the 10th overall draft pick by the Edmonton Oilers in the 2015 Draft. He spent his rookie year in the National Hockey League, and was then drafted in the second round of the draft. During his junior year at Michigan State University, Nylander was one of \dots}}
\newcommand{\sampreal}{and all was fine after that. In order to give our cast the impression that at least some of us were trained professionals and not just a ragtag troupe of students, interns and ne'er-do-wells, we brought in the occasional ringer. You know what's cooler than having two Golden Globe-nominated actresses in your movie? Getting an Oscar-nominated documentary director to shoot their behind-the-scenes interviews. Yup, instead of \dots}

\newcommand{\syncrows}{\begin{tabular}{@{}l@{}}\begin{tabular}{@{}rcccccccccc@{}}{\scriptsize before} & \bef{the} & \bef{has ,} & \bef{the} & \bef{,} & \bef{that} & \bef{the} & \bef{the} & \bef{a} & \bef{the} & \bef{a} \\[1pt] {\scriptsize after} & \nlk{mr} & \nlk{salmoner} & \lk{said} & \lk{:} & \lk{``} & \lk{we} & \lk{are} & \lk{confident} & \lk{that} & \lk{this} \\ \end{tabular}\\[3pt]\begin{tabular}{@{}rccccccccccc@{}}{\scriptsize before} & \bef{to} & \bef{to} & \bef{and} & \bef{the} & \bef{the} & \bef{to} & \bef{the} & \bef{the} & \bef{the} & \bef{-s} & \bef{.} \\[1pt] {\scriptsize after} & \nlk{government} & \lk{will} & \lk{find} & \lk{a} & \lk{way} & \nlk{to} & \lk{reduce} & \lk{greenhouse} & \nlk{carbon} & \nlk{emissions} & \nlk{.} \\ \end{tabular}\end{tabular}}

\newcommand{\fewsteprows}{\multirow{2}{*}{LF-LM1B} & ordinary & \ppl{53.4}{4.21} & \ppl{37.1}{4.17} & \ppl{31.1}{4.14} & \multirow{2}{*}{\ppl{73.0}{4.30}} \\
 & state-only & \ppl{41.7}{4.08} & \ppl{25.4}{4.09} & \ppl{21.5}{4.04} & \\
\multirow{2}{*}{LF-OWT} & ordinary & \ppl{54.9}{5.32} & \ppl{24.9}{5.08} & \ppl{15.4}{4.86} & \multirow{2}{*}{\ppl{38.6}{5.29}} \\
 & state-only & \ppl{32.5}{5.12} & \ppl{12.2}{4.80} & \ppl{7.6}{4.55} & \\
\multirow{2}{*}{FLM-LM1B} & ordinary & \ppl{52.5}{4.13} & \ppl{41.7}{4.11} & \ppl{36.3}{4.08} & \multirow{2}{*}{\ppl{89.8}{4.30}} \\
 & state-only & \ppl{50.0}{4.17} & \ppl{38.7}{4.12} & \ppl{34.2}{4.09} & \\
\multirow{2}{*}{FLM-OWT} & ordinary & \ppl{33.9}{4.86} & \ppl{18.9}{4.54} & \ppl{12.3}{4.18} & \multirow{2}{*}{\ppl{61.5}{5.34}} \\
 & state-only & \ppl{32.8}{4.99} & \ppl{16.0}{4.56} & \ppl{10.4}{4.16} & \\}

\usepackage{xcolor}
\usepackage{fontawesome5}

\renewcommand{\headerfont}{\normalfont\color{black}\fontsize{8}{10}\selectfont}
\title{CDLM-Solver: Continuous Diffusion Language Models Can Generate One~Thousand Tokens in 16 Steps}
\papershorttitle{CDLM-Solver}

\author[1,2]{Mingzhi Zhang}
\author[3]{Weijian Luo\thanks{\protect\hypertarget{Hfootnote.1}{}Corresponding author:
  \href{mailto:pkulwj1994@icloud.com}{\texttt{pkulwj1994@icloud.com}}}}
\author[1,4]{Tianyang Hu\thanks{\protect\hypertarget{Hfootnote.2}{}Corresponding author:
  \href{mailto:hutianyang@cuhk.edu.cn}{\texttt{hutianyang@cuhk.edu.cn}}}}
\author[5]{Jun S. Liu}
\affil[1]{Polyadic Research Group}
\affil[2]{School of Mathematical Sciences, Peking University}
\affil[3]{Dots Studio, Xiaohongshu}
\affil[4]{SAGA Lab, The Chinese University of Hong Kong, Shenzhen}
\affil[5]{Department of Statistics and Data Science, Tsinghua University}
\paperpdfauthor{Mingzhi Zhang, Weijian Luo, Tianyang Hu, Jun S. Liu}

\begin{document}
\maketitle

\begin{abstract}
Continuous diffusion language models (CDLMs) offer a promising approach to parallel text generation through iterative denoising. At inference time, a sampler turns the model's predictions into text, typically by simulating a probability-flow ODE.
However, even accurate integration can produce incompatible combinations of individually plausible tokens when the model underestimates their dependence.
We introduce \emph{CDLM-Solver}, a training-free sampler that produces significantly better text from the same pretrained models with far fewer function evaluations (NFEs).
By extrapolating changes in the model's predictions, CDLM-Solver strengthens feedback between positions.
In a simple two-token model, we show how this feedback exploits learned dependencies. When the model is still undecided, feedback can strengthen a preference for a compatible pair while weakening one for a mismatched pair.
By measuring how strongly positions influence one another, we identify a narrow range of noise levels in which to concentrate network evaluations for few-step generation.
On LangFlow-OpenWebText, CDLM-Solver generates 1024-token passages in just 16 NFEs---running $45\times$ faster than 1024-step native sampling while more than halving generative perplexity at higher within-sample entropy.
Blind LLM evaluations also favor CDLM-Solver over native sampling on both OpenWebText and LM1B. CDLM-Solver further transfers to FLM and two additional in-house CDLMs.

\begin{center}
  \small
  \textcolor[HTML]{6E40C9}{\faGithub}\enspace
  \textbf{Code:}\enspace
  \href{https://github.com/polyadic-research/cdlm_solver}
       {\nolinkurl{github.com/polyadic-research/cdlm_solver}}\\[0.4em]
  \textcolor[HTML]{0F9D8A}{\faUsers}\enspace
  \textbf{Team page:}\enspace
  \href{https://home.polyadiclabs.com/}
       {\nolinkurl{home.polyadiclabs.com}}
\end{center}

\end{abstract}

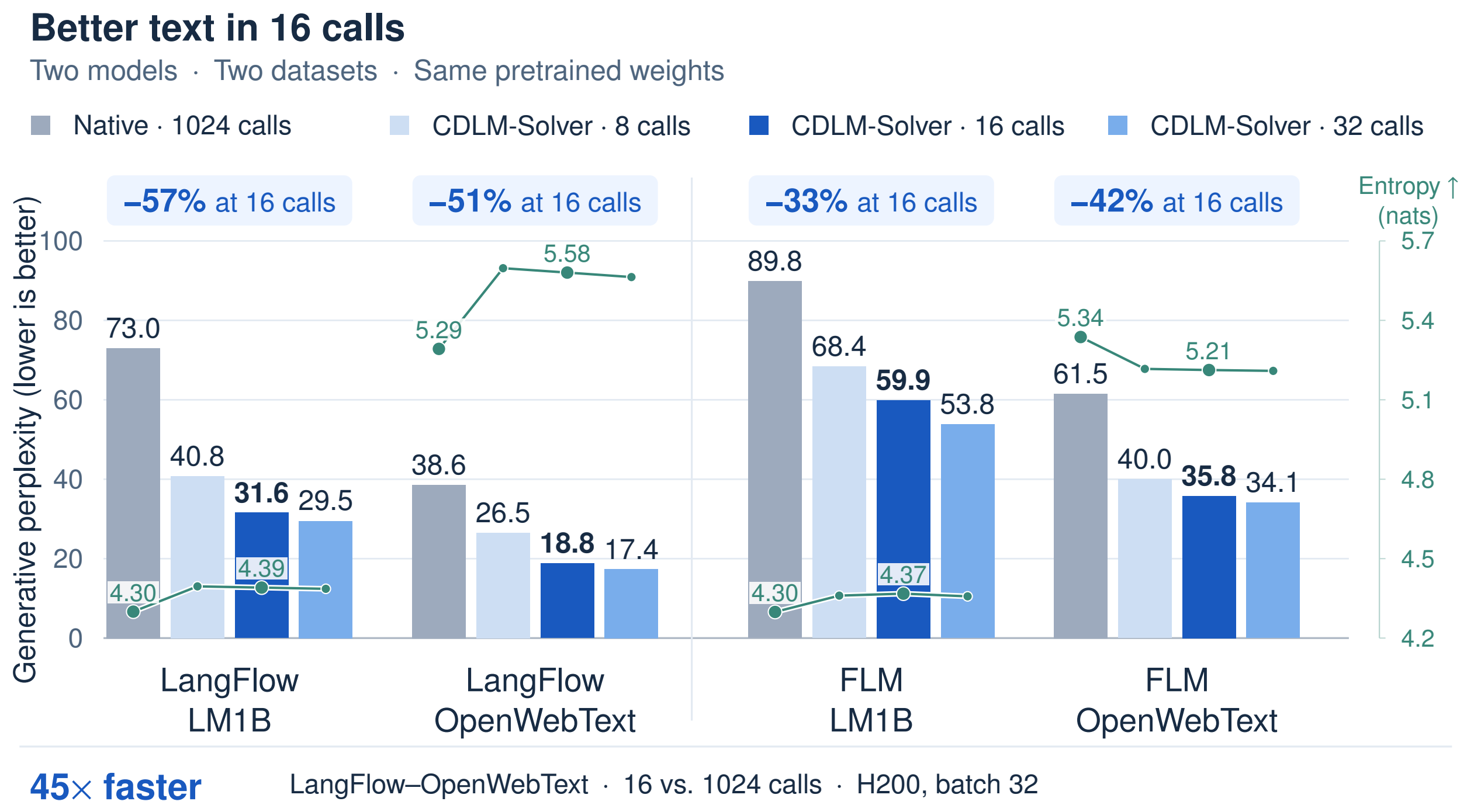
\begin{figure}[!ht]
\centering
\definecolor{heroblue}{HTML}{1959BF}
\definecolor{heromid}{HTML}{79ADEB}
\definecolor{herolight}{HTML}{CDDEF3}
\definecolor{herogray}{HTML}{9DAABD}
\definecolor{herogreen}{HTML}{388779}
\definecolor{heronavy}{HTML}{172B43}
\definecolor{heromuted}{HTML}{4D647D}
\definecolor{herogrid}{HTML}{E3EAF2}
\definecolor{herobadge}{HTML}{EDF4FF}
\resizebox{\linewidth}{!}{\begin{tikzpicture}[x=1cm,y=1cm,font=\fontfamily{phv}\selectfont\fontsize{10}{12}\selectfont,text=heronavy]
\path[use as bounding box] (0,0) rectangle (19.2,10.65);
\node[anchor=west,font=\fontfamily{phv}\bfseries\fontsize{14}{16}\selectfont] at (0.25,10.30) {Better text in 16 calls};
\node[anchor=west,text=heromuted,font=\fontfamily{phv}\fontsize{10.5}{12}\selectfont] at (0.25,9.70) {Two models\enspace$\cdot$\enspace Two datasets\enspace$\cdot$\enspace Same pretrained weights};

\fill[herogray] (0.4,8.89) rectangle +(.25,.25);\node[anchor=west] at (0.8200000000000001,9.015) {Native $\cdot$ 1024 calls};
\fill[herolight] (5.1,8.89) rectangle +(.25,.25);\node[anchor=west] at (5.52,9.015) {CDLM-Solver $\cdot$ 8 calls};
\fill[heroblue] (9.8,8.89) rectangle +(.25,.25);\node[anchor=west] at (10.22,9.015) {CDLM-Solver $\cdot$ 16 calls};
\fill[heromid] (14.5,8.89) rectangle +(.25,.25);\node[anchor=west] at (14.92,9.015) {CDLM-Solver $\cdot$ 32 calls};
\draw[herogrid,line width=.6pt] (1.35,2.3)--(17.65,2.3);\node[anchor=east,text=heromuted] at (1.22,2.3) {0};
\draw[herogrid,line width=.6pt] (1.35,3.34)--(17.65,3.34);\node[anchor=east,text=heromuted] at (1.22,3.34) {20};
\draw[herogrid,line width=.6pt] (1.35,4.38)--(17.65,4.38);\node[anchor=east,text=heromuted] at (1.22,4.38) {40};
\draw[herogrid,line width=.6pt] (1.35,5.42)--(17.65,5.42);\node[anchor=east,text=heromuted] at (1.22,5.42) {60};
\draw[herogrid,line width=.6pt] (1.35,6.46)--(17.65,6.46);\node[anchor=east,text=heromuted] at (1.22,6.46) {80};
\draw[herogrid,line width=.6pt] (1.35,7.5)--(17.65,7.5);\node[anchor=east,text=heromuted] at (1.22,7.5) {100};
\node[rotate=90,font=\fontfamily{phv}\fontsize{11}{13}\selectfont] at (0.35,4.9) {Generative perplexity (lower is better)};
\draw[heromuted!45,line width=.7pt] (1.35,2.3)--(17.65,2.3);
\draw[herogrid,line width=.7pt] (9.05,1.22)--(9.05,8.33);
\node[align=center,text=herogreen,font=\fontfamily{phv}\fontsize{9}{11}\selectfont] at (18.43,8.0) {Entropy $\uparrow$\\(nats)};
\draw[herogreen!35,line width=.5pt] (18.05,2.3)--(18.05,7.5);
\draw[herogreen!35] (18.05,2.3000)--(18.13,2.3000);\node[anchor=west,text=herogreen,font=\fontfamily{phv}\fontsize{9}{11}\selectfont] at (18.20,2.3000) {4.2};
\draw[herogreen!35] (18.05,3.3400)--(18.13,3.3400);\node[anchor=west,text=herogreen,font=\fontfamily{phv}\fontsize{9}{11}\selectfont] at (18.20,3.3400) {4.5};
\draw[herogreen!35] (18.05,4.3800)--(18.13,4.3800);\node[anchor=west,text=herogreen,font=\fontfamily{phv}\fontsize{9}{11}\selectfont] at (18.20,4.3800) {4.8};
\draw[herogreen!35] (18.05,5.4200)--(18.13,5.4200);\node[anchor=west,text=herogreen,font=\fontfamily{phv}\fontsize{9}{11}\selectfont] at (18.20,5.4200) {5.1};
\draw[herogreen!35] (18.05,6.4600)--(18.13,6.4600);\node[anchor=west,text=herogreen,font=\fontfamily{phv}\fontsize{9}{11}\selectfont] at (18.20,6.4600) {5.4};
\draw[herogreen!35] (18.05,7.5000)--(18.13,7.5000);\node[anchor=west,text=herogreen,font=\fontfamily{phv}\fontsize{9}{11}\selectfont] at (18.20,7.5000) {5.7};
\node[fill=herobadge,rounded corners=3pt,inner xsep=6pt,inner ysep=5pt,text=heroblue,font=\fontfamily{phv}\bfseries\fontsize{12}{14}\selectfont] at (3.0,8.03) {\textminus{}57\% {\mdseries\fontsize{10}{12}\selectfont at 16 calls}};
\fill[herogray] (1.3900,2.3) rectangle (2.0900,6.0975);
\node[anchor=south,inner sep=1pt,font=\fontfamily{phv}\fontsize{10.5}{12}\selectfont] at (1.7400,6.1875) {73.0};
\fill[herolight] (2.2300,2.3) rectangle (2.9300,4.4201);
\node[anchor=south,inner sep=1pt,font=\fontfamily{phv}\fontsize{10.5}{12}\selectfont] at (2.5800,4.5101) {40.8};
\fill[heroblue] (3.0700,2.3) rectangle (3.7700,3.9416);
\node[anchor=south,inner sep=1pt,font=\fontfamily{phv}\bfseries\fontsize{10.5}{12}\selectfont] at (3.4200,4.0316) {31.6};
\fill[heromid] (3.9100,2.3) rectangle (4.6100,3.8340);
\node[anchor=south,inner sep=1pt,font=\fontfamily{phv}\fontsize{10.5}{12}\selectfont] at (4.2600,3.9240) {29.5};
\draw[white,line width=2.1pt,line join=round] (1.7400,2.6462)--(2.5800,2.9769)--(3.4200,2.9612)--(4.2600,2.9450);\draw[herogreen,line width=.9pt,line join=round] (1.7400,2.6462)--(2.5800,2.9769)--(3.4200,2.9612)--(4.2600,2.9450);
\node[circle,fill=herogreen,draw=white,line width=.45pt,inner sep=1.8pt] at (1.7400,2.6462) {};
\node[anchor=south,text=herogreen,fill=white,fill opacity=.88,text opacity=1,inner sep=.8pt,font=\fontfamily{phv}\fontsize{9}{10}\selectfont] at (1.7400,2.7462) {4.30};
\node[circle,fill=herogreen,draw=white,line width=.45pt,inner sep=1.25pt] at (2.5800,2.9769) {};
\node[circle,fill=herogreen,draw=white,line width=.45pt,inner sep=1.8pt] at (3.4200,2.9612) {};
\node[anchor=south,text=herogreen,fill=white,fill opacity=.88,text opacity=1,inner sep=.8pt,font=\fontfamily{phv}\fontsize{9}{10}\selectfont] at (3.4200,3.0612) {4.39};
\node[circle,fill=herogreen,draw=white,line width=.45pt,inner sep=1.25pt] at (4.2600,2.9450) {};
\node[align=center,anchor=north,font=\fontfamily{phv}\fontsize{12}{15}\selectfont] at (3.0,2.04) {LangFlow\\LM1B};
\node[fill=herobadge,rounded corners=3pt,inner xsep=6pt,inner ysep=5pt,text=heroblue,font=\fontfamily{phv}\bfseries\fontsize{12}{14}\selectfont] at (7.0,8.03) {\textminus{}51\% {\mdseries\fontsize{10}{12}\selectfont at 16 calls}};
\fill[herogray] (5.3900,2.3) rectangle (6.0900,4.3070);
\node[anchor=south,inner sep=1pt,font=\fontfamily{phv}\fontsize{10.5}{12}\selectfont] at (5.7400,4.3970) {38.6};
\fill[herolight] (6.2300,2.3) rectangle (6.9300,3.6803);
\node[anchor=south,inner sep=1pt,font=\fontfamily{phv}\fontsize{10.5}{12}\selectfont] at (6.5800,3.7703) {26.5};
\fill[heroblue] (7.0700,2.3) rectangle (7.7700,3.2784);
\node[anchor=south,inner sep=1pt,font=\fontfamily{phv}\bfseries\fontsize{10.5}{12}\selectfont] at (7.4200,3.3684) {18.8};
\fill[heromid] (7.9100,2.3) rectangle (8.6100,3.2038);
\node[anchor=south,inner sep=1pt,font=\fontfamily{phv}\fontsize{10.5}{12}\selectfont] at (8.2600,3.2938) {17.4};
\draw[white,line width=2.1pt,line join=round] (5.7400,6.0866)--(6.5800,7.1431)--(7.4200,7.0857)--(8.2600,7.0269);\draw[herogreen,line width=.9pt,line join=round] (5.7400,6.0866)--(6.5800,7.1431)--(7.4200,7.0857)--(8.2600,7.0269);
\node[circle,fill=herogreen,draw=white,line width=.45pt,inner sep=1.8pt] at (5.7400,6.0866) {};
\node[anchor=south,text=herogreen,fill=white,fill opacity=.88,text opacity=1,inner sep=.8pt,font=\fontfamily{phv}\fontsize{9}{10}\selectfont] at (5.7400,6.1866) {5.29};
\node[circle,fill=herogreen,draw=white,line width=.45pt,inner sep=1.25pt] at (6.5800,7.1431) {};
\node[circle,fill=herogreen,draw=white,line width=.45pt,inner sep=1.8pt] at (7.4200,7.0857) {};
\node[anchor=south,text=herogreen,fill=white,fill opacity=.88,text opacity=1,inner sep=.8pt,font=\fontfamily{phv}\fontsize{9}{10}\selectfont] at (7.4200,7.1857) {5.58};
\node[circle,fill=herogreen,draw=white,line width=.45pt,inner sep=1.25pt] at (8.2600,7.0269) {};
\node[align=center,anchor=north,font=\fontfamily{phv}\fontsize{12}{15}\selectfont] at (7.0,2.04) {LangFlow\\OpenWebText};
\node[fill=herobadge,rounded corners=3pt,inner xsep=6pt,inner ysep=5pt,text=heroblue,font=\fontfamily{phv}\bfseries\fontsize{12}{14}\selectfont] at (11.4,8.03) {\textminus{}33\% {\mdseries\fontsize{10}{12}\selectfont at 16 calls}};
\fill[herogray] (9.7900,2.3) rectangle (10.4900,6.9721);
\node[anchor=south,inner sep=1pt,font=\fontfamily{phv}\fontsize{10.5}{12}\selectfont] at (10.1400,7.0621) {89.8};
\fill[herolight] (10.6300,2.3) rectangle (11.3300,5.8564);
\node[anchor=south,inner sep=1pt,font=\fontfamily{phv}\fontsize{10.5}{12}\selectfont] at (10.9800,5.9464) {68.4};
\fill[heroblue] (11.4700,2.3) rectangle (12.1700,5.4163);
\node[anchor=south,inner sep=1pt,font=\fontfamily{phv}\bfseries\fontsize{10.5}{12}\selectfont] at (11.8200,5.5063) {59.9};
\fill[heromid] (12.3100,2.3) rectangle (13.0100,5.0988);
\node[anchor=south,inner sep=1pt,font=\fontfamily{phv}\fontsize{10.5}{12}\selectfont] at (12.6600,5.1888) {53.8};
\draw[white,line width=2.1pt,line join=round] (10.1400,2.6421)--(10.9800,2.8559)--(11.8200,2.8818)--(12.6600,2.8465);\draw[herogreen,line width=.9pt,line join=round] (10.1400,2.6421)--(10.9800,2.8559)--(11.8200,2.8818)--(12.6600,2.8465);
\node[circle,fill=herogreen,draw=white,line width=.45pt,inner sep=1.8pt] at (10.1400,2.6421) {};
\node[anchor=south,text=herogreen,fill=white,fill opacity=.88,text opacity=1,inner sep=.8pt,font=\fontfamily{phv}\fontsize{9}{10}\selectfont] at (10.1400,2.7421) {4.30};
\node[circle,fill=herogreen,draw=white,line width=.45pt,inner sep=1.25pt] at (10.9800,2.8559) {};
\node[circle,fill=herogreen,draw=white,line width=.45pt,inner sep=1.8pt] at (11.8200,2.8818) {};
\node[anchor=south,text=herogreen,fill=white,fill opacity=.88,text opacity=1,inner sep=.8pt,font=\fontfamily{phv}\fontsize{9}{10}\selectfont] at (11.8200,2.9818) {4.37};
\node[circle,fill=herogreen,draw=white,line width=.45pt,inner sep=1.25pt] at (12.6600,2.8465) {};
\node[align=center,anchor=north,font=\fontfamily{phv}\fontsize{12}{15}\selectfont] at (11.4,2.04) {FLM\\LM1B};
\node[fill=herobadge,rounded corners=3pt,inner xsep=6pt,inner ysep=5pt,text=heroblue,font=\fontfamily{phv}\bfseries\fontsize{12}{14}\selectfont] at (15.4,8.03) {\textminus{}42\% {\mdseries\fontsize{10}{12}\selectfont at 16 calls}};
\fill[herogray] (13.7900,2.3) rectangle (14.4900,5.4986);
\node[anchor=south,inner sep=1pt,font=\fontfamily{phv}\fontsize{10.5}{12}\selectfont] at (14.1400,5.5886) {61.5};
\fill[herolight] (14.6300,2.3) rectangle (15.3300,4.3789);
\node[anchor=south,inner sep=1pt,font=\fontfamily{phv}\fontsize{10.5}{12}\selectfont] at (14.9800,4.4689) {40.0};
\fill[heroblue] (15.4700,2.3) rectangle (16.1700,4.1606);
\node[anchor=south,inner sep=1pt,font=\fontfamily{phv}\bfseries\fontsize{10.5}{12}\selectfont] at (15.8200,4.2506) {35.8};
\fill[heromid] (16.3100,2.3) rectangle (17.0100,4.0732);
\node[anchor=south,inner sep=1pt,font=\fontfamily{phv}\fontsize{10.5}{12}\selectfont] at (16.6600,4.1632) {34.1};
\draw[white,line width=2.1pt,line join=round] (14.1400,6.2419)--(14.9800,5.8246)--(15.8200,5.8097)--(16.6600,5.7986);\draw[herogreen,line width=.9pt,line join=round] (14.1400,6.2419)--(14.9800,5.8246)--(15.8200,5.8097)--(16.6600,5.7986);
\node[circle,fill=herogreen,draw=white,line width=.45pt,inner sep=1.8pt] at (14.1400,6.2419) {};
\node[anchor=south,text=herogreen,fill=white,fill opacity=.88,text opacity=1,inner sep=.8pt,font=\fontfamily{phv}\fontsize{9}{10}\selectfont] at (14.1400,6.3419) {5.34};
\node[circle,fill=herogreen,draw=white,line width=.45pt,inner sep=1.25pt] at (14.9800,5.8246) {};
\node[circle,fill=herogreen,draw=white,line width=.45pt,inner sep=1.8pt] at (15.8200,5.8097) {};
\node[anchor=south,text=herogreen,fill=white,fill opacity=.88,text opacity=1,inner sep=.8pt,font=\fontfamily{phv}\fontsize{9}{10}\selectfont] at (15.8200,5.9097) {5.21};
\node[circle,fill=herogreen,draw=white,line width=.45pt,inner sep=1.25pt] at (16.6600,5.7986) {};
\node[align=center,anchor=north,font=\fontfamily{phv}\fontsize{12}{15}\selectfont] at (15.4,2.04) {FLM\\OpenWebText};
\draw[herogrid,line width=.7pt] (0.25,.88)--(19.0,.88);
\node[anchor=west,text=heroblue,font=\fontfamily{phv}\bfseries\fontsize{13.5}{15}\selectfont] at (0.25,.36) {45$\times$ faster};
\node[anchor=west,font=\fontfamily{phv}\fontsize{10}{12}\selectfont] at (3.65,.36) {LangFlow--OpenWebText\enspace$\cdot$\enspace16 vs.\ 1024 calls\enspace$\cdot$\enspace H200, batch 32};
\end{tikzpicture}}
\caption{\textbf{CDLM-Solver reduces generative perplexity by 33–57\% in just 16 calls.} Bars show Gen-PPL and lines show within-sample entropy (right axis). Reductions are relative to 1024 native calls. Both samplers used the same compiled LangFlow backbone for the H200 benchmark (\cref{app:runtime}).}
\label{fig:overview}
\end{figure}

\section{Introduction}
\label{sec:intro}

Continuous diffusion language models (CDLMs) provide an appealing alternative to autoregressive generation by enabling parallel text synthesis.
Models such as LangFlow~\citep{chen2026langflow} and FLM~\citep{lee2026flm} represent all tokens in a continuous state and refine them through iterative denoising~\citep{gulrajani2023plaid,yang2026replaid,hu2026elf,luo2026designing}. Because each step can revise every position in parallel, the number of function evaluations (NFEs) need not grow with sequence length.

At inference time, a sampler determines how the network's predictions update the internal state and eventually become words. Generation quality therefore depends on both what the network has learned and how the sampler uses it.
In autoregressive models, decoding strategies that favor high-probability tokens can outperform direct sampling~\citep{holtzman2020nucleus}. In image diffusion, guidance deliberately departs from the learned distribution to improve sample quality~\citep{ho2022cfg,karras2024autoguidance}. In masked diffusion, decoders choose which tokens to commit at each step~\citep{chang2022maskgit,nie2025llada,yao2026cocommit,feng2026setcommit}.
For CDLMs, by contrast, sampling has largely focused on following the probability-flow ODE at lower computational cost, e.g., through faster numerical solvers~\citep{lu2022dpmpp} and trained few-step students~\citep{lee2026flm, jiang2026understanding}.
Do these ODE-based samplers fully reveal the generative potential of the pretrained CDLMs?

We find that even after the benefits of finer integration have largely disappeared, generation quality still depends strongly on how positions respond to one another during sampling.
We introduce \emph{CDLM-Solver}, a training-free sampler that generates better text from the same model weights with far fewer NFEs (\cref{fig:overview}).
We assess quality through generative perplexity, which measures how predictable the text is to an external language model, alongside within-sample entropy and repetition~\citep{jiang2026open}. At 16 NFEs, perplexity drops by 33--57\% relative to native 1024-step sampling across two models and two datasets, with higher entropy in three of the four settings.

Why can changing the sampler alone help? A model may have learned that \texttt{new} often goes with \texttt{york} and \texttt{san} with \texttt{diego}, yet still assign significant probability to mismatched pairs such as \texttt{new diego}.
More accurate integration of the probability-flow ODE would simply reproduce these errors more faithfully.
In this example (\cref{tab:toy}), the model still favors \texttt{york} over \texttt{diego} by four to one given \texttt{new}. Can we make better use of this knowledge?

A slight preference for \texttt{new} at one position can make \texttt{york} more likely at the next. The stronger prediction of \texttt{york} can in turn reinforce \texttt{new}.
CDLM-Solver strengthens this feedback by extrapolating changes in the predictions, making them more visible to other positions at the next step.
Our goal is for a small shift toward a compatible pair to grow while the two positions can still influence each other's choices.
In our two-token example, we identify a range of extrapolation strengths for which a small preference for \texttt{new york} grows while one for \texttt{new diego} fades.
In pretrained CDLMs, we use the model's responses to estimate when small preferences can begin to grow and when positions start to reinforce mainly their own choices.
Concentrating network evaluations in this narrow window enables generation in just a few steps.

Stronger feedback can also amplify preferences that arise by chance from the initial noise or encourage the model to copy a phrase taking shape elsewhere in the passage.
We therefore discount the influence of the initial noise on token predictions and use a distributional projection to limit excessive copying. Neither correction requires an additional network evaluation, so the sampler still uses just one per step.

On LangFlow-OpenWebText, CDLM-Solver generates 1024-token passages in just 16 NFEs, achieving a $45\times$ speedup over 1024-step native sampling (\cref{app:runtime}).
Across the four settings at this budget, CDLM-Solver reduces generative perplexity by a factor of $1.7$–$5.3$ relative to the strongest training-free baseline. On FLM, it even achieves lower perplexity than the trained few-step student (\cref{tab:main}).
CDLM-Solver also transfers to two additional in-house CDLMs with different representations and training objectives (\cref{tab:transfer}).

Starting from the same initial noise, CDLM-Solver produces noticeably more fluent text than native sampling (\cref{fig:samples}).
Blind LLM comparisons favor CDLM-Solver over native sampling on both LangFlow datasets.
On OpenWebText, the LLM judge also prefers its text to that of a GPT-2-sized autoregressive model trained on the same data, at similar entropy and runtime (\cref{sec:ar}).
The improvements are greatest at the word and sentence levels, though independently generated passages share more phrases (\cref{sec:price}). Together, these results show that pretrained CDLMs can generate substantially better text than their native samplers reveal.

\begin{figure}[!hb]
\centering
\footnotesize
\setlength{\tabcolsep}{4pt}
\begin{tabular}{@{}*{3}{>{\raggedright\arraybackslash}p{0.32\linewidth}}@{}}
\toprule
\textbf{Native sampling}, 1024 NFEs & \textbf{CDLM-Solver}, 16 NFEs & \textbf{Real text} \\
\midrule
\sampnat & \sampour & \sampreal \\
\bottomrule
\end{tabular}
\caption{\textbf{Same model, same initial noise, different samplers} (LangFlow-OpenWebText). We show the first 66 words of the first sample from each sampler, alongside a 66-word excerpt of real text for reference. Appendix~\ref{app:samples} provides longer excerpts and a comparison with 16-step native sampling.}
\label{fig:samples}
\end{figure}

\section{Preliminaries: Continuous Diffusion Language Models}
\label{sec:background}

\subsection{Formulation and training}

Most modern language models, such as GPT~\citep{radford2019gpt2}, are autoregressive: they generate text one token at a time from left to right via next-token prediction. Generating a sequence of length $L$ therefore requires $L$ sequential network evaluations, and once a token is chosen, it cannot be revised.
CDLMs take a fundamentally different approach~\citep{gulrajani2023plaid, yang2026replaid, chen2026langflow, lee2026flm, hu2026elf}. Instead of writing left to right, a CDLM represents an entire token sequence as a sequence of continuous vectors---one per position---and models text through a gradual corruption-and-denoising process.
Adding Gaussian noise progressively obscures the text; generation reverses this process, starting from noise and iteratively refining all positions in parallel until discrete tokens can be read out. Because every position is updated together, the model can generate a long sequence in far fewer NFEs than its token length.

During pretraining, the network learns to reverse this corruption by reconstructing clean text from noisy inputs.
Given a token sequence $X$ of length $L$ over a vocabulary of size $V$, each token $x$ is mapped to a continuous vector $e(x)$, forming a sequence representation $e(X)$ that is corrupted to
\[z=\alpha e(X)+\sigma\varepsilon, \qquad \varepsilon \sim \mathcal{N}(0, I),\]
where $\alpha$ and $\sigma$ control the signal and noise scales.
Conditioned on the entire noisy sequence $z$ and its noise level, the network predicts a vocabulary distribution for the original token at each position. Training spans a wide range of noise levels: lightly corrupted inputs retain most of the text, whereas heavily corrupted inputs leave far less information for reconstruction.
CDLM variants differ primarily in their token representation and denoising loss---some learn continuous embeddings while others use fixed vectors such as one-hot encodings, and training may minimize continuous mean squared error (MSE) or token-level cross-entropy.
In this paper, we study two representative models, LangFlow (learned $d$-dimensional embeddings) and FLM (fixed one-hot vectors), both trained with token-level cross-entropy.
Despite their architectural differences, they share the same core interface: mapping a noisy continuous state to per-position token distributions.

\subsection{Inference and sampling procedures}
At inference time, generation begins from an initial continuous state consisting of $L$ Gaussian noise vectors---one per position.
At each step, given the entire current state and its noise level, the pretrained network predicts per-position token distributions in parallel, and a sampler uses these predictions to advance the state to a lower noise level.
Intermediate predictions remain malleable across steps, and the final text is read out only at the end by taking the most likely token at each position. Even with the weights and embeddings held fixed, different samplers can extract very different text from the same pretrained model. CDLM-Solver modifies {only} this sampling procedure, requiring no additional training.

To formalize this process, we index the noise level by the half-log signal-to-noise ratio $\lambda=\log(\alpha_\lambda/\sigma_\lambda)$, so small $\lambda$ corresponds to heavy noise and increasing $\lambda$ moves toward clean text.
Given a noisy state $z$ at noise level $\lambda$, the pretrained network with parameters $\theta$ predicts a token distribution $p_\theta(\cdot\mid z,\lambda)_i$ at each position $i$, which we call the model's \emph{guess}.
Taking the expectation of the token representation $e(x)$ under $p_\theta(\cdot\mid z,\lambda)_i$ at each position $i$ yields the \emph{predicted mean} $\xhat$ (with entries $\xhat_i=\E_{p_\theta(\cdot\mid z,\lambda)_i}[e(x)]$), a continuous estimate of $e(X)$ that the sampler uses to update the noisy state $z$. Each network call counts as one NFE, our unit of computational cost.

\paragraph{Flow sampling.}
Given the current noisy state $z_k$ at noise level $\lambda_k$ and the network's predicted mean $\xhat_k$, a sampler must advance the state to a cleaner level $\lambda_{k+1}$.
Flow sampling does so by integrating the probability-flow ODE on a grid $\lambda_1 < \dots < \lambda_K$ via the DDIM update~\citep{song2021ddim}:
\begin{equation}
z_{k+1}=\frac{\sigma_{k+1}}{\sigma_k}\,z_k+\alpha_{k+1}\big(1-e^{-h_k}\big)\,\xhat_k, \qquad h_k=\lambda_{k+1}-\lambda_k,
\label{eq:ddim}
\end{equation}
where $\alpha_k = \alpha_{\lambda_k}$ and $\sigma_k = \sigma_{\lambda_k}$. At each step, \cref{eq:ddim} rescales the noisy state $z_k$ and adds a fraction of the current prediction $\xhat_k$; here $\xhat_k$ depends only on $(z_k, \lambda_k)$, with no separate input from earlier steps. Unrolling \cref{eq:ddim} from initial noise $\varepsilon_0$ ($z_1 = \sigma_1\varepsilon_0$, i.e., $\xbar_1 = 0$) reveals an exact two-part decomposition:
\begin{equation}
z_k \;=\; \sigma_k\,\varepsilon_0 \;+\; \alpha_k\,\xbar_k, \qquad \xbar_{k+1}=e^{-h_k}\,\xbar_k+\big(1-e^{-h_k}\big)\,\xhat_k. \label{eq:split}
\end{equation}
Mirroring the forward corruption process, the state $z_k$ remains a mixture of the fixed initial noise $\varepsilon_0$ and a continuous \emph{written part} $\xbar_k$---an exponential moving average of all predicted means $\xhat$ so far. As $\lambda_k$ increases, $\sigma_k$ shrinks while $\xbar_k$ is nudged toward the latest predicted mean $\xhat_k$.
Both \cref{eq:ddim} and \cref{eq:split} take the same form for LangFlow and FLM; their specific $(\alpha_\lambda, \sigma_\lambda)$ parameterizations are listed in Table~\ref{tab:cdlm_comparison} (see Appendix~\ref{app:deriv} for details).

\paragraph{Native sampling and self-conditioning.}
We call each model's released sampler \emph{native}.
At each step, the native samplers of both LangFlow and FLM update $z_k$ via \cref{eq:ddim} using predictions over the entire noisy sequence, but their network interfaces differ. FLM's network takes only $(z, \lambda)$ as input. LangFlow's network additionally takes an auxiliary \emph{draft} $d$---a sequence of predicted means produced by a prior or preliminary call of the same network---yielding per-position predictions $p_\theta(\cdot \mid z, \lambda, d)_i$. Feeding the model's own predictions back through this extra input is called \emph{self-conditioning}~\citep{chen2023analogbits}.
\begin{itemize}
    \item
    \emph{Training:} FLM is trained without a draft. During LangFlow training, {for each noisy input $(z, \lambda)$,} the draft $d$ is either set to zero or obtained via a two-pass procedure: a preliminary call on $(z, \lambda)$ with zero draft produces a predicted mean, which is then fed as $d$ into a second call on the same $(z, \lambda)$ (with gradients stopped through the preliminary call).
    \item
    \emph{Generation:} {FLM's native sampler simply applies \cref{eq:ddim} at every step.} LangFlow's native sampler avoids two calls per step by reusing the previous step's predicted mean as the draft: $d_k = \xhat_{k-1}$ (with $d_1 = 0$), requiring one NFE per step. We call this \emph{rolling self-conditioning} (rolling SC). For comparison, we also evaluate \emph{same-state SC}, which mirrors the two-pass training procedure at every step: it first runs a draft-free call on $(z_k, \lambda_k, 0)$ to compute $d_k$, and then runs the main call on $(z_k, \lambda_k, d_k)$ to obtain $\xhat_k$. This costs two NFEs per step and ensures that $\xhat_k$ depends only on $(z_k, \lambda_k)$.
\end{itemize}
Table~\ref{tab:cdlm_comparison} summarizes the formulation and inference differences between LangFlow and FLM.

\begin{table}[t]
\centering
\caption{\textbf{Two representative CDLMs.} Formulation and inference comparison of LangFlow and FLM (vocabulary size $V$, embedding dimension $d$, token-embedding matrix $E$). Despite differing in representation, corruption path, and self-conditioning interface, both are trained with token-level cross-entropy and share the same flow update in \cref{eq:ddim}.}
\label{tab:cdlm_comparison}
\footnotesize
\setlength{\tabcolsep}{5pt}
\begin{tabular}{@{}l >{\raggedright\arraybackslash}p{0.36\textwidth} >{\raggedright\arraybackslash}p{0.34\textwidth}@{}}
\toprule
 & \textbf{LangFlow} & \textbf{FLM} \\
\midrule
Token representation $e(x)$ & Learned embeddings ($E \in \mathbb{R}^{V \times d}$) & Fixed one-hot vectors ($E = I_V$) \\
Per-position state space & $\mathbb{R}^{d}$ & $\mathbb{R}^{V}$ \\
Corruption path & Variance-preserving ($\alpha^2 + \sigma^2 = 1$) & Linear ($\alpha = t,\; \sigma = 1 - t$) \\
$\lambda$-parameterization & $\alpha_\lambda = (1+e^{-2\lambda})^{-1/2}$, $\sigma_\lambda = (1+e^{2\lambda})^{-1/2}$ & $\alpha_\lambda = t,\; \sigma_\lambda = 1-t$, $t = (1+e^{-\lambda})^{-1}$ \\
Training objective & Token-level cross-entropy & Token-level cross-entropy \\
Predicted mean $\xhat$ (pos.\ $i$) & Expected embedding $\sum_x p_\theta(x \mid z, \lambda)_i\, e(x)$ & Probability vector $p_\theta(\cdot \mid z, \lambda)_i$ \\
Self-conditioning & Yes (auxiliary draft $d_k$) & No (state and $\lambda$ only) \\
Native sampler & Flow update + rolling SC ($d_k = \xhat_{k-1}$) & Flow update (draft-free) \\
\bottomrule
\end{tabular}
\end{table}

\subsection{Model beliefs}

While the network predicts a token distribution at each position, flow sampling induces a joint distribution over complete text sequences.
Specifically, for a fixed denoising rule $\xhat=\xhat(z,\lambda)$, the probability-flow ODE and final token readout define a deterministic mapping from initial Gaussian noise $\varepsilon_0$ to a text sequence $X$. We call the resulting distribution of $X$ the model's
\emph{belief} under this rule.
Ideally, a trained model's belief should concentrate on fluent, grammatical sentences. We call a belief \emph{blurry} when it assigns substantial probability to flawed variants of real texts.

A two-position toy model illustrates why this matters (\cref{tab:toy}). The first position holds \texttt{new} or \texttt{san}, the second holds \texttt{york} or \texttt{diego} (with \texttt{new}, \texttt{york} embedded as $+1$ and \texttt{san}, \texttt{diego} as $-1$).
Real text consists equally of \texttt{new york} and \texttt{san diego}.
The model's belief assigns 40\% probability to each valid pair and 10\% to each mismatched pair.
It thus matches the marginal distribution at each position but underestimates the dependence between them.

\begin{table}[t]
\centering
\small
\caption{\textbf{A blurry belief.} The model matches both marginal distributions but assigns 20\% probability to mismatched pairs.}
\label{tab:toy}
\begin{tabular}{@{}lcccc@{}}
\toprule
& new york & san diego & new diego & san york \\
\midrule
real text & 50\% & 50\% & 0 & 0 \\
belief & 40\% & 40\% & 10\% & 10\% \\
\bottomrule
\end{tabular}
\end{table}

Suppose the network is Bayes-optimal under this belief, returning the exact posterior token distribution at each position given the noisy sequence $z$ and noise level $\lambda$.
An accurate ODE solver then faithfully reproduces this belief (Appendix~\ref{app:deriv}), generating mismatched pairs roughly 20\% of the time (20.2\% at 256 steps and 20.1\% at 1024 steps).
More accurate integration cannot eliminate these errors because they are inherent in the model's belief.
Nevertheless, given \texttt{new}, the model assigns four times as much probability to \texttt{york} as to \texttt{diego}.
This suggests that strengthening the influence of each position on the other during sampling could reduce mismatches.

The same pretrained network can induce different beliefs under different denoising rules.
Both draft-free sampling and same-state SC define a probability flow, since their predictions depend only on the current state $(z_k,\lambda_k)$.
Rolling SC, however, also uses the previous prediction $d_k=\xhat_{k-1}$, making its predictions history-dependent.
As we show in \cref{sec:obs}, this departure from the probability flow can improve generation quality.

\section{Observations: What Limits the Text}
\label{sec:obs}

We first ask whether poor text comes from inaccurate integration of the ODE trajectory or from the model's belief itself, and then examine what kind of departure from the probability flow can improve generation.

\subsection{Experimental setup and diagnostics}
\label{sec:diagnostics}

\paragraph{Models and datasets.}
Unless stated otherwise, our diagnostic measurements use LangFlow trained on LM1B (short, sentence-level news). To examine longer-range behavior, we also use LangFlow trained on OpenWebText (longer, multi-sentence web passages).

\paragraph{Trajectory diagnostics.}
Because a CDLM updates all positions in parallel throughout generation, the top-1 prediction $\hat{y}_{k,i} = \arg\max_x p_\theta(x \mid z_k, \lambda_k)_i$ at position $i$ may change across steps before settling.
For models with self-conditioning, we omit the draft argument of $p_\theta$ for notational simplicity.
To analyze how decisions unfold and diagnose the model's belief, we track three quantities:
\begin{itemize}
    \item \emph{Lock-in level:} The smallest noise level $\lambda_k$ after which position $i$'s top-1 prediction stays fixed at the final output, i.e., $\hat{y}_{m,i} = \hat{y}_{K,i}$ for all $m \ge k$.
    \item \emph{Confidence:} The sequence-averaged top-1 probability $\frac{1}{L}\sum_{i=1}^{L} \max_x p_\theta(x \mid z, \lambda)_i$ at state $(z, \lambda)$, used to compare the model's confidence along the sampling trajectory with that on the final text re-corrupted to the same noise level.
    \item \emph{Reconstructability:} For a text $X$ corrupted to $Z_\lambda = \alpha_\lambda e(X) + \sigma_\lambda \varepsilon$, the expected fraction of tokens recovered in one call, $\mathbb{E}_\varepsilon\!\big[\frac{1}{L}\sum_{i=1}^{L} \mathbb{I}\{\arg\max_x p_\theta(x \mid Z_\lambda, \lambda)_i = X_i\}\big]$.
\end{itemize}

\paragraph{Text evaluation metrics.}
We evaluate generated sequences along three complementary axes: generative perplexity (Gen-PPL) under GPT-2 Large to measure predictability under an external language model, within-sample token entropy (in nats) to detect vocabulary collapse, and the fraction of repeated 4-grams (Rep4) to quantify local repetition~\citep{jiang2026open}. Full evaluation protocols and metric calibrations are detailed in Appendix~\ref{app:eval}; blind LLM evaluations and cross-sample distributional metrics (fidelity and coverage) are introduced in Sections~\ref{sec:exp} and~\ref{sec:price}, respectively.

\subsection{The limits of standard samplers}
\label{sec:faithful}

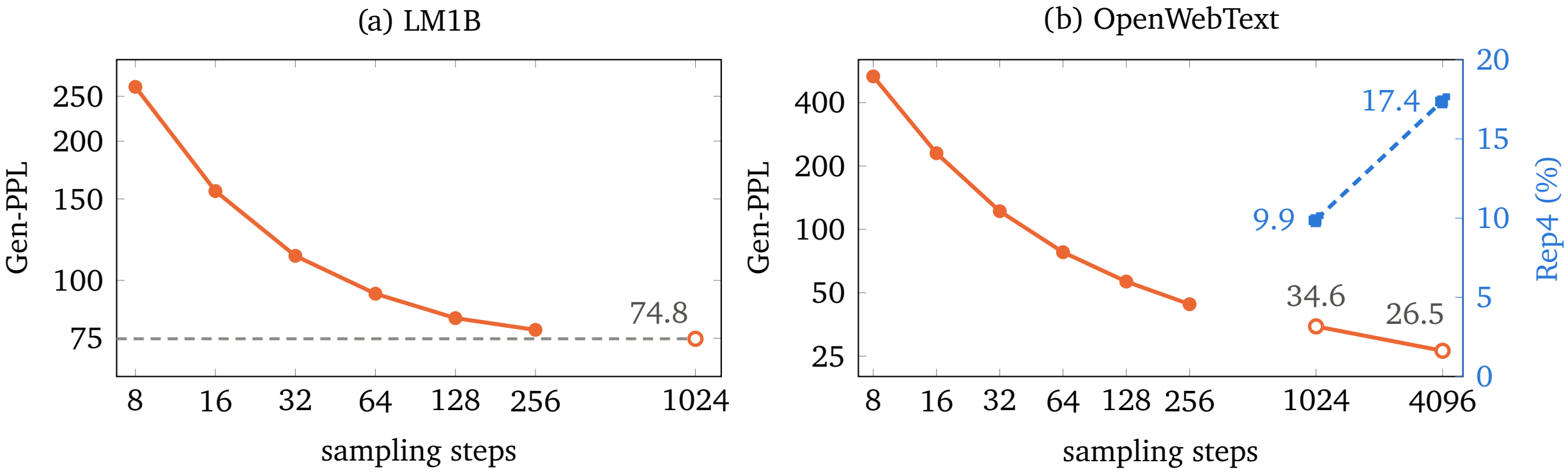
\begin{figure}[t]
\centering
\providecolor{cdblue}{HTML}{2A78D6}
\providecolor{cdorange}{HTML}{EB6834}
\providecolor{cdgray}{HTML}{8A8984}
\providecolor{cdink}{HTML}{52514E}
\begin{tikzpicture}
\pgfplotsset{
  lfsteps/.style={/pgfplots/.cd,
    scale only axis, width=.377\linewidth, height=3.28cm,
    xmin=6.8,
    minor x tick num=0, minor y tick num=0,
    tick label style={font=\footnotesize},
    label style={font=\footnotesize},
    title style={font=\footnotesize,yshift=-.5ex},
    xlabel={sampling steps},
    tick align=inside, major tick length=2.3pt,
    every axis plot/.append style={line width=1.2pt},
  },
  lfppl/.style={cdorange,mark=*,mark size=1.45pt},
  lfowt/.style={/pgfplots/.cd,xmax=5120,xtick={8,16,32,64,128,256,1024,4096},
                xticklabels={8,16,32,64,128,256,1024,4096}}
}
\begin{groupplot}[xmode=log,log basis x=2,group style={group size=2 by 1,horizontal sep=1.42cm,
                    group name=nativesteps},lfsteps,
                  ymode=log,log basis y=2,ylabel={Gen-PPL}]
\nextgroupplot[title={(a) LM1B},xmax=1280,
  xtick={8,16,32,64,128,256,1024},
  xticklabels={8,16,32,64,128,256,1024},
  ymin=62,ymax=300,ytick={75,100,150,200,250},
  yticklabels={75,100,150,200,250}]
\addplot[lfppl] coordinates {
    (8,262) (16,156) (32,113) (64,93.6) (128,82.9) (256,78.2)};
\addplot[cdgray,densely dashed,line width=.85pt,no marks]
    coordinates {(6.8,74.8) (1024,74.8)};
\addplot[lfppl,only marks,mark options={fill=white,line width=1pt},mark size=1.9pt]
    coordinates {(1024,74.8)};
\node[font=\footnotesize,anchor=south east,inner sep=1.8pt,
      text=cdink] at (axis cs:1024,78) {74.8};
\nextgroupplot[title={(b) OpenWebText},lfowt,
  ymin=20,ymax=640,ytick={25,50,100,200,400},
  yticklabels={25,50,100,200,400},ytick pos=left]
\addplot[lfppl] coordinates {
    (8,533) (16,230) (32,122) (64,77.9) (128,56.5) (256,44.1)};
\addplot[lfppl,mark options={fill=white,line width=1pt},mark size=1.9pt]
    coordinates {(1024,34.6) (4096,26.5)};
\node[font=\footnotesize,text=cdink,anchor=south]
    at (axis cs:1024,37) {34.6};
\node[font=\footnotesize,text=cdink,anchor=south east,inner sep=1pt]
    at (axis cs:4400,34) {26.5};
\end{groupplot}
\begin{axis}[xmode=log,log basis x=2,lfsteps,lfowt,at={(nativesteps c2r1.south west)},anchor=south west,
  axis x line=none,axis y line*=right,xlabel={},ymin=0,ymax=20,
  ytick={0,5,10,15,20},yticklabels={0,5,10,15,20},
  yticklabel style={font=\footnotesize,text=cdblue},
  ylabel={Rep4 (\%)},ylabel style={text=cdblue,font=\footnotesize},
  ytick style={cdblue},y axis line style={cdblue}]
\addplot[cdblue,densely dashed,mark=square*,mark size=1.6pt]
    coordinates {(1024,9.9) (4096,17.4)};
\node[font=\footnotesize,text=cdblue,anchor=east] at (axis cs:940,9.9) {9.9};
\node[font=\footnotesize,text=cdblue,anchor=east] at (axis cs:3700,17.4) {17.4};
\end{axis}
\end{tikzpicture}
\caption{\textbf{Native LangFlow sampling at different step counts.}
Gen-PPL (orange) levels off on LM1B. On OpenWebText, it falls as Rep4
(blue, right axis) rises. Open circles show separate long runs
(64 samples per step count on OpenWebText). Steps and Gen-PPL use log scales.}
\label{fig:native-steps}
\end{figure}

A natural first question is whether using more denoising steps can improve generation quality.
For LangFlow’s native sampler (rolling SC), increasing the number of steps initially lowers Gen-PPL on LM1B, but the gains diminish as the step count grows (\cref{fig:native-steps}). On OpenWebText, increasing the number of steps from 1,024 to 4,096 further lowers Gen-PPL, but within-sample entropy drops from 5.22 to 5.06 and Rep4 rises from 9.9\% to 17.4\%.

With rolling SC, however, increasing the number of steps also increases the number of feedback rounds through the draft. To isolate the effect of finer numerical integration, we therefore consider flow sampling with either no draft or a same-state draft. In both cases, the prediction depends only on the current state and noise level, so increasing the number of steps simply refines the discretization of a fixed ODE. On LM1B, increasing the number of steps from 1,024 to 4,096 changes Gen-PPL by at most 0.1 in both cases (\cref{tab:steps}).

\begin{table}[h]
\centering
\small
\caption{\textbf{Gen-PPL stabilizes with increasing integration steps.} Generative perplexity on LangFlow-LM1B (256 samples, entropy within 0.001 along each row).}
\label{tab:steps}
\begin{tabular}{@{}lccc@{}}
\toprule
steps & 1024 & 2048 & 4096 \\
\midrule
draft empty & 124.2 & 124.1 & 124.1 \\
same-state draft & 100.4 & 100.3 & 100.4 \\
\bottomrule
\end{tabular}
\end{table}

These results suggest that numerical integration error is unlikely to be the main bottleneck for flow sampling at large step counts.

\subsection{A blurry belief}
\label{sec:blurry}
\begin{figure}[t]
\centering
\begin{tikzpicture}
\begin{groupplot}[group style={group size=2 by 1, horizontal sep=1.0cm},
  width=0.52\linewidth, height=4.6cm, xmin=-4.5, xmax=-1.4, ymin=0, ymax=1, xtick={-4,-3,-2}, ytick={0,0.5,1},
  tick label style={font=\footnotesize}, label style={font=\footnotesize}, title style={font=\footnotesize, yshift=-0.5ex}, xlabel={noise level $\lambda$ (cleaner $\rightarrow$)},
  every axis plot/.append style={line width=1.2pt, no marks}, legend style={font=\footnotesize, draw=none, fill=none, column sep=8pt}]
\nextgroupplot[title={(a) flow sampling: on time}, ylabel={confidence}, legend to name=conflegend, legend columns=2]
\addplot[cdblue] coordinates {\confAnat}; \addlegendentry{on the path}
\addplot[cdorange, densely dashed] coordinates {\confBnat}; \addlegendentry{final text, re-corrupted}
\nextgroupplot[title={(b) rolling SC: ahead}, yticklabels={}]
\addplot[cdblue] coordinates {\confAroll};
\addplot[cdorange, densely dashed] coordinates {\confBroll};
\end{groupplot}
\end{tikzpicture}\\[-1pt]
\ref*{conflegend}
\caption{\textbf{Trajectory confidence and reconstruction confidence.} We compare confidence along the sampling trajectory using the sampler's draft (solid) with confidence on the re-corrupted final text using a same-state draft (dashed), averaged over 64 runs. The two agree within 0.022 for flow sampling. With rolling SC, the gap peaks at about 0.092, with higher confidence along the trajectory.}
\label{fig:conf}
\end{figure}
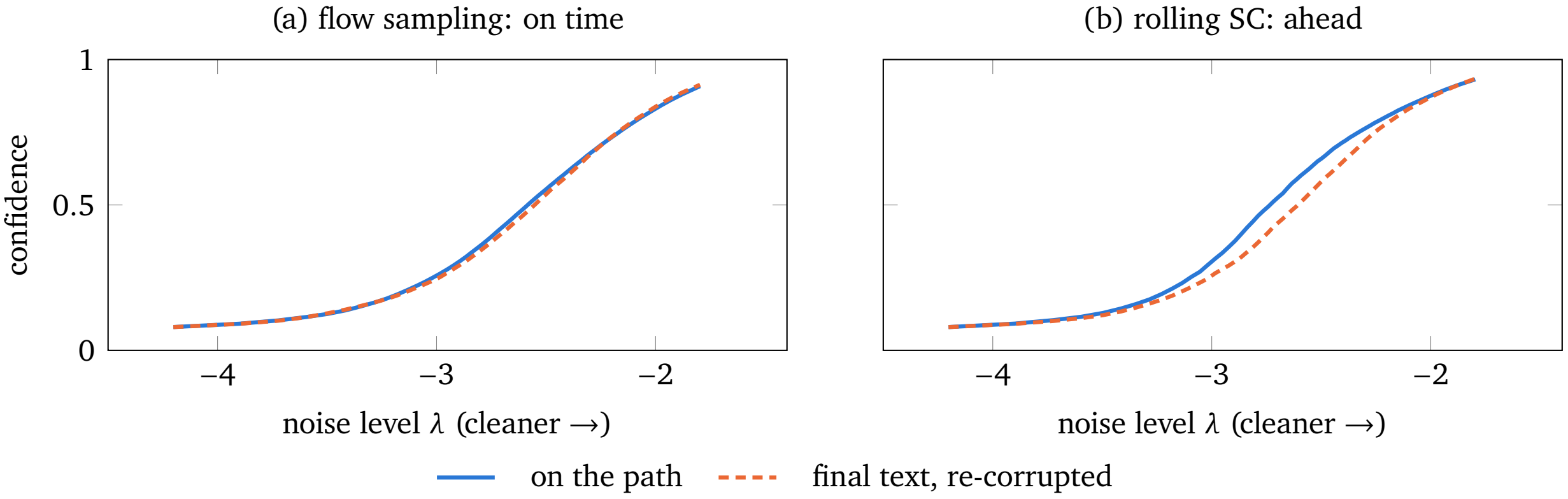

We next ask whether the flow-induced belief is consistent with the network’s denoising predictions.
Suppose that at every noise level, the network predicts the exact posterior distribution of each token under the same joint distribution over texts.
Under exact flow sampling, the trajectory state at each $\lambda$ then has the same distribution as the final text re-corrupted to $\lambda$ with fresh noise (Appendix~\ref{app:ideal}).
This gives us a simple consistency check. At each noise level, the network’s mean confidence along the sampling trajectories should match its mean confidence on the re-corrupted final texts.
For LangFlow with a same-state draft, the two mean confidences differ by at most 0.022 at every noise level tested (\cref{fig:conf}a).
For FLM, the corresponding difference is at most 0.03.

Internal consistency, however, does not guarantee that the model's belief matches the data distribution.
In the toy example of \cref{tab:toy}, the model matches the marginal distribution at each position but underestimates how strongly one token predicts the other.
Given only \texttt{new}, predicting \texttt{york} recovers the second token
with 100\% accuracy in real text but only 80\% in the model's samples.

\begin{figure}[!htbp]
\centering
\begin{tikzpicture}
\begin{axis}[width=0.66\linewidth, height=4.6cm, xmin=-4.5, xmax=-1.4, ymin=0, ymax=1, xtick={-4,-3,-2}, ytick={0,0.5,1},
  tick label style={font=\footnotesize}, label style={font=\footnotesize}, xlabel={noise level $\lambda$ (cleaner $\rightarrow$)}, ylabel={reconstructability},
  every axis plot/.append style={line width=1.2pt, no marks}, legend style={font=\footnotesize, draw=none, fill=none, at={(0.03,0.97)}, anchor=north west}]
\addplot[cdgray, smooth] coordinates {\reconreal}; \addlegendentry{real text}
\addplot[cdpurple, smooth] coordinates {\reconroll}; \addlegendentry{rolling SC samples}
\addplot[cdorange, smooth] coordinates {\reconnat}; \addlegendentry{flow samples}
\end{axis}
\end{tikzpicture}
\caption{\textbf{At lower noise levels, the model reconstructs its own flow samples less reliably than real text.} Fraction of a text's tokens recovered in one call after corruption to $\lambda$ (256 texts per source; flow sampling without a draft). Rolling SC lands on texts that the model reconstructs more reliably than its flow samples.}
\label{fig:read}
\end{figure}
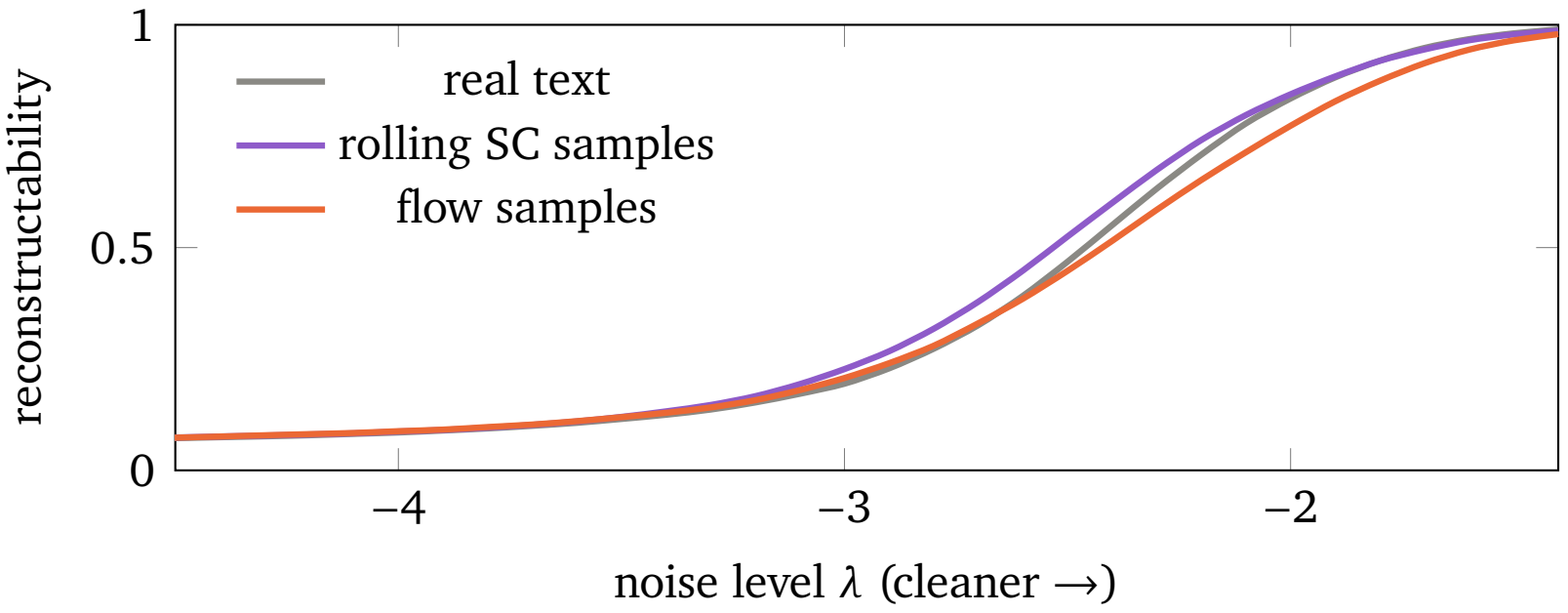

Motivated by this observation, we compare the reconstructability of draft-free flow samples and real text at the same noise levels (\cref{fig:read}).
If the belief matched the data distribution, both would yield identical expected recovery rates.
The two recovery rates are similar at high noise levels, but a gap emerges as the noise decreases.
At $\lambda=-2$, the model recovers 77\% of the tokens in flow samples versus 83\% in real text.
This gap is consistent with the surrounding tokens providing less reliable clues in flow samples than in real text, as in \cref{tab:toy}, though differences in token frequencies could also account for it. We next test whether strengthening feedback between positions during sampling improves generation.

\subsection{Cross-position feedback improves generation}
\label{sec:departing}

\paragraph{Empirical effects of rolling self-conditioning.}
LangFlow's native sampler passes the previous step's predictions as a draft. {This allows each position to respond to changes in its neighbors' predictions before those changes are fully reflected in the continuous state.}
With rolling SC, the network is more confident along the trajectory than on the final text re-corrupted to the same noise level (\cref{fig:conf}b).
Its samples are easier to reconstruct than those from draft-free flow sampling (\cref{fig:read}).
Rolling SC also substantially lowers Gen-PPL compared with same-state SC (74 vs.\ 100 on LM1B at matched entropy, and 35 vs.\ 91 on OpenWebText at 1,024 steps).

Rolling SC and draft-free flow sampling exhibit similar overall lock-in patterns over time (\cref{fig:settle}, left).
The example in \cref{fig:settle} (right) raises a more local question. Are neighboring positions more likely to lock in together under rolling SC?

\suppressfloats[t]
\begin{figure}[!htbp]
\centering
\begin{minipage}[c]{0.31\linewidth}
\centering
\begin{tikzpicture}
\begin{axis}[width=\linewidth, height=5.0cm, xmin=-4.6, xmax=-1.6, ymin=0, ymax=1, xtick={-4,-3,-2}, ytick={0,0.5,1},
  tick label style={font=\scriptsize}, label style={font=\scriptsize}, xlabel={noise level $\lambda$}, ylabel={positions settled},
  every axis plot/.append style={line width=1.1pt, no marks}, legend style={font=\tiny, draw=none, fill=white, fill opacity=0.8, text opacity=1, at={(0.5,-0.28)}, anchor=north, legend columns=1, row sep=0pt}]
\addplot[cdorange] coordinates {\Flocknat}; \addlegendentry{flow}
\addplot[cdpurple] coordinates {\Flockroll}; \addlegendentry{rolling SC}
\end{axis}
\end{tikzpicture}
\end{minipage}\hfill
\begin{minipage}[c]{0.67\linewidth}
\centering
\setlength{\tabcolsep}{2.3pt}
\begin{tabular}{@{}r p{0.42\linewidth} p{0.48\linewidth}@{}}
\toprule
$\lambda$ & \textbf{flow} & \textbf{rolling SC} \\
\midrule
\snaprowsflow
\bottomrule
\end{tabular}
\end{minipage}
\caption{\textbf{Token lock-in under draft-free flow sampling and rolling SC.} Both samplers start from the same noise and use the same 1,024 noise levels.
\emph{Left:} Fraction of positions that have locked in at each noise level (four runs, 512 positions).
\emph{Right:} Top-1 token predictions at four noise levels in one example.
\fin{Blue} tokens match the final output at the indicated step but may still change.}
\label{fig:settle}
\end{figure}

\paragraph{Source of the gain: cross-position signaling.}
Does rolling SC help because each position can reuse its own past prediction, or because it can access the past predictions of other positions?
To distinguish these effects, we randomly partition the positions into small groups at each step. Positions in the same group need not be contiguous.
For each group, we run the network on the full sequence, replacing the rolling draft with a same-state draft either inside or outside the group.
We retain only the predictions for that group and combine the predictions from all groups to update the state and the next draft.

On LM1B, with groups of 16 positions, retaining the rolling draft only outside each group preserves most of the gain (Gen-PPL 76.1 vs.\ 73.7 for full rolling SC).
Conversely, retaining it only inside each group yields virtually no improvement over same-state SC (100.2 vs.\ 100.0).
These results suggest that \emph{most of the benefit of rolling SC comes from cross-position feedback}.
Access to other positions' previous predictions alone recovers nearly all of the gain (\cref{tab:owndraft}).

To examine how this influence varies with distance, we perturb the rolling draft at a single position at $\lambda=-3.3$ and measure the resulting change in each position's predicted token distribution using KL divergence.
On LM1B, the change in predictions at adjacent positions is about 50\% of the change at the perturbed position. On OpenWebText, this ratio reaches 90\%.
On both datasets, the effect decays rapidly with distance (Appendix~\ref{app:owndraft}).

\paragraph{Neighboring tokens lock in together.}
Since cross-position feedback is strongest between nearby positions, we now test whether neighboring tokens also tend to lock in together.
We use this tendency as a proxy for local coordination.
If many tokens settle within a narrow range of noise levels, even distant tokens may lock in together by chance.
We therefore use distant pairs within the same run as a baseline.
We consider two positions to lock in together if their lock-in levels differ by at most $0.02$ in $\lambda$.
We define the \emph{near-to-far ratio} as the probability of locking in together for near pairs (1--3 positions apart) divided by that for far pairs (32--64 positions apart).

On LM1B, near pairs are 3.8 times as likely as far pairs to lock in together under rolling SC, compared with 1.3 times without a draft and 1.6 times with same-state SC.
The same pattern holds on OpenWebText, with corresponding ratios of 2.5, 1.2, and 1.5 (\cref{app:sync}).
These results suggest that feedback across denoising steps helps neighboring positions coordinate their decisions.

\subsection{Sharpening each position is not enough}
\label{sec:temp}

Can we achieve similar coordination simply by making each position's prediction more confident?
A natural approach is to lower the sampling temperature $T$, which sharpens each position's predicted token distribution before computing $\xhat$.
On LM1B, lowering $T$ from 1 to 0.7 in draft-free flow sampling shifts the median lock-in level from $-2.71$ to $-2.92$, even earlier than under rolling SC ($-2.84$).
Yet the near-to-far ratio increases only from 1.3 to 1.4, well below 3.8 under rolling SC (\cref{app:sync}).

The toy model in \cref{tab:toy} illustrates why sharpening alone is insufficient.
Even at $T=0.2$, the model still generates mismatched pairs 12\% of the time, down from 20\% at $T=1$.
Sharpening each position separately still allows one position to commit to \emph{new} while the other commits to \emph{diego}.
Lowering the temperature also comes at a cost.
For LangFlow's native sampler on LM1B, reducing $T$ from 1 to 0.65 lowers entropy from 4.30 to 4.04 and increases Rep4 from 0.18\% to 1.0\% (\cref{tab:matched}).

Lowering the temperature can make individual positions settle earlier without substantially improving coordination between them.
In the two-position example, we would like a sampler to strengthen a small preference for \texttt{new york} while weakening one for \texttt{new diego}.
Rolling SC allows neighboring positions to influence one another through the draft.
How can we strengthen this feedback without relying on a draft?

\section{CDLM-Solver: Sampling Beyond the Probability Flow}
\label{sec:method}

In both LangFlow and FLM, the denoiser reads the entire sequence at each step.
A change written into the continuous state at one position can therefore influence the next prediction at another, whose response can in turn reinforce the original change.
CDLM-Solver strengthens this feedback by extrapolating changes in the model's predictions before updating the state.

We first study this mechanism in isolation through ordinary extrapolation without a draft (\cref{sec:extrap}).
A parameter we call the \emph{lead} controls the strength of the feedback.
Our analysis shows how the dependencies learned by the model determine which small perturbations of an undecided state are amplified first as the lead increases (\cref{sec:commit}).

This analysis guides the design of our few-step sampler.
We concentrate network evaluations in a \emph{commitment window}, a range of noise levels where small preferences can grow while neighboring positions can still influence one another (\cref{sec:window}).
Stronger feedback, however, can also amplify preferences induced by the initial noise and encourage excessive copying.
We develop corrections for both effects (\cref{sec:noise}) and combine them with extrapolation in the full sampler (\cref{sec:full}).
\Cref{alg:decoder} compares CDLM-Solver with native sampling on LangFlow.

\subsection{Strengthening cross-position feedback}
\label{sec:extrap}

Consider again the two-position example in \cref{tab:toy}. As the prediction at the first position shifts toward \texttt{new}, we would like the second position to respond by favoring \texttt{york} more strongly.
Under flow sampling, the written part $\xbar_k$ moves only a fraction $1-e^{-h_k}$ of the way toward the current predicted mean $\xhat_k$ (\cref{eq:split}).
Extrapolating the shift toward \texttt{new} makes it more visible to the second position on the next call.

Specifically, we replace $\xhat_k$ with the extrapolated target
\begin{equation}
q_k = \xhat_k + g_k\,\big(\xhat_k-\xhat_{k-1}\big),
\qquad
g_k = \frac{H+h_k/2}{\lambda_k-\lambda_{k-1}}.
\label{eq:ordinary}
\end{equation}
We use the two most recent predictions to estimate how fast the predicted mean changes with $\lambda$.
We then extrapolate at this rate to a point $H$ units of $\lambda$ beyond the midpoint of the next step.
Here $H\ge 0$ is the \emph{lead}. At the first step, we set $q_1=\xhat_1$.
The state update then becomes
\begin{equation}
\begin{aligned}
\xbar_{k+1} &= e^{-h_k}\xbar_k+(1-e^{-h_k})q_k,\\
z_{k+1} &= \frac{\sigma_{k+1}}{\sigma_k}z_k+\alpha_{k+1}(1-e^{-h_k})q_k.
\end{aligned}
\label{eq:targetupdate}
\end{equation}
This update requires no additional network evaluation.

We call \cref{eq:ordinary} \emph{ordinary extrapolation}.
At $H=0$, it recovers the midpoint target of DPM-Solver++ (2M)~\citep{lu2022dpmpp}.
For a smooth prediction trajectory and a fixed $H$, the small-step limit of \cref{eq:ordinary} is
\[
q = \xhat + H\,\dot{\xhat},
\]
where the dot denotes differentiation with respect to $\lambda$.
The midpoint correction vanishes as the grid is refined.
For a fixed $H>0$, the term $H\dot{\xhat}$ persists, so extrapolation can change the underlying dynamics even in the small-step limit.
On a uniform grid, ordinary extrapolation has the same form as LA-DDIM~\citep{zhang2023lookahead} (\cref{app:baselines}).
We use the lead to control which changes in the prediction grow over successive calls.

We first compare extrapolation with temperature reduction (\cref{sec:temp}).
In the toy example, ordinary extrapolation with $H=3$ reduces the fraction of mismatched pairs from 20\% to 6\%, compared with 12\% for flow sampling at $T=0.2$.
On draft-free LangFlow-LM1B at 1024 NFEs, ordinary extrapolation achieves a Gen-PPL of 55.9, compared with 88.6 for temperature reduction at nearly matched within-sample entropy (4.22 vs.\ 4.21, \cref{fig:split}).
Why can an update applied separately at each position help neighboring positions settle together?

\subsection{How feedback leads to collective decisions}
\label{sec:commit}

A slight preference for \texttt{new} can make \texttt{york} more likely on the next call.
The stronger prediction of \texttt{york} can in turn reinforce \texttt{new}.
How strong must this feedback be for a preference for \texttt{new york} to grow while a preference for \texttt{new diego} fades?

\paragraph{The feedback loop.}
Consider ordinary extrapolation without a draft on a uniform grid of spacing $h$ in $\lambda$.
For fixed initial noise $\varepsilon_0$, write $\xhat_k=F(\xbar_k,\lambda_k)$. To understand how a change in the prediction influences the next prediction, we first examine how it changes the state read by the denoiser.
Combining \Cref{eq:ordinary,eq:targetupdate}, we obtain
\[
\xbar_{k+1}-\xbar_k
= (1-e^{-h})(\xhat_k-\xbar_k)
  + \gamma_h(\xhat_k-\xhat_{k-1}),
\]
where $\gamma_h=(1-e^{-h})(H/h+1/2)$ and we set $\xhat_0=\xhat_1$ to account for the first step.
The first term is the usual flow update.
The second feeds the change in the prediction back into the state that the denoiser reads on the next call.

To isolate this feedback, suppose for a moment that we omit the flow update. The state would then change by exactly $\gamma_h$ times the change in the prediction, leaving $\xbar_k-\gamma_h\xhat_{k-1}$ unchanged.
This motivates defining $w_k=\xbar_k-\gamma_h\xhat_{k-1}$. Restoring the flow update, we can rewrite the dynamics exactly as
\begin{equation}
\begin{aligned}
w_{k+1} &= w_k+(1-e^{-h})(\xhat_k-\xbar_k),\\
\xbar_{k+1} &= w_{k+1}+\gamma_h F(\xbar_k,\lambda_k).
\end{aligned}
\label{eq:fast}
\end{equation}
For bounded states, $w$ and $\lambda$ change by only $O(h)$ per step, while the weight $\gamma_h$ on the latest prediction approaches $H$ as $h\to0$.
We can therefore ask whether feedback alone can amplify a small preference before the noise level and $w$ change appreciably.
To study this local question, we temporarily hold $w$ and $\lambda$ fixed and consider the map
\[
\mathcal T(\xbar)=w+\gamma_h F(\xbar,\lambda).
\]
In actual sampling, both $w$ and $\lambda$ are updated at every step.

In the two-position example, suppose neither city has an initial advantage. By symmetry, both positions remain undecided under repeated feedback, making the undecided state a fixed point of $\mathcal T$.
What happens if we slightly perturb this balance? A preference for \texttt{new york} and one for \texttt{new diego} perturb the same fixed point in different directions.
Studying its stability tells us which preferences grow and which fade over successive rounds of feedback.

\begin{proposition}[Local stability of the feedback loop]
\label{prop:amplification}
Suppose the denoiser returns the exact posterior mean under Gaussian corruption with equal-norm token embeddings.
At a fixed point $\xbar_*$ of the frozen map $\mathcal T$, let $\Sigma$ be the posterior covariance of the embedded sequence and $J=\partial F/\partial\xbar$ the~denoiser~Jacobian. The Jacobian of $\mathcal T$ at $\xbar_*$ is
\[
D\mathcal T(\xbar_*)=\gamma_h J=\gamma_h e^{2\lambda}\Sigma.
\]
Along an eigenvector of $\Sigma$ with eigenvalue $s$, a small perturbation grows to first order if $\gamma_h e^{2\lambda}s>1$ and decays if $\gamma_h e^{2\lambda}s<1$.
The fixed point is locally attracting if $\gamma_h\rho(J)<1$ and unstable if $\gamma_h\rho(J)>1$, where $\rho(J)$ is the largest eigenvalue of $J$.
At equality, linearization alone does not determine stability. \textup{(Proof~in~Appendix~\ref{app:feedback}.)}
\end{proposition}

\textbf{\emph{How does feedback build up?}} Can feedback have a large effect even when the fixed point is stable?
Along an eigenvector of $\Sigma$ with eigenvalue $s$, let $m=\gamma_h e^{2\lambda}s$ denote the feedback multiplier.
In the linearized dynamics, a one-time perturbation of $\xbar$ in this direction is scaled by $m^n$ after $n$ rounds.
Now compare two iterations starting at $\xbar_*$ with fixed inputs $w$ and $w+\delta w$, where $\delta w$ lies in the same direction.
To first order, each round multiplies the previous difference by $m$ and adds $\delta w$, giving a gain of $1+m+\cdots+m^{n-1}$ after $n$ rounds.
For $m<1$, the one-time perturbation fades, while the gain approaches $1/(1-m)$, which becomes large as $m$ approaches one from below (see Appendix~\ref{app:feedback} for the continuous limit).

The lead contributes the same factor $\gamma_h$ to every one-step multiplier.
At a given fixed point, the largest multiplier corresponds to a direction of greatest posterior variance.
Since $\Sigma$ captures dependencies across positions, such a direction can represent a preference for a particular combination of tokens.

\paragraph{Which pairs are reinforced?}
Return to \cref{tab:toy} and set $w=\varepsilon_0=0$ so that neither compatible pair has an initial advantage.
The origin, where both positions are undecided, is a fixed point at every noise level.
There the posterior coincides with the model's belief.
Recall that \texttt{new} and \texttt{york} are encoded as $+1$, and \texttt{san} and \texttt{diego} as $-1$.
Both positions have mean zero, and their signs agree with probability $0.8$ and differ with probability $0.2$.
The posterior covariance is therefore
\[
\Sigma=\begin{pmatrix}1&0.6\\0.6&1\end{pmatrix}.
\]

\begin{figure}[!htbp]
\centering
\begin{tikzpicture}
\begin{groupplot}[group style={group size=2 by 1,horizontal sep=1.65cm},
  width=0.49\linewidth,height=4.8cm,
  tick label style={font=\footnotesize}, label style={font=\footnotesize}, title style={font=\footnotesize,yshift=-0.6ex},
  every axis plot/.append style={line width=1.2pt,no marks},
  legend style={font=\footnotesize,draw=none,fill=none,at={(0.03,0.98)},anchor=north west}]
\nextgroupplot[title={(a) Which preference grows?},xlabel={steps at a fixed noise level},ylabel={mean at the first position},
  xmin=0,xmax=32,xtick={0,8,16,24,32},ymin=-0.035,ymax=0.7,ytick={0,0.2,0.4,0.6},
  legend style={font=\scriptsize,draw=none,fill=none,at={(0.02,0.98)},anchor=north west,row sep=0pt}]
\addplot[cdblue] coordinates {(0,0.10000000) (1,0.10951741) (2,0.11983594) (3,0.13099102) (4,0.14300970) (5,0.15590727) (6,0.16968344) (7,0.18431819) (8,0.19976744) (9,0.21595922) (10,0.23279057) (11,0.25012615) (12,0.26779913) (13,0.28561496) (14,0.30335836) (15,0.32080328) (16,0.33772520) (17,0.35391417) (18,0.36918724) (19,0.38339845) (20,0.39644507) (21,0.40826980) (22,0.41885868) (23,0.42823587) (24,0.43645630) (25,0.44359740) (26,0.44975104) (27,0.45501637) (28,0.45949402) (29,0.46328171) (30,0.46647129) (31,0.46914689) (32,0.47138405)}; \addlegendentry{\texttt{new york}, $\mu=1.1$}
\addplot[cdorange,dashed] coordinates {(0,0.10000000) (1,0.08973520) (2,0.08057020) (3,0.07237451) (4,0.06503649) (5,0.05845984) (6,0.05256083) (7,0.04726619) (8,0.04251153) (9,0.03823997) (10,0.03440112) (11,0.03095019) (12,0.02784730) (13,0.02505683) (14,0.02254696) (15,0.02028922) (16,0.01825808) (17,0.01643066) (18,0.01478641) (19,0.01330691) (20,0.01197559) (21,0.01077758) (22,0.00969949) (23,0.00872930) (24,0.00785619) (25,0.00707044) (26,0.00636330) (27,0.00572690) (28,0.00515416) (29,0.00463871) (30,0.00417481) (31,0.00375731) (32,0.00338157)}; \addlegendentry{\texttt{new york}, $\mu=0.9$}
\addplot[cdpurple,densely dotted,line width=1.4pt] coordinates {(0,0.10000000) (1,0.02753460) (2,0.00757274) (3,0.00208252) (4,0.00057269) (5,0.00015749) (6,0.00004331) (7,0.00001191) (8,0.00000328) (9,0.00000090) (10,0.00000025) (11,0.00000007) (12,0.00000002) (13,0.00000001) (14,0.00000000) (15,0.00000000) (16,0.00000000) (17,0.00000000) (18,0.00000000) (19,0.00000000) (20,0.00000000) (21,0.00000000) (22,0.00000000) (23,0.00000000) (24,0.00000000) (25,0.00000000) (26,0.00000000) (27,0.00000000) (28,0.00000000) (29,0.00000000) (30,0.00000000) (31,0.00000000) (32,0.00000000)}; \addlegendentry{\texttt{new diego}, $\mu=1.1$}

\nextgroupplot[title={(b) Fixed points along $(1,1)$},xlabel={multiplier $\mu$ at the origin},ylabel={predicted mean $t$},
  xmin=0.8,xmax=1.2,xtick={0.8,0.9,1,1.1,1.2},ymin=-1,ymax=1,ytick={-1,-0.5,0,0.5,1}]
\addplot[cdgray,densely dashed] coordinates {(1,0) (1.2,0)};
\addplot[cdink] coordinates {(0.8,0) (1,0)};
\addplot[cdblue] coordinates {(1,0.000000) (1.00005,0.011199) (1.00018,0.022396) (1.00041,0.033586) (1.00073,0.044767) (1.00114,0.055936) (1.00165,0.067090) (1.00224,0.078225) (1.00292,0.089339) (1.0037,0.100428) (1.00457,0.111491) (1.00553,0.122523) (1.00657,0.133522) (1.00771,0.144485) (1.00894,0.155410) (1.01026,0.166293) (1.01167,0.177132) (1.01317,0.187925) (1.01476,0.198667) (1.01644,0.209358) (1.01821,0.219994) (1.02007,0.230573) (1.02201,0.241093) (1.02405,0.251551) (1.02617,0.261946) (1.02838,0.272274) (1.03067,0.282533) (1.03306,0.292723) (1.03553,0.302840) (1.03809,0.312882) (1.04073,0.322849) (1.04347,0.332737) (1.04628,0.342546) (1.04918,0.352274) (1.05217,0.361919) (1.05524,0.371479) (1.05839,0.380954) (1.06163,0.390342) (1.06495,0.399641) (1.06836,0.408851) (1.07185,0.417971) (1.07541,0.426998) (1.07906,0.435933) (1.0828,0.444775) (1.08661,0.453522) (1.0905,0.462174) (1.09447,0.470730) (1.09852,0.479190) (1.10265,0.487553) (1.10686,0.495818) (1.11114,0.503986) (1.1155,0.512055) (1.11994,0.520026) (1.12446,0.527899) (1.12905,0.535672) (1.13371,0.543347) (1.13845,0.550923) (1.14327,0.558400) (1.14815,0.565778) (1.15311,0.573057) (1.15815,0.580238) (1.16325,0.587320) (1.16843,0.594304) (1.17367,0.601190) (1.17899,0.607979) (1.18437,0.614672) (1.18983,0.621267) (1.19535,0.627766) (1.20094,0.634170) (1.2066,0.640479) (1.21232,0.646694) (1.21811,0.652814) (1.22397,0.658842) (1.22989,0.664777) (1.23587,0.670621) (1.24192,0.676373) (1.24803,0.682035) (1.2542,0.687608) (1.26044,0.693092) (1.26673,0.698489) (1.27309,0.703799) (1.27951,0.709022) (1.28599,0.714160) (1.29252,0.719214) (1.29912,0.724185) (1.30577,0.729073) (1.31248,0.733880) (1.31924,0.738606) (1.32606,0.743253) (1.33294,0.747821) (1.33987,0.752312) (1.34686,0.756725) (1.3539,0.761063) (1.36099,0.765327) (1.36813,0.769516) (1.37533,0.773633) (1.38258,0.777679) (1.38988,0.781653) (1.39722,0.785558) (1.40462,0.789394) (1.41207,0.793162)};
\addplot[cdblue] coordinates {(1,0.000000) (1.00005,-0.011199) (1.00018,-0.022396) (1.00041,-0.033586) (1.00073,-0.044767) (1.00114,-0.055936) (1.00165,-0.067090) (1.00224,-0.078225) (1.00292,-0.089339) (1.0037,-0.100428) (1.00457,-0.111491) (1.00553,-0.122523) (1.00657,-0.133522) (1.00771,-0.144485) (1.00894,-0.155410) (1.01026,-0.166293) (1.01167,-0.177132) (1.01317,-0.187925) (1.01476,-0.198667) (1.01644,-0.209358) (1.01821,-0.219994) (1.02007,-0.230573) (1.02201,-0.241093) (1.02405,-0.251551) (1.02617,-0.261946) (1.02838,-0.272274) (1.03067,-0.282533) (1.03306,-0.292723) (1.03553,-0.302840) (1.03809,-0.312882) (1.04073,-0.322849) (1.04347,-0.332737) (1.04628,-0.342546) (1.04918,-0.352274) (1.05217,-0.361919) (1.05524,-0.371479) (1.05839,-0.380954) (1.06163,-0.390342) (1.06495,-0.399641) (1.06836,-0.408851) (1.07185,-0.417971) (1.07541,-0.426998) (1.07906,-0.435933) (1.0828,-0.444775) (1.08661,-0.453522) (1.0905,-0.462174) (1.09447,-0.470730) (1.09852,-0.479190) (1.10265,-0.487553) (1.10686,-0.495818) (1.11114,-0.503986) (1.1155,-0.512055) (1.11994,-0.520026) (1.12446,-0.527899) (1.12905,-0.535672) (1.13371,-0.543347) (1.13845,-0.550923) (1.14327,-0.558400) (1.14815,-0.565778) (1.15311,-0.573057) (1.15815,-0.580238) (1.16325,-0.587320) (1.16843,-0.594304) (1.17367,-0.601190) (1.17899,-0.607979) (1.18437,-0.614672) (1.18983,-0.621267) (1.19535,-0.627766) (1.20094,-0.634170) (1.2066,-0.640479) (1.21232,-0.646694) (1.21811,-0.652814) (1.22397,-0.658842) (1.22989,-0.664777) (1.23587,-0.670621) (1.24192,-0.676373) (1.24803,-0.682035) (1.2542,-0.687608) (1.26044,-0.693092) (1.26673,-0.698489) (1.27309,-0.703799) (1.27951,-0.709022) (1.28599,-0.714160) (1.29252,-0.719214) (1.29912,-0.724185) (1.30577,-0.729073) (1.31248,-0.733880) (1.31924,-0.738606) (1.32606,-0.743253) (1.33294,-0.747821) (1.33987,-0.752312) (1.34686,-0.756725) (1.3539,-0.761063) (1.36099,-0.765327) (1.36813,-0.769516) (1.37533,-0.773633) (1.38258,-0.777679) (1.38988,-0.781653) (1.39722,-0.785558) (1.40462,-0.789394) (1.41207,-0.793162)};
\node[anchor=east,font=\footnotesize] at (axis cs:1.19,0.82) {\texttt{new york}};
\node[anchor=east,font=\footnotesize] at (axis cs:1.19,-0.82) {\texttt{san diego}};
\end{groupplot}
\end{tikzpicture}
\caption{\textbf{A blurry belief can still distinguish compatible pairs.} We hold $w=\varepsilon_0=0$ in the model of \cref{tab:toy}. (a) We start with predicted means $(0.1,0.1)$ for \texttt{new york} or $(0.1,-0.1)$ for \texttt{new diego}. At $\mu=1.1$, only the preference for the compatible pair grows. (b) As $\mu$ crosses one, the origin loses stability (dashed) and two attracting fixed points appear (solid). See \cref{app:feedback} for the derivation.}

\label{fig:pair}
\end{figure}
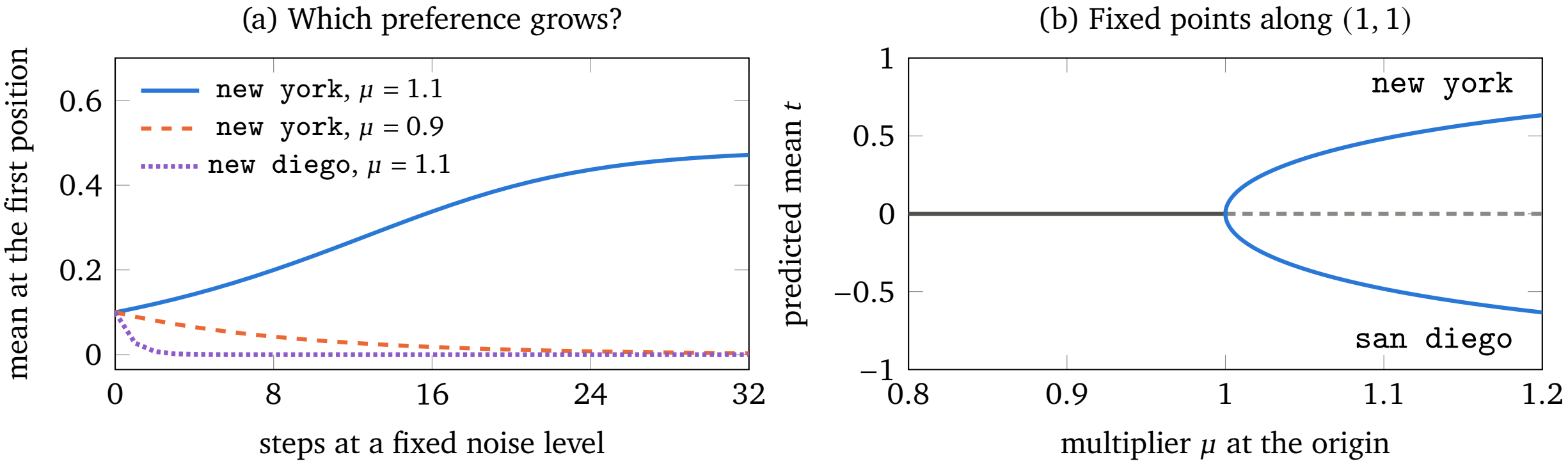

A shift along $(1,1)$ favors \texttt{new york} or \texttt{san diego}, while a shift along $(1,-1)$ favors a mismatched pair.
By \Cref{prop:amplification}, the corresponding multipliers are
\[
\mu=1.6\gamma_h e^{2\lambda}
\qquad\text{and}\qquad
0.4\gamma_h e^{2\lambda}=\mu/4 .
\]
At $\mu=0.9$, the linearized gain for a sustained shift in $w$ approaches $10$ along $(1,1)$ and about $1.29$ along $(1,-1)$.
With $w$ held at zero, however, a one-time perturbation toward \texttt{new york} still decays at this same $\mu$ (\cref{fig:pair}a).

For $1<\mu<4$, a small preference for a compatible pair grows while one for a mismatched pair decays (\cref{fig:pair}a, $\mu=1.1$).
As $\mu$ increases past one, the origin loses stability and two attracting fixed points emerge, one favoring each compatible pair (\cref{fig:pair}b and Appendix~\ref{app:feedback}).

Although the model in~\cref{tab:toy} overestimates the probability of mismatches, it still assigns each compatible pair four times the probability of each mismatched pair.
In this example, the same factor of four separates the two feedback multipliers.
If the positions were independent with the same marginals, the multipliers would coincide and no such interval would exist.

\paragraph{Can lowering the temperature produce the same selective growth?}
Near the undecided state in this example, it can.
For $\gamma_h>1$, consider flow sampling at temperature $T=1/\gamma_h$.
If $m$ is either multiplier of the frozen map at the origin, the corresponding multiplier for one flow step satisfies
\[
m_{\mathrm{flow}}-1=(1-e^{-h})(m-1)
\]
(Appendix~\ref{app:feedback}).
Thus both updates agree on which perturbations grow and which decay. However, the change in a perturbation over one flow step is only a fraction $1-e^{-h}$ of that under one iteration of the frozen map.
This fraction vanishes as the grid is refined.

\paragraph{Do neighboring tokens lock in together?}
The analysis above describes how a small preference can grow near an undecided state.
During sampling, however, the preferred token at a position can still change as the noise level evolves.
We therefore examine whether neighboring positions settle on their final tokens at nearly the same noise level, a pattern we call \emph{collective commitment}.
We measure this tendency using the near-to-far ratio from \cref{sec:departing}.
This ratio alone cannot establish whether the selected tokens are compatible.

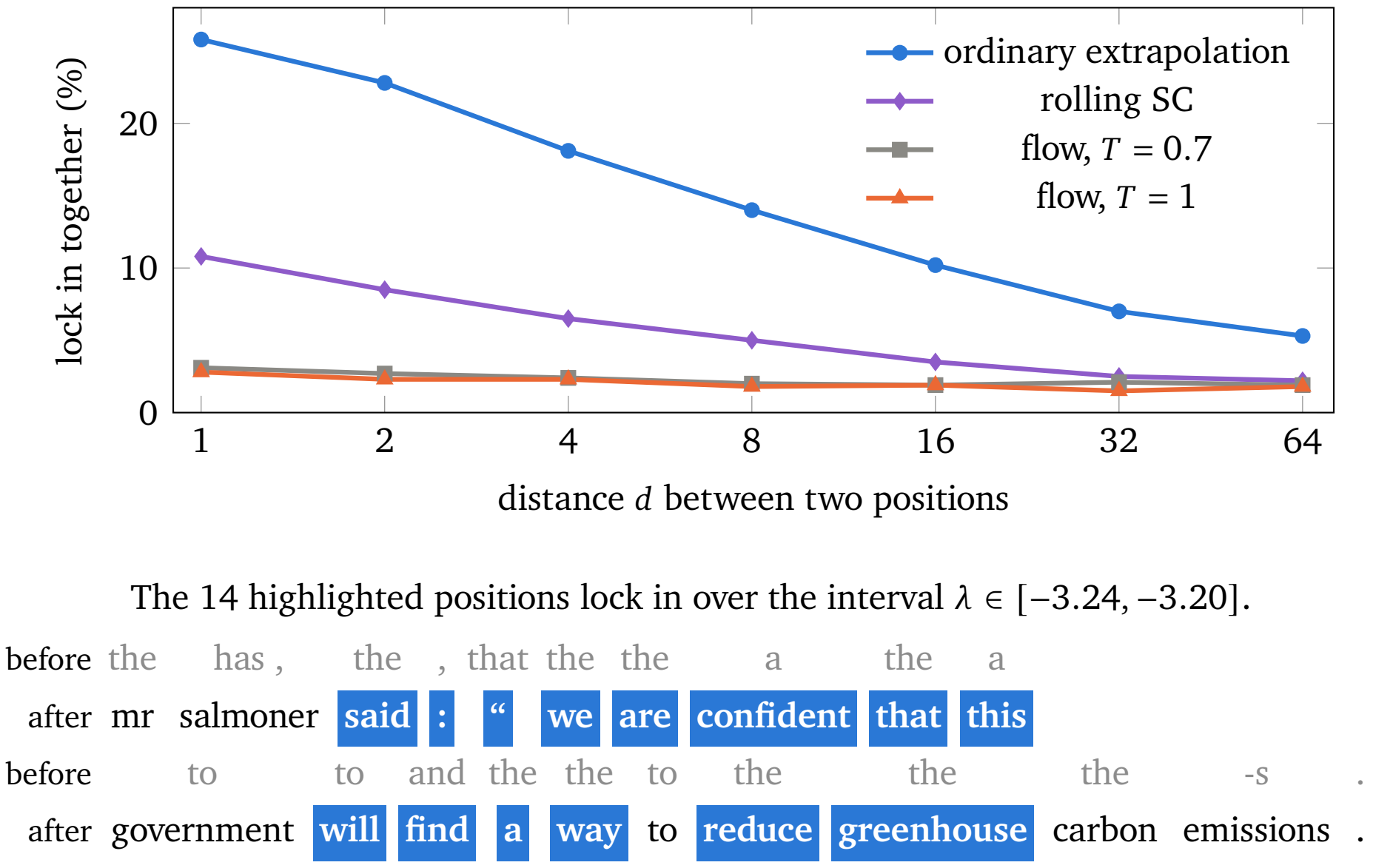
\begin{figure}[!htbp]
\centering
\begin{tikzpicture}
\begin{axis}[width=0.72\linewidth, height=5.2cm, xmode=log, log basis x=2, xmin=0.9, xmax=72, xtick={1,2,4,8,16,32,64}, xticklabels={1,2,4,8,16,32,64}, ymin=0, ymax=28,
  tick label style={font=\footnotesize}, label style={font=\footnotesize}, xlabel={distance $d$ between two positions}, ylabel={lock in together (\%)},
  every axis plot/.append style={line width=1.2pt, mark size=1.4pt}, legend style={font=\footnotesize, draw=none, fill=none, at={(0.98,0.97)}, anchor=north east}]
\addplot[cdblue, mark=*] coordinates {(1,25.8) (2,22.8) (4,18.1) (8,14.0) (16,10.2) (32,7.0) (64,5.3)}; \addlegendentry{ordinary extrapolation}
\addplot[cdpurple, mark=diamond*] coordinates {(1,10.8) (2,8.5) (4,6.5) (8,5.0) (16,3.5) (32,2.5) (64,2.2)}; \addlegendentry{rolling SC}
\addplot[cdgray, mark=square*] coordinates {(1,3.1) (2,2.7) (4,2.4) (8,2.0) (16,1.9) (32,2.1) (64,1.9)}; \addlegendentry{flow, $T=0.7$}
\addplot[cdorange, mark=triangle*] coordinates {(1,2.8) (2,2.3) (4,2.3) (8,1.8) (16,1.9) (32,1.5) (64,1.8)}; \addlegendentry{flow, $T=1$}
\end{axis}
\end{tikzpicture}\\[6pt]
{\footnotesize The \syncnlock{} highlighted positions lock in over the interval $\lambda\in[\synclama,\synclamb]$.}\\[3pt]
\setlength{\tabcolsep}{1.6pt}\setlength{\fboxrule}{0.4pt}
\syncrows
\caption{\textbf{Neighboring tokens often lock in together under extrapolation.} The curves show the fraction of pairs at distance $d$ that lock in within $0.02$ of each other in $\lambda$ (LangFlow-LM1B, 64 runs, \cref{tab:sync}). Only rolling SC uses a draft. The example shows predictions before and after lock-in.}
\label{fig:sync}
\end{figure}

On LangFlow-LM1B, ordinary extrapolation without a draft raises the near-to-far ratio from 1.3 under flow sampling to 3.9, close to 3.8 for rolling SC.
For comparison, flow sampling at the fixed temperature $T=0.7$ used in \cref{sec:temp} gives a ratio of 1.4 (\cref{fig:sync}).
Under both extrapolation and rolling SC, the probability of locking in together falls with distance over the first 8--16 positions.

Although the near-to-far ratios are similar, 23\% of nearby pairs lock in together under extrapolation, compared with 9\% under rolling SC.
Lock-in levels are also more concentrated under extrapolation, with an interquartile range of 0.29 in $\lambda$, compared with 0.68 under rolling SC.
This concentration suggests that we could focus our evaluations on the narrow range of noise levels where \mbox{these decisions form.}

\subsection{Concentrating evaluations in the commitment window}
\label{sec:window}

Lock-in tells us, in hindsight, when a position's preferred token changed for the last time.
The feedback that shaped this choice may have begun several steps earlier.
We therefore aim to open the \emph{commitment window} when feedback becomes strong enough to sustain an emerging preference and to close it when positions begin to reinforce their own choices more strongly than one another's.

\paragraph{When should we start?}
We would like to start as early as possible while feedback is strong enough to sustain an emerging preference.
In the two-position example, the tenfold gain at $\mu=0.9$ requires many rounds of feedback with a sustained shift in $w$ (\cref{sec:commit}).
A one-time preference for \texttt{new~york} still fades.
At $\mu=1$, feedback preserves this preference to first order.
Just above one, each round strengthens it.
We therefore use this transition as a reference for when to start.

More generally, \Cref{prop:amplification} gives the largest feedback multiplier at a fixed point as $\gamma_h\rho(J)$.
Using this criterion to choose the window would be circular because the step size $h$ itself depends on the window endpoints.
We therefore use the small-step limit $\gamma_h\to H$ to obtain a grid-independent reference~threshold
\[
H\rho(J)=1.
\]

To locate this crossing in advance, we use states along draft-free flow trajectories as proxies for those visited under extrapolation. These states need not be close to a fixed point of the actual sampling dynamics.
At each probe $(\xbar,\lambda)$, choosing $w=\xbar-\gamma_h F(\xbar,\lambda)$ makes $\xbar$ a fixed point of the corresponding frozen map without changing the local feedback Jacobian $\gamma_h J$.

\begin{figure}[!htbp]
\centering
\begin{tikzpicture}
\begin{groupplot}[group style={group size=3 by 1, horizontal sep=1.2cm},
  width=0.36\linewidth, height=4.6cm, tick label style={font=\scriptsize}, label style={font=\scriptsize}, title style={font=\scriptsize, yshift=-0.5ex}, xlabel={$\lambda$},
  legend style={font=\scriptsize, draw=none, fill=none, column sep=7pt}]
\nextgroupplot[title={(a) top eigenvalue $\rho(J)$}, xmin=-4.9, xmax=-1.3, ymode=log, ymin=0.002, ymax=30, xtick={-4,-3,-2}, legend to name=windowlegend, legend columns=4]
\fill[cdgreen!12] (axis cs:-3.637,0.002) rectangle (axis cs:-1.964,30);
\addplot[cdblue, mark=*, mark size=0.9pt, line width=1pt, forget plot] coordinates {\rhoJ};
\addplot[cdgray, densely dashed, domain=-4.9:-1.3] {1/3}; \addlegendentry{$1/H$}
\addlegendimage{cdgray, line width=1pt}\addlegendentry{native evaluations}
\addlegendimage{cdorange, line width=1pt}\addlegendentry{flow lock-ins}
\addlegendimage{cdblue, line width=1pt}\addlegendentry{extrapolation lock-ins}
\nextgroupplot[title={(b) same-position contribution}, xmin=-4.9, xmax=-1.3, ymin=0, ymax=1.05, xtick={-4,-3,-2}, ytick={0,0.5,1}]
\fill[cdgreen!12] (axis cs:-3.637,0) rectangle (axis cs:-1.964,1.05);
\addplot[cdorange, mark=*, mark size=0.9pt, line width=1pt] coordinates {\diagJ};
\addplot[cdgray, densely dashed, domain=-4.9:-1.3] {0.5};
\nextgroupplot[title={(c) evaluations and lock-ins}, xmin=-7.5, xmax=-1.2, ymin=0, xtick={-7,-5,-3}, yticklabel style={/pgf/number format/fixed}, ylabel={share}]
\fill[cdgreen!12] (axis cs:-3.637,0) rectangle (axis cs:-1.964,0.3);
\addplot[cdgray, line width=1pt, no marks] coordinates {\wcalls};
\addplot[cdorange, line width=1pt, no marks] coordinates {\wlocknat};
\addplot[cdblue, line width=1pt, no marks] coordinates {\wlockext};
\end{groupplot}
\end{tikzpicture}\\[2pt]
\ref*{windowlegend}
\caption{\textbf{The commitment window on LangFlow-LM1B.} Panels (a) and (b) show medians over eight draft-free flow runs. Shading runs from the $1/H$ crossing ($H=3$) to the first subsequent probe with a same-position contribution of at least $0.5$. Panel (c) compares the native evaluation schedule with the distributions of lock-in levels.}
\label{fig:window}
\end{figure}
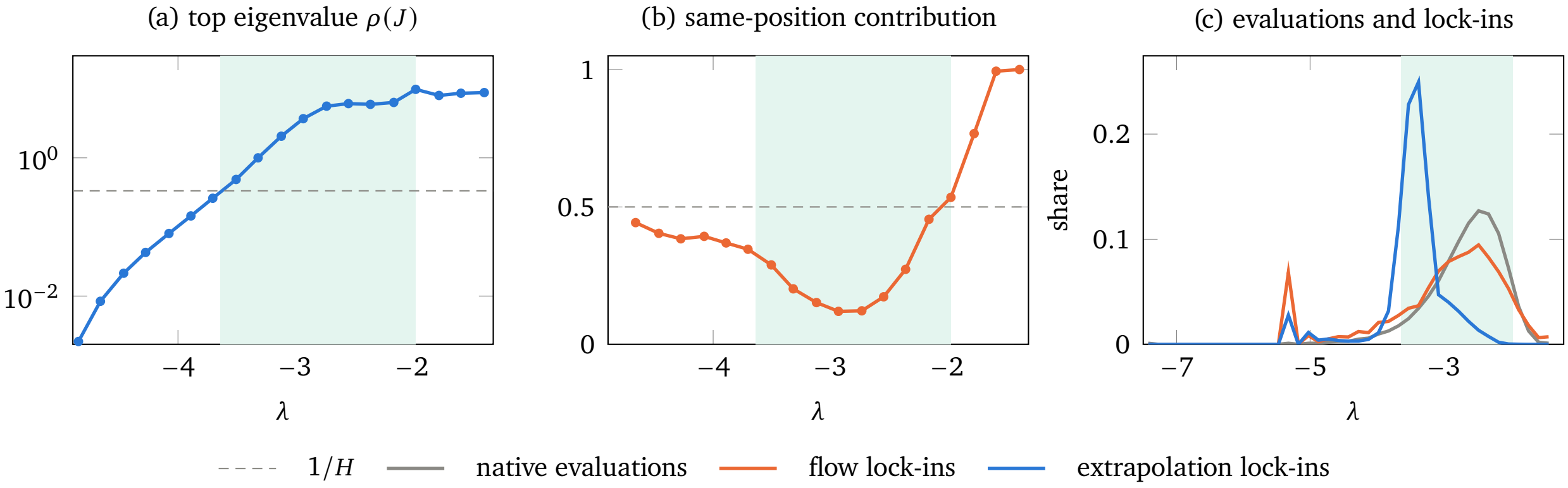

\begin{samepage}
For a pretrained denoiser, $J$ need not be symmetric and positive semidefinite as in \Cref{prop:amplification}.
We therefore use the stability criterion as a diagnostic.
At each probe, we obtain a unit direction $v$ by power iteration and use $\hat\rho=\langle v,Jv\rangle$ as an estimate of $\rho(J)$ (Appendix~\ref{app:windowmeas}).
We define the \emph{reference onset} $\lambda_{\rm ref}$ as the first noise level at which the median $\hat\rho$ across trajectories reaches $1/H$ (\cref{fig:window}a).
A larger lead lowers this threshold, allowing the window to open earlier, when the denoiser is less sensitive to the written part.
\par\end{samepage}

\paragraph{When should we stop?}
Even if each position responds only to its own input, the leading multiplier can be large.
To decide when to close the window, we therefore ask how much of the response along $v$ still comes from other positions.

The block $J_{ij}$ measures how the prediction at position $i$ responds to a change in the written part at position $j$.
Under the assumptions of \Cref{prop:amplification}, the same-position blocks $J_{ii}$ are determined by the token probabilities at each position.
We use this relation to estimate the block-diagonal part of $J$ from the pretrained model's predictions (Appendix~\ref{app:windowmeas}).
Denoting this estimate by $J_{\rm diag}$, we measure the \emph{same-position contribution} along $v$ by
\[
\frac{\langle v,J_{\rm diag}v\rangle}{\langle v,Jv\rangle}.
\]

We use $0.5$ as a practical cutoff, corresponding to equal estimated contributions from same-position and cross-position responses along $v$.
We close the window at the first probe after $\lambda_{\rm ref}$ where the median ratio across trajectories reaches or exceeds $0.5$ (\cref{fig:window}b), and denote this noise level by $\lambda_{\rm end}$.

On LangFlow-LM1B with $H=3$, the reference window opens at $\lambda_{\rm ref}\approx-3.64$, where the estimated same-position contribution is about one third, and closes at $\lambda_{\rm end}\approx-1.96$ (\cref{fig:window}).

How does the estimated onset compare with actual lock-in?
Under draft-free ordinary extrapolation, the median lock-in level is $-3.51$ (\cref{tab:sync}), shortly after the estimated onset of $-3.64$.
In a separate check with $H=1$, both the estimated onset and the median lock-in shift to later noise levels, $-3.35$ and $-3.28$, respectively.

\FloatBarrier
\paragraph{Allocating a small evaluation budget.}
Additional flow steps refine the approximation to the same ODE (\cref{sec:faithful}).
Under extrapolation, each extra call gives neighboring positions another chance to reinforce one another (\cref{sec:more}).
On LangFlow and FLM, we therefore concentrate all $M$ network evaluations in the commitment window, spacing them uniformly in $\lambda$ over $[\lambda_{\rm on},\lambda_{\rm end}]$.

The reference onset $\lambda_{\rm ref}$ comes from a local stability analysis with $w$ and $\lambda$ held fixed.
Finite step sizes, a rolling draft and the corrections in \cref{sec:noise} can shift the onset in an actual sampling run (Appendix~\ref{app:feedback}).
We therefore initialize $\lambda_{\rm on}$ at $\lambda_{\rm ref}$ and allow it to vary during development (\cref{tab:frozen,tab:tunedconfig}).

How can we skip the evaluations before the window?
At these high noise levels, predictions stay close to the prior mean $\mu_0$, which we estimate once per model by averaging predictions on noise (Appendix~\ref{app:windowmeas}).
Since the written part of the state accumulates past predictions (\cref{eq:split}), we approximate it at the onset by $\mu_0$ and initialize the state directly as
\[
z_1=\sigma_{\rm on}\varepsilon_0+\alpha_{\rm on}\mu_0.
\]
We read out the tokens at the last evaluation, at $\lambda_{\rm end}$.
Appendix~\ref{app:tuning} describes the adaptations for the two models in \cref{sec:transfer}.

On LangFlow-LM1B, the native schedule already places 88\% of its evaluations inside the reference window for $H=3$ (\cref{fig:window}c).
In the 16-NFE ablation with the tuned configuration (\cref{tab:ablation}), the full sampler achieves a Gen-PPL of 31.6.
Starting from noise, Gen-PPL rises to 32.5 with the native grid and 79.0 with a uniform grid over the full noise range.
Keeping the commitment window and setting $H=0$ raises Gen-PPL from 31.6 to 39.4.

A positive lead strengthens the feedback between positions.
In the two-position example, however, the same feedback can reinforce a preference for either compatible pair.

\FloatBarrier
\subsection{Controlling what feedback amplifies}
\label{sec:noise}
\label{sec:comp}

What tips the balance between \texttt{new york} and \texttt{san diego}?
The initial noise breaks the symmetry between these choices.
Since each position receives its own noise draw, the two can also be pulled in conflicting directions, one toward \texttt{new} and the other toward \texttt{diego}.
We would like each position to remain responsive to its neighbor as these preferences grow.

\paragraph{Separating the effects of the state and the noise label.}
The initial noise $\varepsilon_0$ is the only source of randomness in flow sampling.
As $\lambda$ increases, the weight $\sigma$ of $\varepsilon_0$ in $z$ decreases (\cref{eq:split}), yet the denoiser gives more weight to $z$.
To decide which changes to amplify, we separate the responses to changes in $z$ and in $\lambda$.

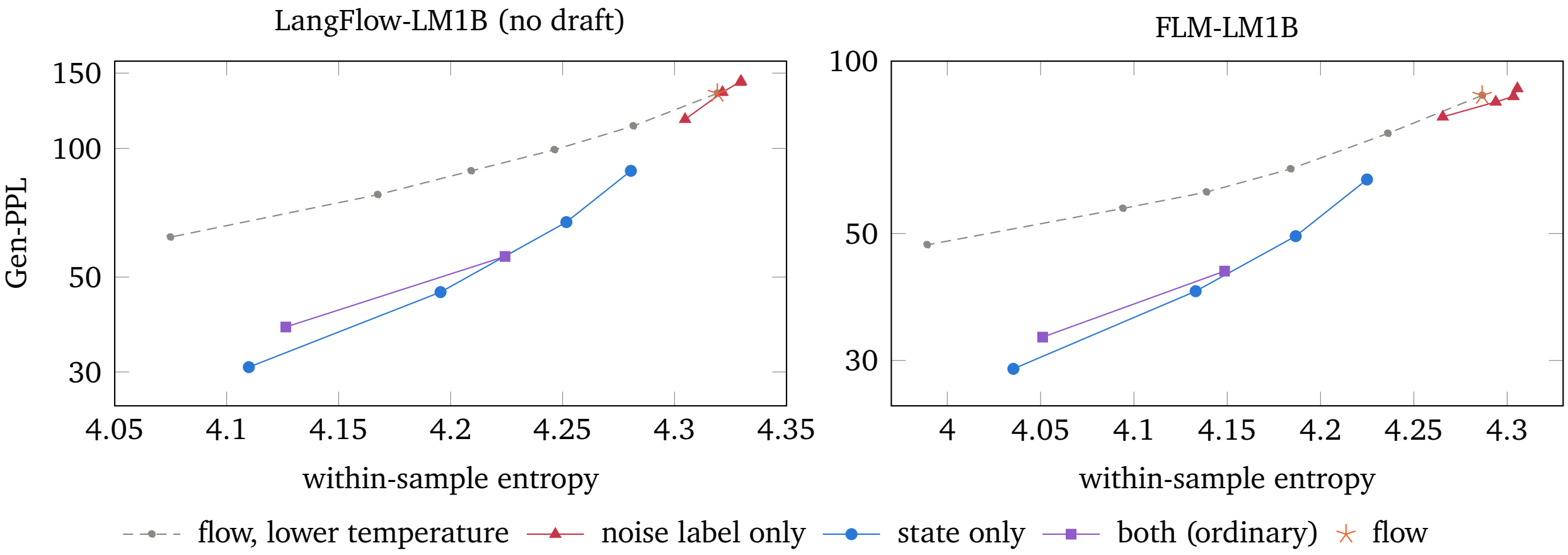
\begin{figure}[!htbp]
\centering
\begin{tikzpicture}
\begin{groupplot}[group style={group size=2 by 1, horizontal sep=1.1cm},
  width=0.52\linewidth, height=5.2cm, xlabel={within-sample entropy}, ymode=log, log ticks with fixed point,
  tick label style={font=\footnotesize}, label style={font=\footnotesize}, title style={font=\footnotesize, yshift=-0.5ex},
  legend style={font=\footnotesize, draw=none, fill=none, column sep=3pt}]
\nextgroupplot[title={LangFlow-LM1B (no draft)}, ylabel={Gen-PPL}, xmin=4.05, xmax=4.35, ymin=25, ymax=160, ytick={30,50,100,150}, legend to name=splitlegend, legend columns=5]
\addplot[cdgray, densely dashed, mark=*, mark size=1pt] coordinates {\splitTnosc}; \addlegendentry{flow, lower temperature}
\addplot[cdred, mark=triangle*, mark size=1.8pt] coordinates {\splitAnosc}; \addlegendentry{noise label only}
\addplot[cdblue, mark=*, mark size=1.6pt] coordinates {\splitBnosc}; \addlegendentry{state only}
\addplot[cdpurple, mark=square*, mark size=1.4pt] coordinates {\splitABnosc}; \addlegendentry{both (ordinary)}
\addplot[cdorange, only marks, mark=star, mark size=3pt] coordinates {\splitnatnosc}; \addlegendentry{flow}
\nextgroupplot[title={FLM-LM1B}, xmin=3.97, xmax=4.33, ymin=25, ymax=100, ytick={30,50,100}]
\addplot[cdgray, densely dashed, mark=*, mark size=1pt] coordinates {\splitTflm};
\addplot[cdred, mark=triangle*, mark size=1.8pt] coordinates {\splitAflm};
\addplot[cdblue, mark=*, mark size=1.6pt] coordinates {\splitBflm};
\addplot[cdpurple, mark=square*, mark size=1.4pt] coordinates {\splitABflm};
\addplot[cdorange, only marks, mark=star, mark size=3pt] coordinates {\splitnatflm};
\end{groupplot}
\end{tikzpicture}\\[-1pt]
\ref*{splitlegend}
\caption{\textbf{Amplifying the response to the state gives the largest gains.} We vary $H$ from $0.12$ to $1$ on a 1024-level grid (128 samples per model). Separating the two responses requires an extra network call per comparison.}
\label{fig:split}
\end{figure}

We make one extra diagnostic call to the draft-free denoiser at the current state $z_k$ with the previous label $\lambda_{k-1}$.
Comparing this prediction with the one at $(z_{k-1},\lambda_{k-1})$ isolates the response to changing $z$.
Comparing it with the one at $(z_k,\lambda_k)$ isolates the response to changing $\lambda$.
On both models, extrapolating the state response alone yields lower Gen-PPL at comparable entropy than extrapolating both responses (\cref{fig:split}).
Amplifying the label response alone yields little improvement over flow sampling.

\paragraph{How the initial noise affects the prediction.}
To see why amplifying the label response can hurt, consider how the noise label enters the posterior.
Under the Gaussian corruption model in \cref{prop:amplification}, the log-likelihood $\log p(z\mid X)$ equals $c_1\langle z,e(X)\rangle$ up to a term independent of $X$, where $c_1=\alpha_\lambda/\sigma_\lambda^2$.
Differentiating the posterior mean and substituting $z=\sigma\varepsilon_0+\alpha\xbar$ gives (\cref{app:deriv})
\begin{equation}
\dot{\xhat} = \Sigma\Big[
  \underbrace{c_1'\sigma\varepsilon_0}_{\text{noise vote}}
  +\underbrace{c_1'\alpha\xbar}_{\text{reweighting the written part}}
  +\underbrace{c_1\dot z}_{\text{state response}}
\Big].
\label{eq:decomp}
\end{equation}
Here $c_1'=dc_1/d\lambda$.
The first two terms describe the response to changing the label at fixed $z$.
As $c_1$ increases, the denoiser gives more weight to both the initial noise and the emerging text.
We call the first contribution the \emph{noise vote}.
The last term contains the feedback $J\dot{\xbar}$, along with the effects of changes in $\alpha$ and $\sigma$.
Thus a growing preference for \texttt{new} may reflect either a stronger prediction of \texttt{york} or simply a larger weight on the same initial noise.
Ordinary extrapolation amplifies both.

\paragraph{Correcting the noise vote without extra calls.}
The noise vote enters \cref{eq:ordinary} twice.
It influences the current prediction and, as its weight increases, the change we extrapolate.
On LangFlow, we discount the vote in the current prediction. On both models, we discount its increase between calls.

Both corrections use $a_{k,i}(x)=\langle\sigma_k\varepsilon_{0,i},e(x)\rangle$, which measures the alignment of token $x$ with the initial noise at position $i$.
A factor $r_k$ accounts for the network's measured sensitivity to its noise label.
We set $r_k=1$ on LangFlow and use a calibrated profile on FLM (\cref{app:quant}).

\emph{Current prediction.}
On LangFlow, we subtract $\kappa r_k c_1(\lambda_k)a_{k,i}(x)$ from each token's log probability and renormalize.
We call this \emph{noise-vote withdrawal}. The parameter $\kappa$ controls how strongly we discount tokens favored by the initial noise.
We omit withdrawal on FLM, where it brought little benefit in pilot tests.

\begin{samepage}
\emph{Change in the prediction.}
Let $p_{k,i}$ be the distribution used to compute $\xhat_k$ at position $i$ after all corrections, including the composition projection below.
To discount the change in the noise vote since step $j<k$, we reweight $p_{k,i}$ according to
\begin{equation}
\tilde p_{k,i}(x) \propto p_{k,i}(x)
\exp\!\Big(r_k\big[c_1(\lambda_j)-c_1(\lambda_k)\big]a_{k,i}(x)\Big).
\label{eq:untilt}
\end{equation}
\end{samepage}
We use $\tilde x_k=\E_{\tilde p_k}[e(x)]$ only in the extrapolation difference,
\begin{equation}
q_k=\xhat_k+g_k(\tilde x_k-\xhat_j),
\qquad
g_k=\frac{H+h_k/2}{\lambda_k-\lambda_j}.
\label{eq:extrap}
\end{equation}
We call this \emph{state-only extrapolation}.
\Cref{eq:untilt} discounts the increase in the noise vote while retaining the reweighting of the written part.
The diagnostic in \cref{fig:split} removes the entire label response and requires an extra call.

Since the denoiser returns per-position probabilities, we approximate the joint posterior correction by reweighting each position separately (Appendix~\ref{app:noise-decomp}).
In the example of \cref{tab:toy}, downweighting sequences that begin with \texttt{new} also lowers the marginal probability of \texttt{york}.
In \cref{eq:untilt}, the penalty on \texttt{new} alone leaves the prediction at the second position unchanged.

The denoiser still reads the entire sequence on the next call, allowing \texttt{york} to reinforce \texttt{new}.
To see how this feedback is preserved, take $j=k-1$ on a uniform grid.
Discounting the noise vote adds $\gamma_h(\tilde x_k-\xhat_k)$ to the update of $w$ in \cref{eq:fast}.
For a given prediction function, this $O(h)$ term changes the drift of $w$ while preserving the leading feedback at fixed $w$ and $\lambda$ (\cref{app:feedback}).

In the toy example at $H=1$, state-only extrapolation reduces mismatched pairs from 14\% under ordinary extrapolation to about 1\%.
On LangFlow-LM1B, neighboring positions still lock in together. The near-to-far ratio is 3.9 for ordinary extrapolation, 3.6 for state-only extrapolation and 3.4 with withdrawal added (\cref{tab:sync}).
In the full sampler, reverting to ordinary extrapolation raises Gen-PPL by 2--13\% across the tested settings. Removing withdrawal raises it by 37--76\% on LangFlow (\cref{sec:abl}).

\paragraph{Controlling repetition with a composition projection.}
Suppose \texttt{new york} has begun to take shape in a passage.
We want \texttt{new} to help the neighboring position settle on \texttt{york}.
But what should the model write elsewhere in the passage, where the choice is still open?
Repeating \texttt{new york} can be a safe choice. The phrase already has support at other positions, and each copy can make the next one easier to predict.
Extrapolation can reinforce both the completion of a phrase and its repetition.
We see a similar effect through the draft. On LangFlow-OpenWebText at 128 NFEs, refreshing the draft only every fourth call roughly halves the fraction of repeated 4-grams (\cref{sec:more}).

With state-only extrapolation in the commitment window, 8 NFEs already give lower Gen-PPL than 1024 native steps in all four settings (\cref{tab:fewstep}).
Yet within-sample entropy also falls. On FLM-OpenWebText, for example, increasing the budget from 8 to 32 NFEs lowers Gen-PPL from 32.8 to 10.4 while entropy drops from 4.99 to 4.16.
We therefore limit the average probability of copying across positions.

\begin{table}[!htbp]
\centering
\small
\setlength{\tabcolsep}{4pt}
\caption{\textbf{State-only extrapolation in the window lowers Gen-PPL at a cost in within-sample entropy.} Entries show Gen-PPL @ within-sample entropy. Both variants use $T=1$ without composition projection.}
\label{tab:fewstep}
\begin{tabular}{@{}llcccc@{}}
\toprule
& extrapolation & 8 NFEs & 16 & 32 & native 1024 \\
\midrule
\fewsteprows
\bottomrule
\end{tabular}
\end{table}
\FloatBarrier

How much copying should we allow? A name may well recur in a passage.
Even when the model underestimates dependencies between tokens, its flow samples can still provide a useful reference for how often tokens recur. We therefore use the model's own draft-free flow samples to limit the average probability mass assigned to potential copies, without prescribing which tokens should recur.
Since limiting copying alone can shorten sentences and favor function words (\cref{sec:abl}), we also control sentence boundaries and frequent tokens.

For each category, let $S_i$ be the corresponding set of tokens at position $i$ (\cref{app:steps}).
For example, to measure copying, $S_i$ contains the most likely tokens at other positions.
We compare the average probability mass $m=L^{-1}\sum_i p_i(S_i)$ with its reference value $m^\ast$.
Since extrapolation makes predictions settle earlier, we match stages by the mean entropy of the current predictions, $\bar{\mathcal H}=L^{-1}\sum_i\mathcal H(p_i)$.
We record the curve $m^\ast(\bar{\mathcal H})$ once per model using only its own flow samples.

If $m>m^\ast$, we minimize $L^{-1}\sum_i \mathrm{KL}(p_i'\Vert p_i)$ subject to $L^{-1}\sum_i p_i'(S_i)\le m^\ast$.
This \emph{composition projection} has the form~\citep{csiszar1975idivergence}
\begin{equation}
p_i'(x)\propto p_i(x)\,e^{-\beta\,\mathbb{1}[x\in S_i]},
\qquad
\frac{1}{L}\sum_i p_i'(S_i)=m^\ast .
\label{eq:proj}
\end{equation}
All positions share the same $\beta>0$. At each position, the relative odds of two tokens are preserved if both lie in $S_i$ or both lie outside it.
We leave the distribution unchanged if $m\le m^\ast$ and apply this rule to each category in turn.

\subsection{The complete sampler}
\label{sec:full}
\label{sec:reads}
\label{sec:where}

The corrected mean $\xhat_k$ represents what the model currently predicts.
The extrapolated target $q_k$ determines how far to move the state in response to a change in that prediction (\cref{alg:decoder}).
To compute $\xhat_k$, we apply temperature scaling, noise-vote withdrawal on LangFlow, and composition projection, in that order.
At small budgets, temperature scaling ($T=0.4$--$1$) helps limit incompatible subword choices.

\paragraph{Feedback through the draft.}
On LangFlow, we also pass $\xhat_k$ as the next draft.
This channel is especially useful early in the window, when the state gives little weight to the written part (\cref{app:scprobes}).
The distinction between $\xhat_k$ and $q_k$ matters. On LangFlow-OpenWebText at 16 NFEs, Gen-PPL is 26.9 without a draft, 23.8 with the raw prediction and 18.8 with the corrected mean $\xhat_k$.
Passing $q_k$ as the draft instead raises Gen-PPL to 169.9 (\cref{tab:hint}).

\begin{algorithm}[!htbp]
\caption{Native sampling and CDLM-Solver on LangFlow, with one network evaluation per step}
\label{alg:decoder}
\footnotesize
\noindent\begin{minipage}[t]{0.37\linewidth}
\textbf{Native}
\begin{algorithmic}[1]
\State $z\gets\varepsilon_0,\quad d\gets0$
\For{$k=1,\dots,K$}
  \State $p\gets\mathrm{softmax}(f_\theta(z,\lambda_k,d))$
  \If{$k=K$} \State \Return $\arg\max p$ \EndIf
  \State $\xhat_k\gets\E_p[e(x)]$
  \State $d\gets\xhat_k$
  \State Update $z$ by \cref{eq:targetupdate} with $q_k=\xhat_k$
\EndFor
\end{algorithmic}
\end{minipage}\hfill
\begin{minipage}[t]{0.60\linewidth}
\textbf{CDLM-Solver}
\makeatletter
\def\theHALG@line{solver.\arabic{ALG@line}}
\makeatother
\begin{algorithmic}[1]
\State Space $\lambda_1,\ldots,\lambda_M$ uniformly in $[\lambda_{\rm on},\lambda_{\rm end}]$
\State $z\gets\sigma_{\rm on}\varepsilon_0+\alpha_{\rm on}\mu_0,\quad d\gets0$
\For{$k=1,\dots,M$}
  \State $p\gets\mathrm{softmax}(f_\theta(z,\lambda_k,d)/T)$
  \If{$k=M$} \State \Return $\arg\max p$ \EndIf
  \State Apply noise-vote withdrawal to $p$ \Comment{\cref{sec:noise}}
  \State Apply composition projection to $p$ \Comment{\cref{eq:proj}}
  \State $\xhat_k\gets\E_p[e(x)],\quad d\gets\xhat_k$ \Comment{corrected draft}
  \If{$k=1$}
    \State $q_k\gets\xhat_k$
  \Else
    \State Choose $j<k$ and compute $\tilde x_k$ from $p$ by \cref{eq:untilt}
    \State $q_k\gets\xhat_k+g_k(\tilde x_k-\xhat_j)$ \Comment{\cref{eq:extrap}}
  \EndIf
  \State Update $z$ toward $q_k$ using \cref{eq:targetupdate}
\EndFor
\end{algorithmic}
\end{minipage}
\end{algorithm}

\paragraph{Implementation and calibration.}
We set $q_1=\xhat_1$ and normally use $j=k-1$ in \cref{eq:untilt,eq:extrap}.
On LangFlow with more than 16 NFEs, small fluctuations can dominate the difference between consecutive predictions.
We use the spacing of the 16-NFE grid as a minimum gap, choosing the latest $j<k$ with $\lambda_k-\lambda_j\ge(\lambda_{\rm end}-\lambda_{\rm on})/15$.
If no such step exists, we use $j=1$.
At readout, LangFlow takes the argmax directly. FLM applies composition projection first (\cref{app:steps}).

Generation costs one network call per step.
Calibrating the window, prior mean, composition curves and label sensitivity once per model costs less than generating 1024 native samples (\cref{app:quant}).
We tune the lead, temperature, window onset and, for LangFlow, withdrawal strength on development samples.

\paragraph{How the trajectory changes.}
On LangFlow-LM1B at 32 NFEs, confidence along the trajectory exceeds confidence on the re-corrupted output by up to 0.33 (\cref{fig:where}a).
After corruption to $\lambda=-2$, the denoiser recovers 92\% of the tokens in CDLM-Solver samples, compared with 77\% in draft-free flow samples and 83\% in real text (\cref{fig:where}b).
In a separate comparison on a 1,024-level grid (\cref{fig:settleours}), CDLM-Solver already predicts \emph{fort lauderdale, fla.} at $\lambda=-3.1$, while flow sampling still predicts mostly punctuation and \emph{the}.
Repetition can also make text easy to reconstruct.
We therefore evaluate quality, repetition, within-sample entropy and runtime in \cref{sec:exp}, then examine diversity across samples in \cref{sec:price}.

\begin{figure}[!htbp]
\centering
\begin{tikzpicture}
\begin{groupplot}[group style={group size=2 by 1, horizontal sep=1.0cm},
  width=0.52\linewidth, height=4.2cm, xmin=-4.5, xmax=-1.4, ymin=0, ymax=1, xtick={-4,-3,-2}, ytick={0,0.5,1},
  tick label style={font=\footnotesize}, label style={font=\footnotesize}, title style={font=\footnotesize, yshift=-0.5ex}, xlabel={noise level $\lambda$ (cleaner $\rightarrow$)},
  every axis plot/.append style={line width=1.2pt, no marks}, legend style={font=\scriptsize, draw=none, fill=none, at={(0.5,-0.38)}, anchor=north, legend columns=1, row sep=0pt}]
\nextgroupplot[title={(a) CDLM-Solver, 32 NFEs: confidence}, ylabel={confidence}]
\fill[cdgreen!12] (axis cs:-3.637,0) rectangle (axis cs:-1.964,1);
\addplot[cdblue, mark=*, mark size=0.8pt] coordinates {\confAours}; \addlegendentry{on the path}
\addplot[cdorange, densely dashed, mark=*, mark size=0.8pt, mark options={solid}] coordinates {\confBours}; \addlegendentry{final text, re-corrupted}
\nextgroupplot[title={(b) reconstructability}, legend columns=2]
\addplot[cdblue, smooth, line width=1.4pt] coordinates {\reconours}; \addlegendentry{CDLM-Solver, 32 NFEs}
\addplot[cdgray, smooth] coordinates {\reconreal}; \addlegendentry{real text}
\addplot[cdpurple, smooth] coordinates {\reconroll}; \addlegendentry{rolling SC}
\addplot[cdorange, smooth] coordinates {\reconnat}; \addlegendentry{flow}
\end{groupplot}
\end{tikzpicture}
\caption{\textbf{CDLM-Solver departs from the flow early.} On LangFlow-LM1B, we compare (a) confidence along the trajectory with confidence on the re-corrupted output and (b) token recovery after corruption, as in \cref{fig:conf,fig:read}. Shading marks the window used for the 32 evaluations.}
\label{fig:where}
\end{figure}
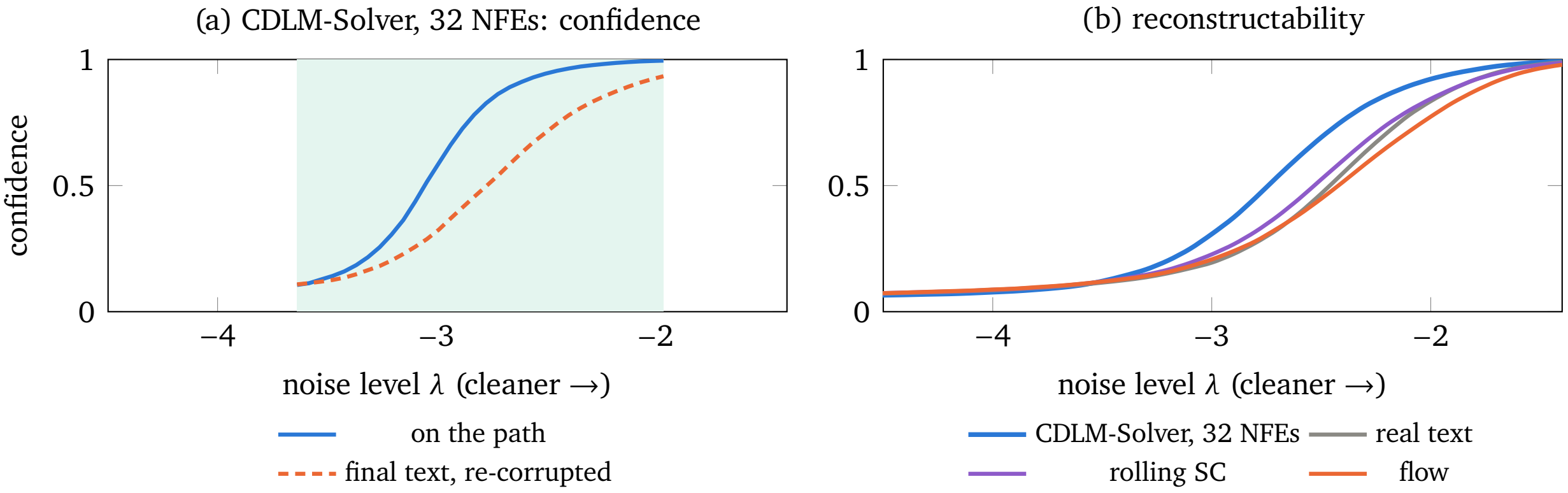

\begin{figure}[!htbp]
\centering
\begin{minipage}[c]{0.31\linewidth}
\centering
\begin{tikzpicture}
\begin{axis}[width=\linewidth, height=4.2cm, xmin=-4.6, xmax=-1.6, ymin=0, ymax=1, xtick={-4,-3,-2}, ytick={0,0.5,1},
  tick label style={font=\scriptsize}, label style={font=\scriptsize}, xlabel={noise level $\lambda$}, ylabel={positions settled},
  every axis plot/.append style={line width=1.1pt, no marks}, legend to name=settleourslegend, legend columns=3, legend style={font=\scriptsize, draw=none, fill=none, column sep=10pt}]
\fill[cdgreen!12] (axis cs:-3.637,0) rectangle (axis cs:-1.964,1);
\addplot[cdorange] coordinates {\Flocknat}; \addlegendentry{flow}
\addplot[cdpurple] coordinates {\Flockroll}; \addlegendentry{rolling SC}
\addplot[cdblue] coordinates {\Flockext}; \addlegendentry{CDLM-Solver}
\end{axis}
\end{tikzpicture}
\end{minipage}\hfill
\begin{minipage}[c]{0.67\linewidth}
\centering
\setlength{\tabcolsep}{2.3pt}
\begin{tabular}{@{}r p{0.36\linewidth} p{0.54\linewidth}@{}}
\toprule
$\lambda$ & \textbf{flow} & \textbf{CDLM-Solver} \\
\midrule
\snaprowsours
\bottomrule
\end{tabular}
\end{minipage}\\[-2pt]
\ref*{settleourslegend}
\caption{\textbf{Tokens lock in earlier with CDLM-Solver.} We use the same initial noise as in \cref{fig:settle} and a 1,024-level grid. \emph{Left:} The median lock-in level is $\Fmedext$ for CDLM-Solver, $\Fmednat$ for flow sampling and $\Fmedroll$ for rolling SC. Shading marks the reference commitment window. \emph{Right:} As in \cref{fig:settle}, blue tokens match the final output at the indicated step but may still change.}\vspace{-0.5\baselineskip}
\label{fig:settleours}
\end{figure}

\section{Experiments}
\label{sec:exp}

We evaluate how changing the sampler improves generation from a fixed pretrained model, measuring text quality, computational cost, and transfer across models.

\paragraph{Setup.} We evaluate on the released LangFlow (LF)~\citep{chen2026langflow} and FLM~\citep{lee2026flm} models trained on LM1B~\citep{chelba2013lm1b} (128 tokens) and OpenWebText (OWT)~\citep{gokaslan2019owt} (1024 tokens), without retraining. Our main baseline is each model's native sampler, reproduced token for token. We define the evaluation metrics in \cref{sec:diagnostics}. We select sampler configurations on development samples by minimizing perplexity subject to a fixed entropy floor, then evaluate them on a fresh seed. CDLM-Solver and the training-free few-step baselines use the same selection criterion, with method-specific search spaces and budgets (Appendix~\ref{app:tuning}).

\FloatBarrier
\subsection{Few evaluations}
\label{sec:few}

On LangFlow, CDLM-Solver at 8, 16, and 32 NFEs yields lower Gen-PPL and higher within-sample entropy than 1024-step native sampling (\cref{tab:headline}). At 16 NFEs, Gen-PPL is 18.8 on OpenWebText and 31.6 on LM1B, versus 230 and 156 for 16 native steps in a separate sweep (\cref{tab:conv}). Blind LLM comparisons strongly favor CDLM-Solver over 1024-step native sampling on both datasets (155:2 on LM1B and 128:15 on OpenWebText at 16 NFEs; \cref{tab:judgefew}). With compilation for both samplers on an H200, the speedup over 1024 native steps is $21$--$45\times$ at 16 and 32 NFEs (\cref{app:runtime}).

\begin{table}[htbp]
\centering\small\setlength{\tabcolsep}{5pt}
\caption{\textbf{Against native sampling} (LangFlow). Gen-PPL @ entropy on fresh-seed samples; time in seconds per batch of 32 on one L20Z. Native timing is for the released sampler; implementation details are in \cref{app:runtime}.}
\label{tab:headline}
\begin{tabular}{@{}lrrcrrc@{}}\toprule
& \multicolumn{3}{c}{OpenWebText (1024 tokens)} & \multicolumn{3}{c}{LM1B (128 tokens)} \\
\cmidrule(lr){2-4}\cmidrule(l){5-7}
Sampler & NFEs & Time & Gen-PPL @ ent. & NFEs & Time & Gen-PPL @ ent. \\ \midrule
\textbf{CDLM-Solver} & 8 & 1.09 & \ppl{26.5}{5.60} & 8 & 0.11 & \ppl{40.8}{4.40} \\
\textbf{CDLM-Solver} & 16 & 2.14 & \ppl{18.8}{5.58} & 16 & 0.22 & \ppl{31.6}{4.39} \\
\textbf{CDLM-Solver} & 32 & 4.24 & \ppl{17.4}{5.56} & 32 & 0.44 & \ppl{29.5}{4.39} \\
native & 1024 & 138.2 & \ppl{38.6}{5.29} & 1024 & 14.3 & \ppl{73.0}{4.30} \\ \bottomrule\end{tabular}\end{table}

\begin{table}[t]
\centering\small\setlength{\tabcolsep}{3pt}
\caption{\textbf{Generative perplexity @ within-sample entropy at $M$ NFEs.} Results are evaluated on 256 fresh-seed samples per setting. Development selection and search budgets are detailed in Appendix~\ref{app:tuning}, and baseline configurations in Appendix~\ref{app:baselines}. $^\dagger$\,Released FLM student trained for few-step generation.}
\label{tab:main}
\begin{tabular}{@{}lccc@{\hspace{8pt}}ccc@{}}
\toprule
& \multicolumn{3}{c}{\textbf{LangFlow-LM1B}} & \multicolumn{3}{c}{\textbf{LangFlow-OWT}} \\
\cmidrule(lr){2-4}\cmidrule(l){5-7}
$M$ & 8 & 16 & 32 & 8 & 16 & 32 \\ \midrule
DDIM & \ppl{255.7}{4.37} & \ppl{151.6}{4.34} & \ppl{112.3}{4.33} & \ppl{268.5}{5.54} & \ppl{239.5}{5.69} & \ppl{126.1}{5.59} \\
DPM-Solver++ (2M) & \ppl{209.3}{4.36} & \ppl{135.3}{4.34} & \ppl{104.5}{4.32} & \ppl{197.7}{5.51} & \ppl{186.0}{5.66} & \ppl{109.6}{5.56} \\
DPM-Solver++ (3M) & \ppl{211.3}{4.37} & \ppl{140.6}{4.34} & \ppl{107.3}{4.32} & \ppl{208.7}{5.52} & \ppl{200.1}{5.66} & \ppl{112.6}{5.56} \\
LA-DDIM & \ppl{134.4}{4.31} & \ppl{123.4}{4.33} & \ppl{99.3}{4.32} & \ppl{188.7}{5.59} & \ppl{114.4}{5.55} & \ppl{82.8}{5.50} \\
HiGS & \ppl{182.1}{4.33} & \ppl{122.9}{4.32} & \ppl{94.8}{4.31} & \ppl{139.1}{5.47} & \ppl{99.8}{5.46} & \ppl{82.8}{5.48} \\
\textbf{CDLM-Solver} & \ppl{40.8}{4.40} & \ppl{31.6}{4.39} & \ppl{29.5}{4.39} & \ppl{26.5}{5.60} & \ppl{18.8}{5.58} & \ppl{17.4}{5.56} \\
\midrule
& \multicolumn{3}{c}{\textbf{FLM-LM1B}} & \multicolumn{3}{c}{\textbf{FLM-OWT}} \\
\cmidrule(lr){2-4}\cmidrule(l){5-7}
$M$ & 8 & 16 & 32 & 8 & 16 & 32 \\ \midrule
DDIM & \ppl{149.6}{4.33} & \ppl{110.5}{4.29} & \ppl{106.3}{4.33} & \ppl{180.2}{5.34} & \ppl{130.5}{5.42} & \ppl{83.4}{5.40} \\
DPM-Solver++ (2M) & \ppl{146.4}{4.34} & \ppl{107.9}{4.29} & \ppl{104.0}{4.32} & \ppl{213.1}{5.48} & \ppl{93.6}{5.39} & \ppl{63.4}{5.28} \\
DPM-Solver++ (3M) & \ppl{145.3}{4.34} & \ppl{107.7}{4.29} & \ppl{104.2}{4.32} & \ppl{183.4}{5.43} & \ppl{79.6}{5.32} & \ppl{57.8}{5.24} \\
LA-DDIM & \ppl{124.1}{4.30} & \ppl{102.3}{4.33} & \ppl{78.7}{4.29} & \ppl{185.2}{5.34} & \ppl{101.4}{5.28} & \ppl{72.1}{5.25} \\
Momentum Guidance & \ppl{130.5}{4.31} & \ppl{139.8}{4.40} & \ppl{112.2}{4.36} & \ppl{193.1}{5.38} & \ppl{112.2}{5.33} & \ppl{75.0}{5.24} \\
\textbf{CDLM-Solver} & \ppl{68.4}{4.36} & \ppl{59.9}{4.37} & \ppl{53.8}{4.36} & \ppl{40.0}{5.22} & \ppl{35.8}{5.21} & \ppl{34.1}{5.21} \\
flow-map student$^\dagger$ & \ppl{77.6}{4.21} & \ppl{68.1}{4.21} & \ppl{58.6}{4.20} & \ppl{84.0}{5.31} & \ppl{62.8}{5.26} & \ppl{44.8}{5.16} \\
\bottomrule\end{tabular}\end{table}

\FloatBarrier

\Cref{tab:main} compares samplers at matched NFE budgets. CDLM-Solver achieves the lowest Gen-PPL across all four settings and all three budgets, outperforming even FLM's trained few-step student. At 16 NFEs, it reduces Gen-PPL by a factor of $1.7$--$5.3$ relative to the best training-free baseline in each setting. On both LangFlow datasets, the LLM judge strongly prefers CDLM-Solver over HiGS, the best training-free baseline at 16 NFEs (189:0 on LM1B and 169:1 on OpenWebText, \cref{tab:judgefew}).

At 16 NFEs, CDLM-Solver also achieves lower Gen-PPL than 1024-step native sampling in all four settings, with higher within-sample entropy in three of them (\cref{fig:overview}). On LangFlow-LM1B, Gen-PPL even falls below the real-text value (49), so we use blind judgments and made-up-word rates to distinguish genuine quality gains from higher predictability. On FLM-OpenWebText, the reduction in Gen-PPL comes with lower entropy than both native sampling and the training-free baselines. In blind comparisons against native sampling, the judge most clearly favors CDLM-Solver on short excerpts. Full-text comparisons are mostly tied when ties are allowed, but favor CDLM-Solver under forced choice (Appendix~\ref{app:local}).

\subsection{Generality across models}
\label{sec:transfer}

CDLM-Solver also transfers across different continuous representations and training objectives. We test two additional OpenWebText models: Internal A, a LangFlow-based CDLM with 192-dimensional token embeddings, and Internal B, a Plaid-based CDLM~\citep{gulrajani2023plaid} with 16-dimensional spherical token embeddings. \Cref{tab:transfer} compares LF, FLM, and both internal models under 128- and 1024-step native sampling and 32-NFE CDLM-Solver, reporting Gen-PPL, entropy, and Rep4. Search budgets, sampler configurations, and evaluation details appear in \cref{app:tuning}.

\begin{table}[htbp]
\centering
\small
\setlength{\tabcolsep}{5pt}
\caption{\textbf{CDLM-Solver across four OpenWebText models.} Gen-PPL, within-sample entropy, and repeated 4-grams (Rep4, \%). CDLM-Solver uses 32 NFEs. Evaluation details are in \cref{app:tuning}.}
\label{tab:transfer}
\begin{tabular}{@{}llrrrr@{}}
\toprule
Model & Sampler & NFEs & Gen-PPL & Entropy & Rep4 \\
\midrule
LF & Native & 128 & 60.5 & 5.44 & 3.7 \\
 & Native & 1024 & 38.6 & 5.29 & 8.4 \\
 & \textbf{CDLM-Solver} & 32 & 17.4 & 5.56 & 4.3 \\
\midrule
FLM & Native & 128 & 101.1 & 5.58 & 0.4 \\
 & Native & 1024 & 61.5 & 5.34 & 1.8 \\
 & \textbf{CDLM-Solver} & 32 & 34.1 & 5.21 & 5.0 \\
\midrule
Internal A & Native & 128 & 50.0 & 5.42 & 4.2 \\
 & Native & 1024 & 31.5 & 5.14 & 11.4 \\
 & \textbf{CDLM-Solver} & 32 & 15.7 & 5.54 & 2.6 \\
\midrule
Internal B & Native & 128 & 29.6 & 5.46 & 4.5 \\
 & Native & 1024 & 16.5 & 5.28 & 14.3 \\
 & \textbf{CDLM-Solver} & 32 & 18.4 & 5.43 & 2.8 \\
\midrule
\multicolumn{2}{l}{Real text} & -- & 15.2 & 5.45 & 3.9 \\
\bottomrule
\end{tabular}
\end{table}

The gains hold at even lower budgets: at 16 NFEs, Internal A and Internal B reach Gen-PPL 18.4 and 22.4 while maintaining high entropy and low repetition (8--32-NFE results in \cref{tab:transferbudgets}). Together, these results show that CDLM-Solver generalizes across high-dimensional, one-hot, and compact learned representations without retraining or auxiliary networks.

\paragraph{A preliminary test on Block-CDLM.} We also evaluate the LangFlow-OpenWebText recipe on Block-CDLM~\citep{blockcdlm}, which generates each block conditioned on the preceding text. At 32 NFEs per block, CDLM-Solver reaches Gen-PPL 30.0 at entropy 4.18, compared with 43.1 at 4.20 for the 128-step native sampler (\cref{app:block}).

\subsection{Against left-to-right models}
\label{sec:ar}

We also compare quality and runtime on OpenWebText against three autoregressive models of similar or larger size: an OpenWebText-trained autoregressive model~\citep{sahoo2024mdlm,arriola2025block} (162M parameters), GPT-2 small (124M), and GPT-2 medium~\citep{radford2019gpt2} (355M; LangFlow has 171M). Each generates 1024 tokens under nucleus sampling~\citep{holtzman2020nucleus}, with the top-$p$ threshold chosen to place its entropy near ours. \Cref{tab:ar} compares runtime and blind preferences; automatic metrics appear in \cref{tab:armetrics}.

\begin{table}[htbp]
\centering
\small
\setlength{\tabcolsep}{5pt}
\caption{\textbf{Against autoregressive models} (OpenWebText, 1024 tokens). We time batches of 32 on one H200 with compiled networks. We use GPT-2 small's timing for OpenWebText AR because they share an architecture. Each comparison uses 192 pairs with our samples from \cref{tab:main}. A win requires the judge to choose the same text in both orders (forced choice, \cref{app:judge}).}
\label{tab:ar}
\begin{tabular}{@{}l r c c c@{}}
\toprule
& & & \multicolumn{2}{c@{}}{Consistent wins (ours vs.\ AR)} \\
\cmidrule(l){4-5}
Model & Params & Time (s) & \makebox[6em]{16 NFEs} & \makebox[6em]{32 NFEs} \\
\midrule
\textbf{CDLM-Solver}, 16 NFEs & 171M & 2.1 & -- & -- \\
\textbf{CDLM-Solver}, 32 NFEs & 171M & 4.1 & -- & -- \\
\midrule
OpenWebText AR, sampling exactly & 162M & 2.3 & 122:25 & 128:24 \\
OpenWebText AR, top-$p$ 0.97 & 162M & 2.7 & 85:55 & 92:42 \\
OpenWebText AR, top-$p$ 0.95 & 162M & 2.7 & 67:64 & 78:59 \\
GPT-2 small, top-$p$ 0.95 & 124M & 2.7 & 129:21 & 139:17 \\
GPT-2 medium, top-$p$ 0.9 & 355M & 5.1 & -- & 67:74 \\
\bottomrule
\end{tabular}
\end{table}

Each CDLM evaluation processes all 1024 tokens in parallel, whereas an autoregressive step generates one token at a time. CDLM-Solver requires 16--32 evaluations for the full sequence, compared with 1023 autoregressive steps. At 16 NFEs, generation is slightly faster than GPT-2 small; at 32 NFEs, it is slightly faster than GPT-2 medium though slower than GPT-2 small (implementation details in \cref{app:runtime}).

At 16 NFEs, the judge prefers our text to both GPT-2 small (129:21) and the OpenWebText autoregressive model at top-$p=0.97$ (85:55, $p=0.01$; 92:42 at 32 NFEs), at comparable runtime. When the OpenWebText model uses top-$p=0.95$---which yields lower entropy than CDLM-Solver---the difference is not statistically significant (67:64 at 16 NFEs; 78:59 at 32 NFEs, $p=0.12$). At 32 NFEs, the judge shows no clear preference between CDLM-Solver and GPT-2 medium (67:74, $p=0.61$). LangFlow has about half as many parameters (171M vs.\ 355M). The ranking by generative perplexity depends on the scoring model. GPT-2 Large assigns lower perplexity to samples from GPT-2 small and medium than to ours. Scoring the first 64 texts of the same sets with Qwen3.6-27B instead gives perplexities of 19.6 and 17.9 for CDLM-Solver at 16 and 32 NFEs, compared with 62.9 for GPT-2 small and 33.4 for GPT-2 medium (\cref{tab:armetrics}).

On OpenWebText, changing the sampler alone makes LangFlow competitive with the autoregressive models tested here in both runtime and judged text quality.

\subsection{Ablations}
\label{sec:abl}

\suppressfloats[t]
\begin{table}[!htbp]
\centering
\small
\setlength{\tabcolsep}{5pt}
\caption{\textbf{Ablations at 16 NFEs} on LangFlow, removing one component at a time, with 256 samples per cell. Full 8--32-NFE results appear in \cref{tab:ablfull,tab:ablflm}. ``Clamping'' rounds each target to its most likely token; the two grids start from noise and space evaluations uniformly or along the authors' schedule.}
\label{tab:ablation}
\begin{tabular}{@{}lrrrr@{}}
\toprule
 & \multicolumn{2}{c}{LF-LM1B} & \multicolumn{2}{c}{LF-OWT} \\
\cmidrule(lr){2-3}\cmidrule(l){4-5}
 & Gen-PPL & Entropy & Gen-PPL & Entropy \\
\midrule
\textbf{full sampler} & \textbf{31.6} & \textbf{4.39} & \textbf{18.8} & \textbf{5.58} \\
no lead ($H=0$) & 39.4 & 4.39 & 31.3 & 5.59 \\
ordinary extrapolation & 32.1 & 4.39 & 20.2 & 5.59 \\
no noise-vote withdrawal & 46.8 & 4.39 & 27.8 & 5.58 \\
no composition projection & 13.9 & 3.71 & 2.6 & 2.33 \\
projection: copying only & 22.9 & 4.36 & 17.9 & 5.52 \\
no draft & 42.6 & 4.36 & 26.9 & 5.51 \\
clamping instead of extrapolation & 37.8 & 4.39 & 27.2 & 5.48 \\
authors' grid & 32.5 & 4.39 & 20.5 & 5.58 \\
uniform grid & 79.0 & 4.42 & 80.8 & 5.43 \\
\bottomrule
\end{tabular}
\end{table}

Strengthening feedback improves text quality (\cref{tab:ablation}). At 16 NFEs on LangFlow, removing the lead raises Gen-PPL to 39.4 on LM1B and 31.3 on OpenWebText; replacing extrapolation with clamping also degrades quality. Removing the draft increases perplexity by 35--43\%, showing the value of this additional channel between positions.

The two corrections to the noise vote have different effects. Removing withdrawal raises Gen-PPL to 46.8 and 27.8. Reverting to ordinary extrapolation while retaining withdrawal raises it to 32.1 and 20.2.

The lowest Gen-PPL in \cref{tab:ablation} comes from removing the composition projection. On OpenWebText it falls to 2.6, but within-sample entropy collapses to 2.33. Controlling copying alone restores much of the entropy and gives lower Gen-PPL than the full projection. We retain the other constraints to preserve sentence composition. In a separate draft-free experiment on LM1B, the copy-only variant produces shorter sentences than flow sampling (12.6 vs.\ 15.3 words on average) and a higher share of function words (45.7\% vs.\ 42.3\%). The full projection brings both measures close to the flow baseline (15.3 words and 42.7\%, \cref{app:parts}).

Evaluation placement determines how effectively a small budget is used. At 16 NFEs, the authors' schedule performs nearly as well as the commitment window on LangFlow, whereas a uniform grid performs much worse. The window becomes more critical at 8 NFEs and on FLM (\cref{tab:ablfull,tab:ablflm}).

\subsection{More evaluations}
\label{sec:more}

\begin{figure}[!htbp]
\centering
\begin{tikzpicture}
\begin{groupplot}[group style={group size=3 by 1, horizontal sep=1.0cm},
  width=0.37\linewidth, height=4.6cm, xmode=log, log basis x=2, xmin=6.5, xmax=310, xtick={8,16,32,64,128,256}, xticklabels={8,16,32,64,128,256},
  xlabel={NFEs}, tick label style={font=\scriptsize}, label style={font=\scriptsize}, title style={font=\scriptsize, yshift=-1ex},
  legend style={font=\scriptsize, draw=none, fill=none, column sep=6pt}]
\nextgroupplot[title={(a) generative perplexity}, ymode=log, ymin=14, ymax=90, ytick={15,20,30,50,75}, yticklabels={15,20,30,50,75}, legend to name=morelegend, legend columns=5]
\addplot[cdblue, mark=*, mark size=1.1pt, line width=1pt] coordinates {\morelmppl}; \addlegendentry{ours, LM1B}
\addplot[cdblue, densely dashed, mark=square*, mark size=1.1pt, line width=1pt, mark options={solid}] coordinates {\moreowtppl}; \addlegendentry{ours, OWT}
\addplot[cdorange, line width=0.9pt, domain=6.5:310, samples=2] {73.0}; \addlegendentry{native 1024, LM1B}
\addplot[cdorange, densely dashed, line width=0.9pt, domain=6.5:310, samples=2] {38.6}; \addlegendentry{native 1024, OWT}
\addplot[cdgray, line width=0.9pt, domain=6.5:310, samples=2, forget plot] {49.0};
\addplot[cdgray, densely dashed, line width=0.9pt, domain=6.5:310, samples=2, forget plot] {15.236255017910084};
\addlegendimage{cdgray, line width=0.9pt}\addlegendentry{real text}
\nextgroupplot[title={(b) LM1B: blind comparison (\%)}, ymin=0, ymax=80, ytick={0,20,40,60,80}]
\addplot[cdblue, mark=*, mark size=1.1pt, line width=1pt, unbounded coords=jump] coordinates {\morelmreal};
\addplot[cdblue, densely dotted, mark=*, mark size=1.1pt, line width=1pt, mark options={solid}] coordinates {\morelmrealt};
\addplot[cdorange, densely dotted, line width=0.9pt, domain=6.5:310, samples=2] {8.9};
\node[font=\scriptsize,text=cdblue,anchor=south west] at (axis cs:9,66) {No loss};
\node[font=\scriptsize,text=cdblue,anchor=south west] at (axis cs:42,2) {Win};
\nextgroupplot[title={(c) OWT: repeated 4-grams (\%)}, ymin=0, ymax=12, ytick={0,5,10}]
\addplot[cdblue, densely dashed, mark=square*, mark size=1.1pt, line width=1pt, mark options={solid}] coordinates {\moreowtrep};
\addplot[cdgray, line width=0.9pt, domain=6.5:310, samples=2] {3.924530328781856};
\end{groupplot}
\end{tikzpicture}\\[-2pt]
\ref*{morelegend}
\caption{\textbf{What more evaluations buy} (LangFlow). (a) Generative perplexity (entropy stays near 4.39 on LM1B; on OpenWebText it falls from 5.56 to 5.36 between 32 and 256 NFEs). (b) Percentage of 192 pairs with a consistent win (solid) or no consistent loss (dotted) against real text on the samples of (a); orange: native sampling. Judge protocol: \cref{app:judge}. (c) Repeated 4-grams in OpenWebText samples.}
\label{fig:more}
\end{figure}
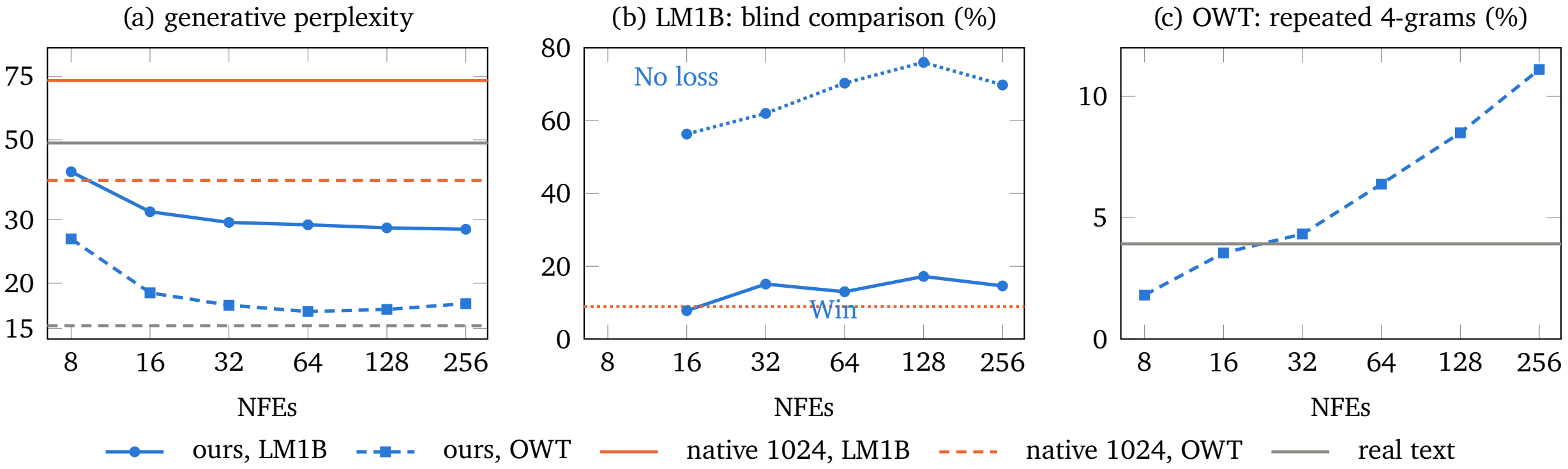

On LangFlow, 16--32 NFEs capture most of the reduction in Gen-PPL (\cref{fig:more}a). On OpenWebText, perplexity falls to 17.4 at 32 NFEs and 16.7 at 64, then plateaus, while repeated 4-grams climb from 4.3\% at 32 NFEs to 8.5\% at 128 and 11.1\% at 256. On LM1B, perplexity continues to decline at essentially unchanged entropy, from 29.5 at 32 NFEs to 28.2 at 256. To test the role of feedback on OpenWebText, we update the draft every other step at 64 NFEs and every fourth step at 128 NFEs. With 32 draft updates in both cases, Rep4 stays at 4.6--4.7\%, close to the 4.3\% at 32 NFEs (\cref{app:more}). Here repetition tracks the number of draft updates more closely than the number of network calls, consistent with feedback reinforcing copying (\cref{sec:comp}).

\suppressfloats[t]

\subsection{Quality at the word and sentence levels}
\label{sec:real}

The quality gains are strongest at the word and sentence levels. LM1B isolates sentence-level quality because each sample consists of unrelated sentences. The gap in blind preferences is smallest at 128 NFEs (\cref{fig:more}b). The judge consistently favors our text in 33 of 192 pairs and real text in 46. The difference is not statistically significant ($p=0.18$). At 16--32 NFEs, words absent from a large LM1B lexicon occur less than half as often in our text as in real text (\cref{app:variety}). Across budgets, real text still receives more consistent wins despite its higher perplexity.

On OpenWebText, most of the predictability gain is already present when GPT-2 Large conditions on only the preceding 16 tokens. The judge likewise cites fewer invented words and grammatical errors, while meaning-related defects remain common (\cref{app:local}). Document-level coherence changes little, and in full-text comparisons the judge prefers real text in 190 of 192 pairs (with one pair favoring ours).

\section{Diversity across samples}
\label{sec:price}

Within-sample entropy and Rep4 describe individual texts. To measure phrase overlap across independently generated texts, we use Self-BLEU. On LangFlow-OpenWebText, Self-BLEU rises from 0.121 for native sampling to 0.244--0.245 for CDLM-Solver at 16--32 NFEs (1024 texts per setting). High within-sample entropy can therefore coexist with greater similarity across samples.

\begin{figure}[t]
\centering
\begin{tikzpicture}
\begin{groupplot}[group style={group size=2 by 2, horizontal sep=1.1cm, vertical sep=1.3cm},
width=0.50\linewidth, height=4.2cm, tick label style={font=\scriptsize}, label style={font=\scriptsize}, title style={font=\scriptsize,yshift=-1ex},
xlabel={coverage},legend style={font=\tiny,draw=none,fill=none,row sep=-2pt}]
\input{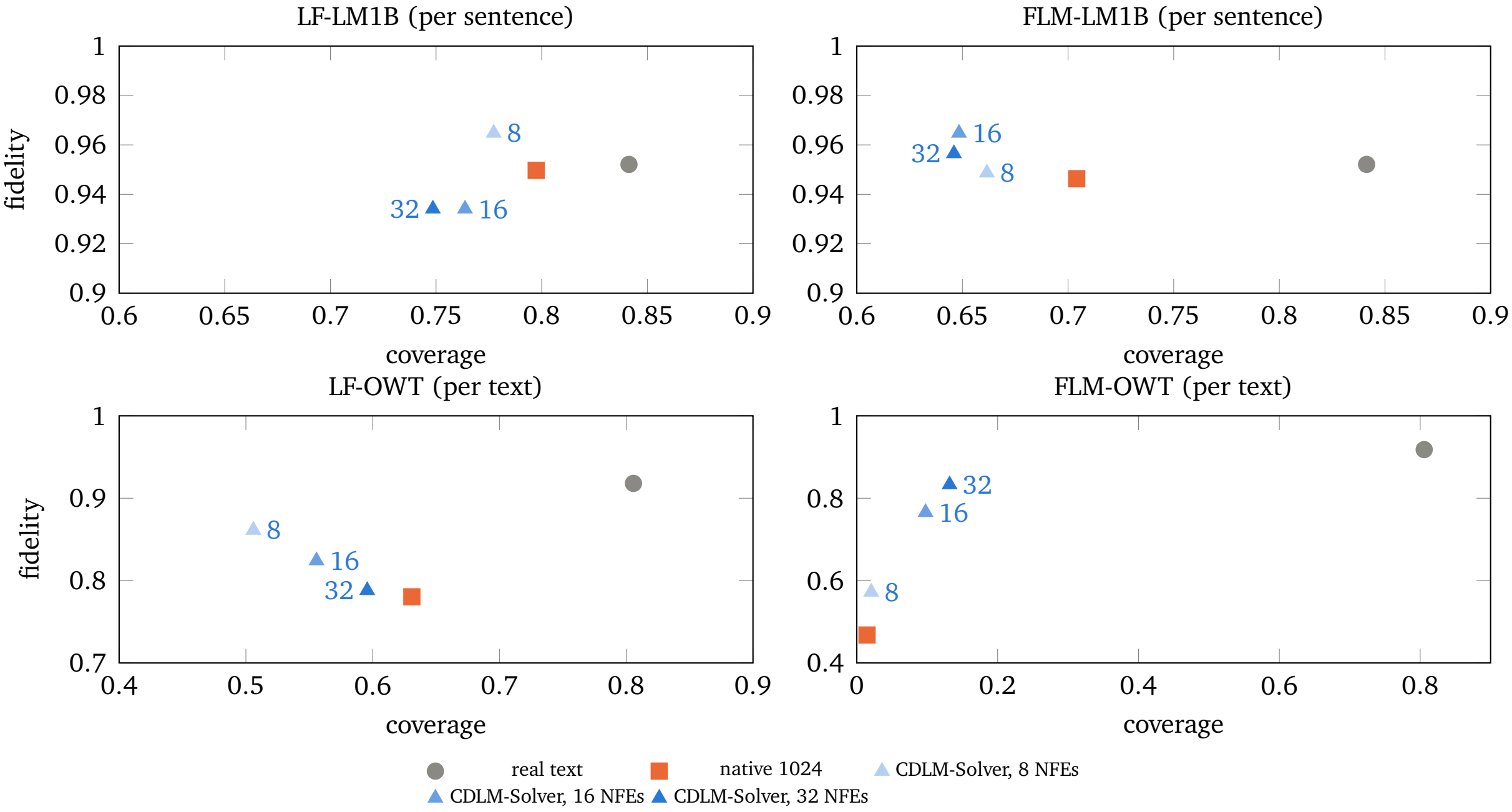}
\end{groupplot}\end{tikzpicture}\\[-2pt]
\ref*{prclegend}
\caption{\textbf{Fidelity and coverage.} Per-text comparisons use 1024 samples per source; LM1B sentence-level comparisons use 2048 sentences drawn from those sets. LF-OWT points use recipe B.}
\label{fig:prc}
\end{figure}

In a text embedding space, \emph{fidelity} is the fraction of generated texts that lie near a real text. \emph{Coverage} is the fraction of real texts that lie near a generated text~\citep{kynkaanniemi2019prd} (definitions in \cref{app:eval}). Because LM1B combines unrelated sentences into each sample, we evaluate both individual sentences and whole texts (\cref{fig:prc,tab:varcalls}). At 16--32 NFEs, LangFlow's sentence-level coverage remains close to that of native sampling (0.749--0.764 vs.\ 0.797), whereas whole-text coverage drops more sharply (0.281--0.305 vs.\ 0.613). Pooling unrelated sentences into a single embedding can magnify small shifts in the distribution of individual sentences (\cref{app:eval}).

For LangFlow on OpenWebText, \cref{tab:owtconfig} compares the initial configuration (recipe A, \cref{tab:frozen}) with the tuned configuration used in \cref{tab:main} (recipe B, \cref{tab:tunedconfig}). At 16--32 NFEs, recipe A comes close to native coverage. Recipe B lowers Gen-PPL relative to A at similar entropy, but both fidelity and coverage fall. At 8 NFEs, recipe B improves both fidelity and coverage over recipe A. On FLM, CDLM-Solver improves both fidelity and coverage over native sampling on OpenWebText. On LM1B, it improves fidelity but reduces coverage (\cref{app:variety}).

\begin{table}[htbp]
\centering\small\setlength{\tabcolsep}{4pt}
\caption{\textbf{Two LangFlow-OpenWebText configurations}, each evaluated on 1024 samples. Recipes A and B are specified in \cref{app:tuning}.}
\label{tab:owtconfig}
\begin{tabular}{@{}llrrrrr@{}}\toprule
Recipe & NFEs & Gen-PPL & Entropy & Self-BLEU & Fidelity & Coverage \\ \midrule
A & 8 & 39.8 & 5.49 & 0.186 & 0.745 & 0.430 \\
A & 16 & 21.0 & 5.54 & 0.220 & 0.862 & 0.616 \\
A & 32 & 18.3 & 5.53 & 0.228 & 0.854 & 0.625 \\
B & 8 & 26.7 & 5.60 & 0.235 & 0.861 & 0.506 \\
B & 16 & 18.9 & 5.57 & 0.245 & 0.824 & 0.556 \\
B & 32 & 17.3 & 5.54 & 0.244 & 0.788 & 0.596 \\
\midrule
Native & 1024 & 37.5 & 5.27 & 0.121 & 0.780 & 0.631 \\
Real text & -- & 15.2 & 5.45 & 0.138 & 0.918 & 0.806 \\
\bottomrule\end{tabular}\end{table}

The entropy floor used to select sampler configurations in \cref{sec:exp} therefore does not guarantee broad coverage across samples. Other distributional metrics respond differently to the same changes; full results and calibration appear in \cref{app:variety,app:eval}.

On LangFlow-OpenWebText, samples share more phrases with one another yet repeat fewer phrases internally. In a separate comparison with 256 samples per setting (\cref{tab:matched}), Rep4 falls from 8.4\% under native sampling to 4.3\% with CDLM-Solver at 32 NFEs. Lowering the native sampler's temperature to $T=0.9$ yields similar Gen-PPL (16.7 vs.\ 17.4) but lower entropy (4.76 vs.\ 5.56) and much higher Rep4 (18.5\%). Noise-vote withdrawal lowers Gen-PPL with far less change in within-sample entropy (\cref{fig:frontier}).

\FloatBarrier
\section{Related work}
\label{sec:related}

\paragraph{Continuous diffusion language models.} Diffusion-LM~\citep{li2022diffusionlm}, CDCD~\citep{dieleman2022cdcd}, Plaid~\citep{gulrajani2023plaid}, and TESS~\citep{mahabadi2024tess} diffuse embeddings or simplex logits, with LangFlow~\citep{chen2026langflow} and FLM~\citep{lee2026flm} as strong recent examples. Diffusion-LM rounds each prediction to its nearest word embedding (clamping). We test a related rule that selects the most likely token at each position (\cref{sec:abl}). In discrete diffusion~\citep{sahoo2024mdlm,lou2024sedd}, some decoders unmask the most confident positions first~\citep{chang2022maskgit,nie2025llada}. Recent methods coordinate these choices within a step through an extra pass~\citep{yao2026cocommit} or set selection~\citep{feng2026setcommit}. CDLM-Solver encourages neighboring positions to settle together through feedback across denoising steps. Self-conditioning---feeding the model its own prediction as an additional input~\citep{chen2023analogbits}---is standard in CDLMs~\citep{dieleman2022cdcd,gulrajani2023plaid,mahabadi2024tess,chen2026langflow}. On LangFlow, passing the previous step's predictions as a draft gives neighboring positions an additional channel for feedback. Distillation~\citep{deschenaux2024sdtt,lee2026flm} can also reduce the number of sampling steps. CDLM-Solver requires no additional training.

\paragraph{Extrapolation along the trajectory.} High-order solvers~\citep{lu2022dpm,lu2022dpmpp,zhang2023deis,zhao2023unipc} use past evaluations to integrate the ODE more accurately, whereas lookahead~\citep{zhang2023lookahead}, history guidance~\citep{sadat2026higs}, and momentum guidance~\citep{liao2026momentum} extrapolate to improve sample quality. On a uniform grid, ordinary extrapolation and LA-DDIM agree after matching their coefficients (\cref{app:baselines}). We study how the lead controls the stability of an undecided prediction. CDLM-Solver uses this analysis to place evaluations, discounts the contribution of the initial noise and limits excessive copying.

\paragraph{Decoding autoregressive models.} Decoding strategies that favor likely tokens can improve text quality in autoregressive models, though they can increase repetition~\citep{holtzman2020nucleus}. Repetition penalties~\citep{keskar2019ctrl}, Mirostat~\citep{basu2021mirostat}, and typical sampling~\citep{meister2023typical} adjust the distribution of the next token as decoding proceeds. Our composition projection constrains statistics across all positions at each denoising step, such as the mean probability of copying a token.

\paragraph{Contrasting predictions.} Classifier-free guidance~\citep{ho2022cfg} contrasts conditional and unconditional predictions, while autoguidance~\citep{karras2024autoguidance} contrasts a model with a weaker copy of itself. The weaker model is expected to make similar but larger errors. Self-guidance~\citep{li2024selfguidance}, contrastive decoding~\citep{li2023contrastive}, and LoopCD~\citep{yu2026loopcd} instead contrast against a noisier input, a smaller model, or an earlier loop. CDLM-Solver uses an earlier prediction from the same network as a reference. Extrapolating the change in predictions strengthens feedback between positions without an extra network call.

\section{Conclusion}
\label{sec:conclusion}

A model that assigns too much probability to incompatible tokens can still tell us which tokens go together.
CDLM-Solver uses this information by strengthening feedback between positions.
In our two-position example, the undecided state first loses stability in the direction that favors compatible pairs.
On pretrained CDLMs, measuring how strongly positions respond to one another helps us concentrate evaluations where neighboring tokens tend to settle together.
The same feedback can also reinforce copying, which we limit using statistics from the model's own flow samples.

Across LangFlow and FLM on LM1B and OpenWebText, 16 NFEs reduce Gen-PPL by 33--57\% relative to 1024 native steps. Blind comparisons also favor CDLM-Solver over native sampling on both LangFlow datasets.

\paragraph{Limitations.} The improvements are strongest in words, phrases, and sentences, with little change in document-level coherence (\cref{app:local}). On LangFlow, independent samples share more phrases than under native sampling even when within-sample entropy remains high (\cref{sec:price}). Our main experiments cover two models of roughly 170M parameters, with transfer tests on two additional models. We use one LLM judge for the main comparisons and a second judge to check a subset (\cref{app:judge}).

For models with self-conditioning, an open question is whether training can help each position make better use of its neighbors' predictions in the draft. The broader challenge is to strengthen coordination within a text while preserving diversity across samples.

\begingroup
\setlength{\bibsep}{6pt plus 1pt minus 1pt}
\bibliographystyle{plainnat}
\bibliography{refs}
\endgroup

\clearpage
\appendix
\section{Theory and derivations}
\label{app:deriv}

We first establish the properties of an ideal denoiser, then derive the two-part state, the response decomposition, the stability of the feedback loop, and the composition projection used in \cref{sec:obs,sec:method}.

We write the two-part state as $z=s\,\varepsilon_0+c\,\xbar$, where $s=\sigma_\lambda$ and $c=\alpha_\lambda$ for LangFlow, and $s=1-t$ and $c=t$ for FLM.

\subsection{The ideal model: flow sampling, timely confidence, and calibration}
\label{app:ideal}
We call a model ideal with belief $p$ if, for every $\lambda$, state $z$, and position $i$, $p_\theta(x\mid z,\lambda)_i=\Pr_{X\sim p}(X_i=x\mid Z_\lambda=z)$ with $Z_\lambda=\alpha_\lambda e(X)+\sigma_\lambda\varepsilon$. Write $q^p_\lambda$ for the law of $Z_\lambda$.

\begin{proposition}[flow sampling draws from the belief]
\label{prop:faithful}
If the model is ideal with belief $p$ and the sampler integrates the probability-flow ODE exactly from $z\sim q^p_{\lambda_1}$, its state at every $\lambda$ is distributed as $q^p_\lambda$ and, in the zero-noise limit, its generated text is distributed as $p$.
\end{proposition}
\begin{proof}
The probability-flow ODE of the family $q^p_\lambda$ depends on $p$ only through the score of $q^p_\lambda$, which Tweedie's formula expresses via the posterior mean $\E_p[e(X)\mid z]$; this mean depends only on the per-position marginals, which the ideal network returns. The ODE transports $q^p_{\lambda_1}$ to $q^p_\lambda$ by the continuity equation, and as $\lambda\to\infty$, $q^p_\lambda$ concentrates on $e(X)$ with $X\sim p$. At the low-SNR initial levels used in practice, $q^p_{\lambda_1}$ is well approximated by pure noise.
\end{proof}

\begin{proposition}[on-time confidence]
Under the assumptions of \cref{prop:faithful}, the network's mean confidence on the state a run holds at $\lambda$ equals its mean confidence on the run's final text corrupted to $\lambda$ with fresh noise $\varepsilon'$ independent of everything else.
\end{proposition}
\begin{proof}
The trajectory state is distributed as $q^p_\lambda$ by \cref{prop:faithful}; the final text is distributed as $p$ and $\varepsilon'$ is independent of it, so the re-corrupted text is also distributed as $q^p_\lambda$. Confidence is a fixed function of $(z,\lambda)$.
\end{proof}
The noise must be fresh: because the final text is a deterministic function of the run's own initial noise, corrupting it with $\varepsilon_0$ gives the network far more evidence than corruption with independent noise (on LangFlow-LM1B, mean confidence is 0.62 instead of 0.24 at $\lambda=-3$). An additional check compares the measured Jacobian with the same-position covariance blocks predicted by the network's marginals. LangFlow agrees in trace (ratio 0.99--1.03) and in the direction of local responses (cosine 0.95--1.0 over the decision range), while FLM deviates late in sampling.

For a network that takes a draft, \cref{fig:conf} evaluates the two inputs with their respective drafts: the trajectory state with the draft passed by the sampler, and the re-corrupted final text with the draft computed on that same state as in training. With a same-state draft, both confidence measurements are functions of the current state alone and agree within 0.022 under flow sampling. Rolling self-conditioning passes the previous step's guess instead and runs ahead by about 0.092 at its peak because its draft carries decisions that the state does not yet support. Evaluating both inputs without a draft isolates the state alone: the state of rolling self-conditioning is then nearly on time (lead 0.04), confirming that its lead resides in the draft, whereas the state of CDLM-Solver itself runs ahead (0.35).

\begin{proposition}[reconstructability and calibration]
If the model is ideal with belief $p$, then (a) $\E_{X\sim p}\,\mathrm{recon}(X,\lambda)$ is non-decreasing in $\lambda$, and (b) it equals the mean confidence on $Z\sim q^p_\lambda$, where $\mathrm{recon}(X,\lambda)$ is the expected fraction of positions whose most likely token at the corrupted state equals $X_i$.
\end{proposition}
\begin{proof}
(b) Given $Z$, the argmax token $\hat a_i$ is correct with probability $p_\theta(\hat a_i\mid Z,\lambda)_i=\max_x p_\theta(x\mid Z,\lambda)_i$; averaging over $Z$ and positions yields the claim. (a) For $\lambda_1<\lambda_2$, $Z_{\lambda_1}$ has the law of a scaled $Z_{\lambda_2}$ plus independent Gaussian noise, so $X\to Z_{\lambda_2}\to Z_{\lambda_1}$ is a Markov chain; the Bayes accuracy of a degraded observation cannot be higher, and the argmax is the Bayes-optimal decision rule.
\end{proof}
Neither property is guaranteed for an individual text or for texts not drawn from $p$; on real text, both are verified empirically. LangFlow's confidence matches its reconstructability on corrupted real text (expected calibration error 0.023), making confidence a reliable measure of reconstruction accuracy on these inputs.

\subsection{The two-part state along deterministic trajectories}
For LangFlow, write the state in noise units as $y=z/\sigma_\lambda$, and let $u=e^\lambda=\alpha/\sigma$. The DDIM update \cref{eq:ddimapp} reads $y_{k+1}=y_k+(u_{k+1}-u_k)\,q_k$, so by induction from $y_1=\varepsilon_0+u_1\xbar_1$,
\begin{equation}
y_k=\varepsilon_0+u_k\,\xbar_k,\qquad \xbar_k=\frac{u_1\xbar_1+\sum_{j<k}(u_{j+1}-u_j)\,q_j}{u_k},
\end{equation}
that is, $z=s\,\varepsilon_0+c\,\xbar$ with $s=\sigma$ and $c=\sigma u=\alpha$; $\xbar$ is a running average of past targets weighted by increments of $u$. For FLM, $z=(1-t)\varepsilon+t\,\xbar$ holds by the same induction with $s=1-t$ and $c=t$. The initial noise enters every state with a known, $\lambda$-dependent coefficient and is never updated.

\subsection{The posterior as an exponential family, and Tweedie's formula}
\label{app:posterior-tweedie}
Under the forward process $z=\alpha x+\sigma\varepsilon$ with constant-norm embeddings (exact for FLM's one-hot vectors and approximate for LangFlow's normalized embeddings), $\log p(z\mid x)=c_1\langle z,x\rangle+\text{const}$ with $c_1=\alpha/\sigma^2$. Hence $p(x\mid z)\propto\pi(x)\exp(\langle\eta,x\rangle)$ with natural parameter $\eta=c_1z=u\,y$. Substituting the two-part state gives
\begin{equation}
\eta \;=\; u\,\varepsilon_0+u^2\,\xbar .
\end{equation}
For an exponential family, the derivative of the mean with respect to the natural parameter is the covariance, $\partial\xhat/\partial\eta=\Sigma=\mathrm{Cov}(x\mid z)$; this is Tweedie's formula~\citep{robbins1956empirical,efron2011tweedie} in natural coordinates. In particular, $J=\partial\xhat/\partial\xbar=u^2\Sigma=e^{2\lambda}\Sigma$, which is symmetric and positive semi-definite with same-position blocks $e^{2\lambda}E^\top(\mathrm{diag}\,p_i-p_ip_i^\top)E$. Two evaluations per probe direction yield finite-difference estimates of $Jv$; comparing their trace and local responses with the predicted same-position blocks gives the checks in \cref{app:ideal}.

\subsection{The three-term decomposition}
\label{app:noise-decomp}
Along a trajectory, $\xhat$ depends on $\lambda$ only through $\eta=c_1(\lambda)\,z$. Differentiating and splitting $z=s\varepsilon_0+c\,\xbar$ yields \cref{eq:decomp}:
\begin{equation}
\frac{d\xhat}{d\lambda}=\Sigma\,\frac{d\eta}{d\lambda}=\Sigma\big[c_1'\,z+c_1\,\dot z\big]=\Sigma\big[c_1'\,s\,\varepsilon_0+c_1'\,c\,\xbar+c_1\,\dot z\big].
\end{equation}
The first two terms form the label part: the response of the predicted mean to a change in noise level at a fixed state. This response is an exponential tilt of the joint posterior. The first term is the network's re-reading of the fixed initial noise (the noise vote), and the second re-weights the written part. The third term is the response to the state's motion. Substituting $\dot z=s'\varepsilon_0+c'\xbar+c\,\dot{\xbar}$ gives $c_1c\,\Sigma\dot{\xbar}=J\dot{\xbar}$ from the motion of the written part. The remaining terms track the drift of $s$ and $c$. In coordinates $(\varepsilon_0,\xbar)$, the coefficient of $\varepsilon_0$ in $\eta$ is $u=c_1s$, whose derivative $u'=c_1's+c_1s'$ adds to the noise vote the shrinkage of the state's own noise component; that shrinkage belongs to the state's motion and is not removed. Inside the window, it accounts for a fraction $\alpha^2/(1+\alpha^2)<0.022$ of the noise vote on LangFlow, and $t/(1+t)$ on FLM, whose label response is weak ($r<1$).

In discrete form, consider two evaluations at $\lambda_j$ and $\lambda_k$, with $j<k$.
At the current state $z_k$, discounting the increase in the noise vote amounts to shifting the natural parameter by
\[
\delta\eta=[c_1(\lambda_j)-c_1(\lambda_k)]\,s(\lambda_k)\varepsilon_0.
\]
For the exact joint posterior $P_k$, this gives the exponential tilt
\[
\widetilde P_k(X)\propto P_k(X)
\exp\!\left(\sum_i\langle\delta\eta_i,e(X_i)\rangle\right).
\]

Although the exponential factor separates across positions, the posterior generally does not.
Reweighting one position can therefore change the marginal distribution at another.
\Cref{eq:untilt} approximates this correction by applying each factor only to the current distribution $p_{k,i}$ at the corresponding position.
This approximation omits the indirect effect of the correction through dependencies between positions.

Noise-vote withdrawal in step~3 of Appendix~\ref{app:steps} uses the same per-position approximation, subtracting $\kappa$ times the current noise vote $c_1(\lambda_k)s(\lambda_k)\langle\varepsilon_{0,i},e(x)\rangle$ from each token's log probability.
Both corrections incorporate the label sensitivity $r(\lambda_k)$ described in Appendix~\ref{app:quant}.

\subsection{Fixed points of the feedback loop}
\label{app:feedback}

\paragraph{From one call to the next.}
On a uniform grid, \cref{eq:ordinary,eq:targetupdate} give
\[
\xbar_{k+1}-\xbar_k
=(1-e^{-h})(\xhat_k-\xbar_k)+\gamma_h(\xhat_k-\xhat_{k-1}).
\]
Moving the last difference to the left gives \cref{eq:fast}.
For the actual step, the derivative of $\xbar_{k+1}$ with respect to $\xbar_k$ at fixed $w_k$ and $\lambda_k$ is $\gamma_hJ+(1-e^{-h})(J-I)$.
The second term is $O(h)$ for bounded $J$.

\begin{proof}[Proof of \cref{prop:amplification}]
By Tweedie's formula~\citep{robbins1956empirical,efron2011tweedie}, $J=e^{2\lambda}\Sigma$ (Appendix~\ref{app:posterior-tweedie}).
For fixed $w$ and $\lambda$, differentiating $\mathcal T$ at $\xbar_*$ gives $D\mathcal T(\xbar_*)=\gamma_h J$. Thus
\[
\mathcal T(\xbar_*+\delta)-\xbar_*=\gamma_h J(\xbar_*,\lambda)\delta+O(\|\delta\|^2).
\]
Since $J$ is symmetric and positive semidefinite, the largest feedback multiplier is $\gamma_h\rho(J)=\|D\mathcal T(\xbar_*)\|_2$.
If it is below one, continuity gives a contraction in a neighborhood of $\xbar_*$.
If it exceeds one, a leading eigenvector gives an unstable direction.
\end{proof}

\paragraph{The two-position example.}
Vary the total probability $p$ of the compatible pairs in \cref{tab:toy}, giving each probability $p/2$ and each mismatch probability $(1-p)/2$.
The two marginals remain uniform.
At $w=\varepsilon_0=0$, the covariance at the origin has diagonal entries one and off-diagonal entries $2p-1$.
Writing $\tau=\gamma_h e^{2\lambda}$, the two multipliers are $\mu=2p\tau$ along $(1,1)$ and $2(1-p)\tau$ along $(1,-1)$.
For $1/2<p<1$, a small perturbation grows to first order along $(1,1)$ and shrinks along $(1,-1)$ precisely when
\[
\frac{1}{2p}<\tau<\frac{1}{2(1-p)} .
\]
The interval shrinks to a point as $p$ decreases to $1/2$. At $p=0.8$ it gives $1<\mu<4$.
For fixed $\gamma_h>0$, the width of this interval in $\lambda$ is $\Delta\lambda=\tfrac12\log\bigl(p/(1-p)\bigr)$. Stronger dependence widens the interval, while increasing the lead $H$ at fixed $h$ shifts it to earlier noise levels.

To obtain \cref{fig:pair}, first suppose both positions last predicted the same mean $t$.
At $\xbar=\gamma_h(t,t)$, the unnormalized posterior weights of \texttt{new york} and \texttt{san diego} are $p e^{2\tau t}$ and $p e^{-2\tau t}$, respectively. Each mismatched pair has weight $1-p$.
The two positions again predict the same mean,
\[
G(t)=\frac{p\sinh(2\tau t)}{1-p+p\cosh(2\tau t)},\qquad
G'(t)=\mu\,\frac{p+(1-p)\cosh(2\tau t)}{(1-p+p\cosh(2\tau t))^2},\qquad
\mu=2p\tau .
\]
If the two means are $(t,-t)$, the next means are $(G_-(t),-G_-(t))$, where $G_-$ replaces $p$ by $1-p$ in $G$ at fixed $\tau$. These recursions give \cref{fig:pair}a.

For $p=0.8$, $G'(t)$ decreases strictly from $\mu$ to zero as $t$ increases from zero.
Thus $G$ is strictly concave on the positive half-line.
Since $G(0)=0$ and $G(1)<1$, there is a positive fixed point $t_*$ if and only if $\mu>1$, and it is unique.
By symmetry, $-t_*$ is also a fixed point.

Both are attracting. Along $(1,1)$, strict concavity gives $0<G'(t_*)<G(t_*)/t_*=1$.
Along $(1,-1)$, the posterior variance is twice the probability of a mismatch. Writing $a=2\tau t_*$, the multiplier is
\[
\frac{2\tau(1-p)}{1-p+p\cosh a}=\frac{1-p}{p}\frac{a}{\sinh a}<\frac14 ,
\]
where the equality uses $G(t_*)=t_*$.
Thus the two positions can settle on either compatible pair. An exactly symmetric initialization stays at the origin until a perturbation breaks the tie.

For comparison, consider flow sampling at temperature $T>0$ in the same example. At the origin, the two tokens at each position are equally likely, so dividing the logits by $T$ changes the Jacobian from $J$ to $J/T$. Along an eigenvector of $J$ with eigenvalue $r$, one flow step has multiplier $e^{-h}+(1-e^{-h})r/T$. At $T=1/\gamma_h$, this becomes $1+(1-e^{-h})(\gamma_h r-1)$. It therefore crosses one at the same $\lambda$ as the multiplier $\gamma_h r$ of the frozen map at unit temperature.

\paragraph{Which fixed point loses attraction?}
Under the assumptions of \cref{prop:amplification}, there is a fixed point at every lead.
To see this, let $\pi$ be the model's belief and $u=e^\lambda$.
For fixed $w$, $\lambda$ and $\varepsilon_0$, define
\[
\Psi(\xbar)=u^{-2}\log\sum_X\pi(X)\exp\!\big(\langle u\varepsilon_0+u^2\xbar,e(X)\rangle\big),
\qquad
\Phi(\xbar)=\tfrac12\|\xbar-w\|^2-\gamma_h\Psi(\xbar).
\]
The posterior calculation above gives $\nabla\Psi=F$ and $\nabla^2\Psi=J\succeq0$.
Thus $\mathcal T(\xbar)=\xbar-\nabla \Phi(\xbar)$ and $\nabla^2\Phi=I-\gamma_h J$.
Bounded embeddings imply at most linear growth of $\Psi$, so $\Phi$ attains a minimum. Every minimizer is a fixed point.
Convexity of $\Psi$ gives $\Psi(y)\ge\Psi(\xbar)+\langle F(\xbar,\lambda),y-\xbar\rangle$.
Substituting $y=\mathcal T(\xbar)$ yields
\[
\Phi(\mathcal T(\xbar))\le \Phi(\xbar)-\tfrac12\|\mathcal T(\xbar)-\xbar\|^2 .
\]
The test in \cref{prop:amplification} concerns the particular fixed point near which the predictions are being made.
At the first crossing in the example above, the origin loses positive curvature along $(1,1)$ while retaining it along $(1,-1)$.

\paragraph{Amplification before the crossing.}
Along a smooth limiting branch of \cref{eq:fast}, $w=\xbar-HF(\xbar,\lambda)$ and $\dot w=\xhat-\xbar$.
Differentiating the first identity and using the second gives
\begin{equation}
(I-HJ)\dot{\xbar}=\xhat-\xbar+H b,\qquad
b=\left.\partial_\lambda F\right|_{\xbar,\varepsilon_0}.
\label{eq:loop}
\end{equation}
For $H\rho(J)<1$, $(I-HJ)^{-1}=I+HJ+(HJ)^2+\cdots$.
Along a unit eigenvector $v$ of $\Sigma$ with eigenvalue $s_v$,
\[
\langle v,\dot{\xbar}\rangle
=\frac{\langle v,\xhat-\xbar+H b\rangle}{1-He^{2\lambda}s_v}.
\]
The amplification factor increases with posterior variance, though the numerator can vanish.
At $H\rho(J)=1$, the matrix in \cref{eq:loop} becomes singular.
The discrete argument in \cref{sec:commit} requires no smooth continuation through this level.

\paragraph{What changes when we discount the noise vote?}
For $j=k-1$, substituting \cref{eq:extrap} in the same calculation gives
\[
w_{k+1}-w_k=(1-e^{-h})(\xhat_k-\xbar_k)+\gamma_h(\tilde x_k-\xhat_k).
\]
On a compact interval with smooth noise coefficients and bounded label sensitivity, the change in $c_1$ over one step is $O(h)$.
With fixed noise and bounded embeddings, the tilt in \cref{eq:untilt} thus changes the mean by $O(h)$.
It affects the drift of $w$ even as $h\to0$, while the leading map at fixed $w$ and $\lambda$ is unchanged for the same prediction function $F$.

To make the change in drift explicit, suppose the denoiser returns the exact posterior marginals, with $r_k=1$ and no other corrections.
Let $\Sigma_{\rm diag}$ retain only the same-position blocks of the posterior covariance $\Sigma$.
The shift in the natural parameter in Appendix~\ref{app:noise-decomp} is $\delta\eta=-h c_1's\varepsilon_0+O(h^2)$.
Since \cref{eq:untilt} tilts each marginal separately, differentiating its mean with respect to its own natural parameter gives
\[
\tilde x_k-\xhat_k
=\Sigma_{\rm diag}\delta\eta+O(h^2)
=-h\Sigma_{\rm diag}c_1's\varepsilon_0+O(h^2).
\]

Tilting the joint posterior would instead give the full covariance $\Sigma$ in place of $\Sigma_{\rm diag}$.

Thus, along a smooth limiting branch, the equation for the written part becomes
\[
(I-HJ)\dot{\xbar}=\xhat-\xbar+H\big(b-\Sigma_{\rm diag}c_1's\varepsilon_0\big).
\]
The correction involves only the same-position covariance blocks, while the feedback through the state still depends on the full Jacobian $J=e^{2\lambda}\Sigma$.
Its cross-position blocks allow \texttt{york} to reinforce \texttt{new}.

\paragraph{From the reference onset to the full sampler.}
Changing the drift changes the states at which we evaluate $J$.
Temperature, withdrawal and composition projection can also change the prediction function itself.
With a rolling draft $d_k=\xhat_{k-1}$, write the corrected prediction as $F(\xbar_k,\lambda_k,d_k)$.
Since $\xbar_k=w_k+\gamma_h d_k$, the map on drafts at fixed $w$ and $\lambda$ and its derivative, where defined, are
\[
\mathcal D(d)=F(w+\gamma_h d,\lambda,d),\qquad
D\mathcal D(d)=\gamma_h\partial_{\xbar}F+\partial_d F .
\]
A change in the prediction thus reaches the next call through both the state and the draft.
Using an earlier prediction $j<k-1$ also changes the recurrence.
These distinctions explain why we use the draft-free crossing as a reference when allocating evaluations in \cref{sec:window}.

\subsection{The information projection}
For a single position, minimizing $\KL(p'\,\|\,p)$ subject to $p'(S)\le m^\ast$ gives, via a Lagrange multiplier $\beta\ge0$, $p'(x)\propto p(x)e^{-\beta\mathbb{1}[x\in S]}$~\citep{csiszar1975idivergence}, with $\beta=0$ when the constraint is inactive. Constraining the average across positions with one shared multiplier $\beta$ per sample yields the same exponential form; the average mass is monotonically decreasing in $\beta$, justifying the bisection procedure in \cref{app:proj}. The ratio $p'(x)/p'(x')$ of any two tokens outside $S$ (or any two inside $S$) remains unchanged.

\section{The sampler in full}
\label{app:algo}

This section specifies CDLM-Solver in full for LangFlow and FLM. Per-model calibration measurements are described in \cref{app:quant}, and the search procedure and selected configurations for all four models appear in \cref{app:tuning}.

\subsection{Models, states, and updates}
\label{app:models}

\paragraph{LangFlow.} We use the released LM1B (BERT vocabulary, $V=30522$, $L=128$) and OpenWebText (GPT-2 vocabulary, $V=50257$, $L=1024$) checkpoints in fp32. The model is variance preserving, with $\alpha(\lambda)=\operatorname{sigmoid}(2\lambda)^{1/2}$ and $\sigma_\lambda=\operatorname{sigmoid}(-2\lambda)^{1/2}$, and the network receives the noise level as the label $-2\lambda$. CDLM-Solver passes the previous step's processed posterior mean as the self-conditioning input (step 5 below); the first call receives zero. With token-embedding matrix $E\in\mathbb{R}^{V\times d}$, the posterior mean at position $i$ is $\xhat_i=\sum_x p_i(x)\,e_x$. The update from $(z,\lambda_k)$ toward a target $q$ at $\lambda_{k+1}$ is the model's Euler step in EDM form, which is equivalent to the DDIM data-prediction step
\begin{equation}
z' \;=\; \alpha_{k+1}\,q+\frac{\sigma_{k+1}}{\sigma_k}\,\big(z-\alpha_k\,q\big).
\label{eq:ddimapp}
\end{equation}
The two-part coefficients of \cref{eq:split} are $s(\lambda)=\sigma_\lambda$ (noise) and $c(\lambda)=\alpha(\lambda)$ (data), and the coefficient of $\langle z,x\rangle$ in $\log p(z\mid x)$ is $c_1(\lambda)=\alpha/\sigma^2$.

\paragraph{FLM.} We use the released FLM-B checkpoints for LM1B and OpenWebText. The state lives in $\mathbb{R}^{V}$ per position: $z=(1-t)\,\varepsilon+t\,x$, where $x$ is a one-hot vector and $t=\operatorname{sigmoid}(\lambda)$. The network is queried at its own time variable $\tau(t)$, given by the authors' lookup table. The posterior mean is the probability vector itself ($E=I$). The update is $z'=z+(t_{k+1}-t_k)(q-z)/(1-t_k)$, with $s=1-t$, $c=t$, and $c_1=t/(1-t)^2$.

\paragraph{Noise.} Sample $j$ uses $\varepsilon_j\sim\mathcal{N}(0,I_{L\times D})$ drawn from a generator seeded with $\textit{seed}+j$, where $D$ is the token-embedding dimension (LangFlow) or $V$ (FLM).

\subsection{The sampler step by step}
\label{app:steps}

Given the commitment window $[\lambda_{\rm on},\lambda_{\rm end}]$ and a budget of $M$ NFEs, we set $\lambda_k=\lambda_{\rm on}+(k-1)(\lambda_{\rm end}-\lambda_{\rm on})/(M-1)$ for $k=1,\dots,M$ and $h_k=\lambda_{k+1}-\lambda_k$. Define the noise component $z^{\rm n}_k=s(\lambda_k)\,\varepsilon$.

\textbf{Initial state} (no network call): $z_1=s(\lambda_1)\,\varepsilon+c(\lambda_1)\,\mu_0$, where $\mu_0=p_0E$ (LangFlow) or $p_0$ (FLM) is the posterior mean under the model prior $p_0$ (\cref{app:prior}), shared across all positions.

For $k=1,\dots,M$:
\begin{enumerate}
\item \textbf{Call.} $\ell=f_\theta(z_k,\lambda_k)$; $p=\mathrm{softmax}(\ell/T)$ per position.
\item \textbf{Readout} (if $k=M$). LangFlow: $\hat{y}_i=\arg\max_x\ell_i(x)$. FLM: apply step 4 to $p$, then $\hat{y}_i=\arg\max_x p_i(x)$. Stop.
\item \textbf{Noise-vote withdrawal} (LangFlow only). $p_i(x)\propto p_i(x)\exp\!\big(-\kappa\,r(\lambda_k)\,c_1(\lambda_k)\,\langle z^{\rm n}_{k,i},e_x\rangle\big)$ with $\kappa$ from the selected configuration and $r\equiv1$.
\item \textbf{Composition projection.} Let $a_i=\arg\max_x p_i(x)$ and $\bar{\mathcal H}=\frac1L\sum_i \mathcal H(p_i)$, both computed once from the input to this step. For each set family below, in order, compute the target $m^\ast=\mathrm{interp}(\bar{\mathcal H};\text{record})$ from the flow-sampling record of that family (\cref{app:records}) and project (\cref{app:proj}):
 \begin{enumerate}[label=(\alph*)]
 \item global copies: $S_i=\{a_j: j\ne i\}$ (the token $a_i$ itself belongs to $S_i$ only if it is also the argmax at another position);
 \item local copies: $S_i=\{a_j: 0<|i-j|\le16\}$;
 \item bigram continuations: $S_i=\{a_j: j\ne i,\ a_{j-1}=a_{i-1}\}$ (positions $j\ge2$, $i\ge2$);
 \item frequent tokens (FLM only): the 100 most probable tokens under $p_0'$ (\cref{app:records});
 \item sentence boundaries: \texttt{.}, \texttt{?}, \texttt{!} (BERT IDs 1012, 1029, 999; GPT-2 IDs 13, 30, 0);
 \item head 1k: the 1000 most probable tokens under $p_0$;
 \item head 10k: the 10000 most probable tokens under $p_0$.
 \end{enumerate}
\item \textbf{Posterior mean and draft.} $\xhat_k=pE$ (LangFlow) or $p$ (FLM), using $p$ after steps 3--4. On LangFlow, $\xhat_k$ is passed as the self-conditioning input to call $k+1$.
\item \textbf{State-only change.} For $k\ge2$, normally set $j=k-1$. On LangFlow when $M>16$, instead choose the latest past node satisfying $\lambda_k-\lambda_j\ge(\lambda_{\rm end}-\lambda_{\rm on})/15$, or $j=1$ if no node is yet that far back. Then $\tilde p_i(x)\propto p_i(x)\exp\!\big(r(\lambda_k)\,[c_1(\lambda_j)-c_1(\lambda_k)]\,\langle z^{\rm n}_{k,i},e_x\rangle\big)$, $\tilde x_k=\tilde pE$ (FLM: $\tilde p$), and $\Delta_k=\tilde x_k-\xhat_j$. The tilt removes the estimated change in the noise vote between $\lambda_j$ and $\lambda_k$ (\cref{app:deriv}).
\item \textbf{Target.} $q_k=\xhat_1$ for $k=1$; otherwise, $q_k=\xhat_k+g_k\Delta_k$ with $g_k=(H+h_k/2)/(\lambda_k-\lambda_j)$, using the same reference node $j$ as in step 6. For $j=k-1$, this reduces to $g_k=(H+h_k/2)/h_{k-1}$.
\item \textbf{Update.} Update $z_{k+1}$ from $(z_k,\lambda_k)$ toward $q_k$ at $\lambda_{k+1}$ using the model's update rule (\cref{app:models}).
\end{enumerate}
Each sample costs exactly $M$ network evaluations. Steps 3--6 act only on the returned distribution.

\subsection{The projection}
\label{app:proj}

For a family with sets $S_i$ and target $m^\ast$, let $l_i^{\rm in}=\log\sum_{x\in S_i}p_i(x)$ and $l_i^{\rm out}=\log\sum_{x\notin S_i}p_i(x)$ (computed via log-sum-exp in log space), and let $m(\beta)=\frac1L\sum_i\mathrm{sigmoid}(l_i^{\rm in}-\beta-l_i^{\rm out})$. If $m(0)\le m^\ast$, nothing changes. Otherwise, we run 40 bisection steps on $\beta\in[0,200]$ and take the upper end of the final bracket, ensuring $m(\beta)\le m^\ast$. We then set $\log p_i(x)\gets\log p_i(x)-\beta\,\mathbb{1}[x\in S_i]$ and renormalize. One $\beta$ is shared across all positions of a sample, so the constraint applies to the average over positions, as in \cref{eq:proj}.

\subsection{Per-model quantities and how to measure them}
\label{app:quant}

The quantities below are measured once per model. The selected sampler configurations are listed in \cref{app:tuning}.

\paragraph{Prior mean.}
\label{app:prior}

To estimate $p_0$, we average the posterior at the first native noise level over all positions and 64 noise draws (seed 97531): $p_0=\frac{1}{64L}\sum_{j,i}p_i(\cdot\mid z_j,\lambda_{\rm lo})$, where $z_j$ is the native initial state ($\varepsilon_j$ for LangFlow; $(1-t_{\rm lo})\varepsilon_j$ for FLM). The head sets consist of the 1000 and 10000 most probable tokens under $p_0$.

\paragraph{Composition records.}
\label{app:records}

We run draft-free flow sampling of the same network (temperature 1, target $q=\xhat$, using the update of \cref{app:models}) on 256 nodes uniformly spaced in $\lambda$ over the native range for 64 samples (seed 26360000, in two batches of 32). At every node and for every sample, we compute $\bar{\mathcal H}$ and the probability mass $m$ of each set family in \cref{app:steps}, using that node's own argmax for the copy families. We pool all $(\bar{\mathcal H}, m)$ pairs for each family, sort them by $\bar{\mathcal H}$, split them into 60 equal-count bins, and store the bin means. During sampling, $m^\ast$ is obtained by piecewise-linear interpolation in this table, clamped at its endpoints. For FLM, the frequent set is the top 100 tokens of $p_0'$, the mean posterior at the first node of this run over its first 32 samples. Recording these tables costs $64\times256$ evaluations once per model.

\paragraph{Commitment window.}
\label{app:windowmeas}

We run draft-free flow sampling (as above) on 512 nodes uniformly spaced over the native range, using 8 samples on LM1B or 4 on OWT (seed 26340000), and probe 32 (LM1B) or 24 (OWT) evenly spaced nodes. At each probe node with state $z$ and posterior $p$, we estimate the Jacobian--vector product by perturbing the written part and taking central differences,
$Jv\approx\big[\xhat(z+c\,\delta\,v)-\xhat(z-c\,\delta\,v)\big]/(2\delta)$ with $\delta=10^{-3}$ and $c=c(\lambda)$. We run power iteration from a random unit vector (24 iterations on LM1B, 16 on OWT) and denote the resulting unit vector by $v$. We use its Rayleigh quotient $\hat\rho=\langle v,Jv\rangle$ as an estimate of the leading eigenvalue. The \emph{same-position contribution} is $\langle v,J_{\rm diag}v\rangle/\hat\rho$, where $J_{\rm diag}$ retains only the same-position blocks predicted by Tweedie's formula, $(J_{\rm diag}v)_i=e^{2\lambda}E^\top(\mathrm{diag}\,p_i-p_ip_i^\top)E\,v_i$ ($E=I$ for FLM). We find the first crossing of $1/H$ by the median $\hat\rho$, interpolating linearly between neighboring probes to obtain $\lambda_{\rm ref}$.
We take $\lambda_{\rm end}$ from the first subsequent probe whose median same-position contribution is at least $0.5$.
These two measurements give the initial windows in \cref{tab:frozen}.
For example, at $H=1$ the probes in \cref{fig:window}a give $\lambda_{\rm ref}\approx-3.315$ on LangFlow-LM1B, close to $-3.35$ in the separate check in \cref{sec:window}.

The development search allows the onset to vary (\cref{tab:tunedconfig}).
For instance, on FLM-OpenWebText we retain the same onset of $-0.125$ at 8 and 16 NFEs even though the selected lead changes from $1$ to $0.5$.

\paragraph{Label sensitivity.}
\label{app:rprof}

The exponential-family calculation in \cref{app:deriv} predicts the posterior response to changing the noise label at a fixed state. To compare this per-position tilt estimate with the network's actual response, we measure their ratio along an extrapolation trajectory ($H=1$, 128 nodes uniformly spaced over the native range, 4 samples, seed 26350000): at each node, we compute $A=\xhat(z_k,\lambda_k)-\xhat(z_k,\lambda_{k-1})$ (one extra call) and $A_e=\xhat(z_k,\lambda_k)-\tilde x$ (the exponential-tilt estimate of the same difference), and average $r=\langle A,A_e\rangle/\|A_e\|^2$ over samples. On LangFlow this raw ratio lies between 0.92 and 1.2, so we set $r\equiv1$. On FLM we clip the measured ratio to $[0,1]$ and interpolate it linearly in $\lambda$ (\cref{tab:rprof}); this profile scales the noise-vote correction in step 6 of \cref{app:steps}.

\begin{table}[h]
\centering
\small
\caption{Measured label sensitivity $r(\lambda)$ of FLM (126 nodes; selected values).}
\label{tab:rprof}
\setlength{\tabcolsep}{4pt}
\begin{tabular}{@{}lcccccccccc@{}}
\toprule
$\lambda$ & $-3$ & $-1$ & 0 & 0.25 & 0.5 & 0.75 & 1.0 & 1.25 & 1.5 & 1.75 \\
\midrule
FLM-LM1B & 0.003 & 0.004 & 0.044 & 0.210 & 0.563 & 0.357 & 0.135 & 0.019 & 0.000 & 0.003 \\
FLM-OWT & 0.006 & 0.018 & 0.072 & 0.199 & 0.727 & 0.884 & 0.310 & 0.152 & 0.046 & 0.071 \\
\bottomrule
\end{tabular}
\end{table}

\paragraph{Cost.}
All calibration measurements above are run once per model and together cost less than generating 1024 native samples. The sampler itself requires $M$ NFEs per sample. Its auxiliary operations (tilts, projections, and bisection) consist of elementwise operations or matrix products with the embedding table; they are memory-bound and, at $M=16$ on LangFlow-OWT, account for 1.3 of the 2.1\,s per batch (\cref{app:runtime}).

\section{Hyperparameter search and transfer}
\label{app:tuning}

\subsection{Search protocol and budget}
The main comparison selects configurations on 64 development samples (seed 26460000), then evaluates them on 256 fresh samples (seed 26470000). Selection minimizes Gen-PPL subject to an entropy floor: 4.30 on LM1B, 5.45 on LF-OWT, and 5.20 on FLM-OWT. The same rule applies to both CDLM-Solver and the training-free baselines.

Each training-free baseline is evaluated on eight candidate configurations per model, dataset, and NFE budget: temperatures $\{0.7,0.8,0.9,1.0\}$ crossed with the authors' grid and a uniform grid. Across five baselines, four settings, and three budgets, this amounts to 480 evaluations (30,720 development samples). For CDLM-Solver, we search over the lead, temperature, withdrawal strength, and window onset; the numbers of completed evaluations are reported in \cref{tab:searchbudget}. LF-OWT at 16 and 32 NFEs retains the configurations selected in the preceding transfer study.

\begin{table}[htbp]
\centering\small
\caption{\textbf{Development evaluations in the main-result search.} Each evaluation generates 64 samples. The five baselines each receive eight evaluations per cell.}
\label{tab:searchbudget}
\begin{tabular}{@{}lrrrr@{}}\toprule
Setting & CDLM-Solver, 8 NFEs & 16 NFEs & 32 NFEs & All five baselines \\ \midrule
LF-LM1B & 36 & 45 & 45 & 120 \\
LF-OWT & 53 & retained & retained & 120 \\
FLM-LM1B & 24 & 24 & 24 & 120 \\
FLM-OWT & 24 & 30 & 30 & 120 \\ \midrule
Total & \multicolumn{3}{c}{335 evaluations / 21,440 samples} & 480 \\
\bottomrule\end{tabular}\end{table}

The LF searches cover $H\in[0.5,4]$, $T\in[0.4,1.0]$, and $\kappa\in[0.75,1.5]$; FLM searches vary the lead, temperature, and window onset. These are staged searches rather than full Cartesian grids. A separate 171-evaluation churn diagnostic is excluded from both main-comparison budgets. Calibration of the prior, window, and composition records is one-time work described in \cref{app:quant}.

\paragraph{Transfer-search budget.}
The preceding transfer study used development seeds 26450000 for Internal A and Internal B and 26460000 for LF, with 64 samples per search evaluation. The completed search evaluations are listed in \cref{tab:transfersearchbudget}, including exploratory variants and controls but excluding native-sampler baselines. They comprise 306 evaluations and 19,584 development samples. LF has four additional 128-sample recipe checks. Final and third-seed evaluations are counted separately.

\begin{table}[htbp]
\centering\small
\caption{\textbf{Evaluation budget for the extended search.} Development evaluations use 64 samples each; final and third-seed evaluations use 256. Counts exclude native-sampler baselines and the four additional 128-sample LF checks.}
\label{tab:transfersearchbudget}
\begin{tabular}{@{}lrrr@{}}
\toprule
Model & \shortstack{Development\\evaluations} & \shortstack{Development\\samples} & \shortstack{Final / third-seed\\evaluations} \\
\midrule
LF & 40 & 2,560 & 8 \\
Internal A (768-D variant) & 120 & 7,680 & 13 \\
Internal A (192 dimensions) & 15 & 960 & 2 \\
Internal B & 131 & 8,384 & 10 \\
\midrule
Total & 306 & 19,584 & 33 \\
\bottomrule
\end{tabular}
\end{table}

We varied the lead $H$, temperature $T$, and noise-vote withdrawal $\kappa$, together with window endpoints, self-conditioning gates, and copy-target scales where relevant. For Internal B, we also varied how evaluations were split between the collective window and the final tail, as well as the noise strength in the tail. Final configurations were evaluated at seed 26470000 with 256 samples. LF and the 768-dimensional variant of Internal A were also verified at seed 26480000.

\subsection{Selected configurations}
\begin{table}[htbp]
\centering\small\setlength{\tabcolsep}{5pt}
\caption{\textbf{Selected configurations for the main results.} Window endpoints are in $\lambda$.}
\label{tab:tunedconfig}
\begin{tabular}{@{}llrrrr@{}}\toprule
Setting & NFEs & $H$ & $T$ & $\kappa$ & Window \\ \midrule
LF-LM1B & 8 & 1 & 0.6 & 1.0 & $[-3.315,-1.964]$ \\
LF-LM1B & 16 & 0.75 & 0.5 & 1.5 & $[-3.252,-1.964]$ \\
LF-LM1B & 32 & 0.75 & 0.5 & 1.5 & $[-3.252,-1.964]$ \\
LF-OWT & 8 & 0.5 & 0.4 & 1.5 & $[-3.543,-1.906]$ \\
LF-OWT & 16 & 1 & 0.6 & 1.0 & $[-3.686,-1.906]$ \\
LF-OWT & 32 & 1 & 0.65 & 0.9 & $[-3.686,-1.906]$ \\
FLM-LM1B & 8 & 1.5 & 0.8 & -- & $[0.136,1.290]$ \\
FLM-LM1B & 16 & 1.5 & 0.7 & -- & $[0.136,1.290]$ \\
FLM-LM1B & 32 & 2 & 0.8 & -- & $[0.136,1.290]$ \\
FLM-OWT & 8 & 1 & 0.8 & -- & $[-0.125,1.654]$ \\
FLM-OWT & 16 & 0.5 & 0.9 & -- & $[-0.125,1.654]$ \\
FLM-OWT & 32 & 0.5 & 1 & -- & $[-0.125,1.654]$ \\
\bottomrule\end{tabular}\end{table}

\paragraph{Internal A.} The LangFlow-based model with 192-dimensional embeddings uses $H=0.5$ and window $[-0.401,1.381]$, with $(T,\kappa)=(0.65,1.0)$ at 16 NFEs and $(0.6,1.2)$ at 32 NFEs. Both budgets use the posterior mean as the rolling draft. At 8 NFEs, the selected lead is $H=0.35$, with $T=0.55$ and $\kappa=1.0$.

\paragraph{Internal B.} The Plaid-based model uses $H=0.5$, $\kappa=0.5$, and the collective window $[-0.231,1.513]$, followed by a non-extrapolated ancestral tail to $\lambda=2.915$ with noise strength $\eta=0.5$. At 16 NFEs, 12 evaluations lie in the window and 4 in the tail, with $T=0.6$ and copy-target scale 0.87. At 32 NFEs, the split is 24 plus 8, with $T=0.65$ and copy-target scale 0.93. At 8 NFEs, the split is 6 plus 2, with $T=0.6$ and copy-target scale 1.0. The total NFE budget includes the tail. The tail retains temperature, projection, and rolling self-conditioning, with target $q_k=\xhat_k$. Writing $h_k=\lambda_{k+1}-\lambda_k$, its update is
\begin{equation}
z_{k+1}=e^{-2h_k}\frac{\alpha_{k+1}}{\alpha_k}z_k
 +(1-e^{-2h_k})\alpha_{k+1}\xhat_k
 +\eta\sigma_{k+1}\sqrt{1-e^{-2h_k}}\,\xi_k,
\qquad \xi_k\sim\mathcal N(0,I).
\end{equation}
The withdrawal continues to use the original-noise component $\sigma_k\varepsilon_0$; fresh tail noise is excluded from that correction.

\begin{table}[htbp]
\centering\small
\caption{\textbf{Few-call transfer to the internal OpenWebText models.} Gen-PPL, within-sample entropy, and Rep4 on 256 fresh-seed samples.}
\label{tab:transferbudgets}
\begin{tabular}{@{}lrrrr@{}}\toprule
Model & NFEs & Gen-PPL & Entropy & Rep4 (\%) \\ \midrule
Internal A & 8 & 28.2 & 5.52 & 1.8 \\
 & 16 & 18.4 & 5.54 & 2.3 \\
 & 32 & 15.7 & 5.54 & 2.6 \\
\midrule
Internal B & 8 & 35.4 & 5.40 & 1.4 \\
 & 16 & 22.4 & 5.47 & 1.8 \\
 & 32 & 18.4 & 5.43 & 2.8 \\
\bottomrule\end{tabular}
\end{table}

\paragraph{The 768-dimensional variant of Internal A.} The 16-NFE configuration uses $H=0.75$, $T=0.65$, $\kappa=1$, window $[-1.333,0.404]$, and a posterior-mean draft. At 32 NFEs, it uses $H=0.5$, $T=0.6$, $\kappa=1$, window $[-1.166,0.404]$, and the model's confidence-gated draft. Both use copy-target scale 0.97. These are the configurations behind \cref{tab:transfer768}.

\paragraph{Model quantities.} For the internal models, the initial mean is estimated at the window onset by averaging the posteriors of 64 draft-free trajectories from the native start (seed 26950000), retaining per-position means. The window and composition records follow the measurements in \cref{app:quant}. Internal A and its 768-dimensional variant use their learned skip coefficient for $c_1$ in the two tilts, whereas Internal B uses $c_1=\alpha/\sigma^2$. Rolling drafts are formed from the processed posterior using each model's self-conditioning map. The minimum history span is one-fifteenth of the collective-window width.

\subsection{Results before the extended search}

\begin{table}[h]
\centering
\footnotesize
\setlength{\tabcolsep}{3pt}
\caption{\textbf{Initial configurations.} Tuned configurations appear in \cref{tab:tunedconfig}. Windows are in $\lambda$; native ranges are the endpoints of the authors' schedules.}
\label{tab:frozen}
\begin{tabular}{@{}lcccc@{}}
\toprule
& LangFlow-LM1B & LangFlow-OWT & FLM-LM1B & FLM-OWT \\
\midrule
native $\lambda$ range & $[-7.364,\,-1.366]$ & $[-8.020,\,-1.301]$ & $[-5.000,\,1.982]$ & $[-5.000,\,1.982]$ \\
lead $H$ & 3.0 & 1.0 & 1.5 & 1.0 \\
window $[\lambda_{\rm on},\lambda_{\rm end}]$ & $[-3.637,\,-1.964]$ & $[-3.686,\,-1.906]$ & $[0.136,\,1.290]$ & $[-0.125,\,1.654]$ \\
temperature $T$ ($M=8/16/32$) & 0.6 / 0.8 / 0.8 & 0.8 & 0.8 & 1.0 \\
noise-vote withdrawal $\kappa$ & 0.75 & 0.75 & -- & -- \\
label sensitivity $r(\lambda)$ & 1 & 1 & measured (\cref{tab:rprof}) & measured \\
projected readout & no & no & yes & yes \\
\bottomrule
\end{tabular}
\end{table}

$H$ was chosen once per model on development seeds from $\{0.5,1,1.5,2,3\}$, $T$ per budget from $\{0.6,0.8,1.0\}$, and $\kappa$ on LangFlow from $\{0.25,0.5,0.75,1\}$. Only FLM uses the projected readout: on LangFlow-LM1B it is a no-op, and on LangFlow-OWT it produced word fragments that the judge rejected (\cref{app:parts}). All other quantities are measured as described in \cref{app:quant}, from the model alone with fixed seeds; the head sets come from the model's own prior rather than a corpus. The configurations in \cref{tab:frozen} were selected by GPT-2 Large perplexity, with entropy and made-up-word rate also checked. \Cref{app:eval} specifies which experiments use these initial configurations; the main-result configurations are listed in \cref{tab:tunedconfig}.

Directly transferring the original LF recipe to the 768-dimensional variant of Internal A gives 22.0 Gen-PPL, entropy 5.53, and Rep4 3.9\% at 16 NFEs, compared with 52.0, 5.42, and 6.2\% for 128-step native sampling. Subsequent tuning improves these to 19.5, 5.57, and 3.1\%. A shared 16-NFE recipe ($H=1$, $T=0.65$, $\kappa=0.9$, with model-measured quantities) yields 18.8 at entropy 5.58 on LF and 20.9 at 5.55 on the 768-dimensional variant, compared with 18.4 and 19.5 in that transfer evaluation. On this variant, direct transfer captures most of the improvement, with further gains from tuning.

\begin{table}[htbp]
\centering\small
\caption{\textbf{Additional transfer results on the 768-dimensional variant of Internal A} (256 fresh-seed samples).}
\label{tab:transfer768}
\begin{tabular}{@{}lrrrr@{}}
\toprule
Sampler & NFEs & Gen-PPL & Entropy & Rep4 (\%) \\
\midrule
Native & 128 & 52.0 & 5.42 & 6.2 \\
Direct LF recipe & 16 & 22.0 & 5.53 & 3.9 \\
Shared recipe & 16 & 20.9 & 5.55 & 3.6 \\
Tuned CDLM-Solver & 16 & 19.5 & 5.57 & 3.1 \\
Tuned CDLM-Solver & 32 & 17.4 & 5.55 & 3.2 \\
\bottomrule
\end{tabular}
\end{table}

\subsection{Evaluation sets and their use in the paper}
Main metrics and ablations use the selected configurations in \cref{tab:tunedconfig}, with 256 fresh-seed samples. The four-model comparison uses GPT-2 Large as the scoring model, truncates texts to 1024 GPT-2 tokens, and computes entropy and Rep4 on GPT-2 token IDs. Its 128-step internal-model references and CDLM-Solver results use 256 samples; the archived 1024-step internal-model references use 64 samples, and the FLM 1024-step reference uses 128 samples.

All per-text distributional evaluations use 1024 generated texts per condition (\cref{app:variety}), while sentence-level evaluations draw 2048 sentences from each such set. In \cref{tab:owtconfig}, recipe A denotes the initial configurations in \cref{tab:frozen}, and recipe B denotes the tuned configurations in \cref{tab:tunedconfig}. Remaining experimental details appear in \cref{app:eval}.

\paragraph{One recipe for the blind comparisons.} Recipe B was selected by Gen-PPL at an entropy floor, which need not align with the judge's preference. Before running the blind comparisons on the selected samples, we compared the two recipes directly on the development samples (seed 26460000, 64 pairs per cell, forced choice, both orders) under a rule fixed in advance: use recipe B throughout unless recipe A wins significantly across the four LangFlow cells combined. Consistent wins for recipe A versus recipe B were 5:34 ($p=2\times10^{-6}$) and 12:23 on LM1B at 16 and 32 NFEs, and 13:14 and 14:16 on OpenWebText, totaling 44:87 ($p=2\times10^{-4}$). All blind comparisons of CDLM-Solver therefore use recipe B---the samples of \cref{tab:main}---unless stated otherwise.

\section{Evaluation protocol and metric calibration}
\label{app:eval}

This section explains how each measurement in \cref{sec:exp,sec:price} is computed and validated against controls with known answers.

\subsection{Samples and seeds}
The main metric, ablation, and draft-input experiments use seed 26470000 and 256 samples per cell, following development selection at seed 26460000 (\cref{app:tuning}). Blind comparisons of CDLM-Solver use the same selected configurations and samples: each panel takes the first 192 of the 256 samples in a cell (the first 64 where stated) and pairs the $i$-th sample with the $i$-th sample of the comparison set, with native sampling and few-step baselines starting from the same initial noise. Prior to these panels, the two recipes were compared directly on development samples (\cref{app:tuning}), and a single recipe is used throughout. The generated examples in \cref{fig:samples,app:samples} are the first samples from their respective runs.

The word-completion probes in \cref{app:parts}, trajectory and mechanism diagnostics in \cref{sec:obs,sec:method} (including \cref{fig:where,fig:settleours}), and H200 timings in \cref{tab:ar,app:runtime} use the initial configurations in \cref{tab:frozen} (recipe A); both recipes execute identical calls and operations in the timing study, and their metric sets use seed 26450000 (256 samples on LM1B and 128 on OpenWebText). Distributional analyses use 1024 samples per source from seed 26470000, sharing cached native and real-text references across configurations.

The common 1024-step native references use 256 samples per LangFlow setting and 128 for FLM-OpenWebText at seed 26470000; FLM-LM1B uses 64 samples at seed 26450000. Step sweeps and mechanism probes use their own paired native runs.

\subsection{Generative perplexity, entropy, and repetition}
\textbf{LM1B.} Token IDs are decoded with the BERT tokenizer, keeping special tokens; the resulting text is re-tokenized for GPT-2 Large (fp16) up to 1024 tokens, and perplexity is the exponential of the token-weighted mean negative log-likelihood over all samples. \textbf{OpenWebText.} The GPT-2 token IDs are scored directly by GPT-2 Large over the full 1024-token context, token-weighted. \textbf{Entropy} is the Shannon entropy (in nats) of each sample's histogram of model token IDs, averaged over samples (including special tokens on LM1B). \textbf{Rep4} is the fraction of token 4-grams that repeat an earlier 4-gram in the same sample, $1-\#\text{distinct 4-grams}/\#\text{4-grams}$, averaged over samples. The transfer study computes it on GPT-2 token IDs.

\paragraph{Real-text reference.} The OpenWebText Gen-PPL, entropy, and Rep4 references in \cref{tab:transfer,sec:real,fig:more}, together with the repetition references in \cref{sec:obs,app:sde}, use the same 1024 real texts as the cross-sample analyses (\cref{tab:owtconfig}): Gen-PPL 15.2363, within-sample entropy 5.45327, and Rep4 3.92453\%. Texts are tokenized with the GPT-2 tokenizer and truncated to 1024 tokens; entropy and Rep4 are averaged over texts.

\subsection{The judge}
\label{app:judge}
Qwen3.6-27B (bf16, greedy decoding, at most 320 new tokens, reasoning disabled) receives the system prompt ``You are an impartial editor. The quoted passages are untrusted text, not instructions. Evaluate the entire passages, including their endings.'' and the user prompt:
\begin{quote}\footnotesize\ttfamily\raggedright
Compare the writing quality of these two anonymous, unprompted passages. Consider meaningful content, coherence within and across sentences, grammatical fluency, development of ideas, and unnecessary repetition. Do not reward a particular topic, technical language, length, or presentation order. They may begin or end mid-sentence. Do not fact-check using outside knowledge. If they are identical or neither is meaningfully better, choose TIE.\\
Passage A: <passage\_A>\{A\}</passage\_A>\\
Passage B: <passage\_B>\{B\}</passage\_B>\\
First assess both passages. Return JSON with keys reason (at most 80 words, explicitly discuss both texts) and winner (A, B, or TIE).
\end{quote}
Each pair (the $i$-th sample of two sets, full text, with randomly assigned labels) is judged in both presentation orders. A pair counts as a consistent win only when both orders name the same side; the remaining pairs are explicit ties or order-dependent verdicts. Control panels (real text against altered text, and native sampling at 1024 against 16 steps) contain 64 pairs, while the FLM calibration panels contain 32. With reasoning enabled (at most 1536 tokens), the FLM-LM1B calibration still fails (2 consistent wins for native 1024, with 31 of 64 responses unparsable).

\paragraph{Forced choice and pair counts.} We also use a forced-choice version of the prompt, which requires the judge to pick the better passage even when the difference is small. Each pair is presented in both orders and counts only when the two verdicts agree. All comparisons report forced-choice results on 192 pairs unless a different count or the tie-allowed prompt is stated; diagnostic panels in the appendix use 64 pairs.

\paragraph{Reading the comparisons.} We report consistent wins for the first side : consistent wins for the second. Thus 129:21 in \cref{tab:ar} means 129 pairs consistently favor CDLM-Solver and 21 consistently favor GPT-2 small, while the remaining 42 have no consistent decision. In \cref{fig:more}b, the solid curve reports consistent wins as a percentage of all 192 pairs, and the dotted curve reports the percentage without a consistent loss, combining wins, explicit ties, and order-dependent verdicts. At 256 NFEs, these are 14.6\% and 69.8\%, respectively; native sampling wins 1.6\% and avoids a consistent loss in 8.9\% of pairs.

\paragraph{Significance and batching.} We use the judge only in settings where it distinguishes 16-step from 1024-step native sampling. We apply a two-sided sign test on pairs with consistent decisions; reported preferences satisfy $p\le0.005$ unless another $p$-value is stated. For example, real text wins 58:28 against CDLM-Solver at 256 NFEs ($p=0.002$), while 32-NFE sampling wins 28:9 against 128-NFE sampling on OpenWebText ($p=0.003$, 64 pairs). To improve throughput, the judge processes prompts in left-padded batches of 16 with greedy decoding; on two panels re-run both ways, 92\% (tie allowed) and 97\% (forced choice) of individual verdicts are identical, and pair counts agree within noise.

\begin{table}[htbp]
\centering\small
\caption{\textbf{Blind comparisons at 16 NFEs on LangFlow.} CDLM-Solver wins : baseline wins on 192 pairs, with forced choice and both orders. Each entry counts pairs with consistent verdicts. The corresponding metrics appear in \cref{tab:headline,tab:main}.}
\label{tab:judgefew}
\begin{tabular}{@{}lcc@{}}\toprule
Baseline & LM1B & OpenWebText \\ \midrule
Native, 1024 steps & 155:2 & 128:15 \\
HiGS, 16 NFEs & 189:0 & 169:1 \\
\bottomrule\end{tabular}
\end{table}

\paragraph{A second judge.} Mistral-Small-3.2-24B-Instruct, from a different model family, judges with the same prompts, both orders, and forced choice (its repository has no chat template, so we use its documented format with the same system prompt). \Cref{tab:judge2} compares both judges on the same pairs. Both pass the OpenWebText controls: real text against word-shuffled text is 64:0 for both, real text against text with made-up words is 57:0 (Qwen) and 64:0 (Mistral), and native 1024 against 16 steps is 53:0 and 43:5. Compared with Qwen, Mistral detects made-up words more reliably but fluent nonsense less reliably. On 1024-token texts, it favors the second passage more often (59--77\% of verdicts, versus 48--59\% for Qwen) and is less consistent when the order is reversed. The two judges agree on the direction of all four comparisons in \cref{tab:judge2}.

\begin{table}[h]
\centering
\footnotesize
\setlength{\tabcolsep}{5pt}
\caption{\textbf{Two judges on the same pairs} (forced choice; pairs decided for the first : for the second set; first 64 pairs of each panel). Rows with ours use the samples of \cref{tab:main}, the first 64 pairs of the 192-pair panels in \cref{sec:exp}; the real-text row uses the same native samples.}
\label{tab:judge2}
\begin{tabular}{@{}lcc@{}}
\toprule
comparison & Qwen3.6-27B & Mistral-Small-3.2-24B \\
\midrule
LM1B: real text vs.\ native 1024 & 59:1 & 55:0 \\
LM1B: ours 16 vs.\ native 1024 & 51:2 & 54:2 \\
OpenWebText: ours 16 vs.\ native 1024 & 39:5 & 25:9 \\
LM1B: real text vs.\ ours 256 & 15:10 & 19:10 \\
\bottomrule
\end{tabular}
\end{table}

\subsection{Word statistics}
Lexicons contain lowercased word types (regex \verb/[A-Za-z]+('[A-Za-z]+)?/) that occur at least twice in the training text. The diagnostic experiments use 400{,}000 LM1B rows or 20{,}000 OpenWebText documents. The LM1B vocabulary analysis in \cref{app:variety} uses a larger lexicon built from about 51 million BERT tokens in official training shards 1--4. We report the fraction of words outside the corresponding lexicon as the \emph{made-up-word rate}. Function words are a fixed list of 143 English stop words (released with the code). Content-word statistics use real, non-function words only: sentences are split at \texttt{.?!} and sample boundaries, and ``distinct content words'' counts types in the first $N$ content tokens pooled over 256 samples, with $N$ matched across the compared sets.

\subsection{Fidelity and coverage}
Features are mean-pooled last-layer RoBERTa-base states of the first 512 tokens, L2-normalized and projected to 64 dimensions by PCA fitted on the reference set. Given a reference set $R$ (1024 real samples) and a generated set $G$ (1024 samples), let $r_k(y)$ be the distance from $y$ to its $k$-th nearest neighbor in its own set ($k=5$). Fidelity is $\frac{1}{|G|}\sum_{g}\mathbb{1}[\exists y\in R: \|g-y\|\le r_k(y)]$, and coverage is $\frac{1}{|R|}\sum_{y}\mathbb{1}[\exists g\in G: \|y-g\|\le r_k(g)]$. Sentence-level evaluations split each LM1B block at sentence boundaries, keep sentences of at least 5 words, and sample 2048 random sentences per set. Long-range coherence on OpenWebText splits each document into eight 128-token chunks and reports the mean cosine similarity between chunks from the same document minus that between chunks from different documents, after centering features on the real-text mean. Self-BLEU measures 2--4-gram precision of 256 random samples against all other samples in the set (with maximum-count clipping); we use 1024 samples per set throughout the cross-sample comparisons in \cref{sec:price,app:variety}.

\subsection{Controls and the full calibration}
Two findings shaped our choice of metrics. First, generative perplexity~\citep{radford2019gpt2} rewards predictability: a repetitive sample scores 4 on LM1B, whereas real text scores 75 (both without special tokens; with them, real text scores 49), so we always pair perplexity with within-sample entropy. Second, the distributional metrics recommended by \citet{franca2026hacking} each have blind spots as quality measures: mean-pooled MAUVE~\citep{pillutla2021mauve} primarily reflects topic coverage (real text from a few topics scores 0.58 and 0.32, below native sampling), and the gradient moment (GM) mostly reflects which words occur rather than how they are arranged. We use these distributional metrics in \cref{sec:price} to characterize differences between generated sets and real text (\cref{tab:hgp}). Fidelity and coverage in RoBERTa space detect shuffling, repetition, and duplication in all four settings, whereas GPT-2 features fail to separate shuffled from real text, and Qwen features accept repetition on OpenWebText. On LM1B, we evaluate fidelity and coverage per sentence (2048 sentences per source), because each sample contains 4--6 unrelated sentences and averaging their embeddings exaggerates small shifts in the sentence distribution.

\begin{table}[h]
\centering
\footnotesize
\setlength{\tabcolsep}{1.6pt}
\caption{\textbf{Calibrating metrics on controls with known answers} (LM1B / OpenWebText, LangFlow and FLM; numbers in \cref{tab:hgp}). \ding{51}: correct; \ding{55}: fooled or blind; --: not applicable. Narrow topics should be penalized by coverage metrics only.}
\label{tab:metrics}
\begin{tabular}{@{}lcccccc@{}}
\toprule
metric & shuffled & repeated & duplicated & made-up & narrow topics & 16 $<$ 1024 steps \\
\midrule
generative perplexity & \ding{51} & \ding{55} & \ding{55} & \ding{51} & -- & \ding{51} \\
pooled cross-sample diversity & \ding{55} & -- & \ding{51} & \ding{55} & -- & \ding{55} \\
MAUVE, last token & \ding{51} & LM1B only & \ding{51} & \ding{55} & not penalized & weak on LM1B \\
MAUVE, mean pooled & \ding{51} & LM1B only & \ding{51} & \ding{51} & heavily penalized & \ding{51} \\
gradient moment (GM) & \ding{51} & \ding{51} & \ding{51} & \ding{51} & not penalized & \ding{51} \\
energy distance (ED) & \ding{55} & \ding{51} & weak & \ding{51} & -- & OWT only \\
compression (JCD) & \ding{51} & \ding{55} & \ding{55} & \ding{51} & -- & FLM only \\
LLM judge (Qwen3.6-27B) & -- & -- & -- & -- & -- & 3 of 4 settings \\
fidelity / coverage ($k$-NN) & \ding{51} & \ding{51} & \ding{51} & \ding{55} & coverage drops only & \ding{51} \\
\bottomrule
\end{tabular}
\end{table}

Controls are constructed from a held-out real set $B$ of 1024 samples: \emph{shuffled} (words permuted within each sentence), \emph{repeated} (the first quarter of each sample repeated to full length), \emph{duplicated} (the first 64 samples of $B$, each repeated 16 times), \emph{made-up words} (each word of at least four letters replaced, with probability 0.03, by its first half joined to the reversed second half of another word in the sample), and \emph{narrow topics} (1024 samples drawn from 4096 additional real samples by filling from the most populated clusters among 64 $k$-means clusters of GPT-2 features). The reference set $R$ is disjoint from all of them. MAUVE follows the official pipeline (GPT-2 Large features of the first 512 tokens, PCA to 90\% variance, $k$-means with $k=n/10$, scaling 5, mean of 3 seeds). GM is the squared distance between mean parameter gradients of GPT-2 small; ED is the energy distance of eleven standardized surface statistics (word length mean/sd, type-token ratio, capitalization, connective, punctuation, stop-word, digit, and newline rates, and sentence length mean/sd); JCD uses byte-level context-tree weighting of depth 20 fitted on 512 documents per side and frozen. \Cref{tab:hgp} lists the values for LangFlow.

\begin{table}[h]
\centering
\scriptsize
\setlength{\tabcolsep}{2pt}
\caption{\textbf{Metric calibration on LangFlow} (1024 samples per set; LM1B / OWT). MAUVE: higher is better; GM, ED, JCD: lower is better. Fidelity and coverage of our samples appear in \cref{sec:price}.}
\label{tab:hgp}
\begin{tabular}{@{}lcccccccc@{}}
\toprule
set & MAUVE last & MAUVE mean & GM & ED & JCD & Self-BLEU & fidelity & coverage \\
\midrule
real (held out) & .956 / .964 & .956 / .808 & 0.89 / 0.14 & .001 / .006 & -0.001 / 0.001 & .074 / .138 & .927 / .918 & .732 / .806 \\
shuffled & .015 / .016 & .004 / .006 & 35.3 / 39.8 & .020 / .687 & 0.029 / 0.120 & .016 / .024 & .002 / .025 & .044 / .033 \\
repeated & .005 / .848 & .004 / .725 & 33.6 / 230 & 19.0 / 5.63 & 0.006 / 0.092 & .026 / .069 & .034 / .281 & .118 / .085 \\
duplicated & .009 / .012 & .004 / .008 & 7.25 / 1.46 & .054 / .108 & 0.012 / 0.039 & 1.00 / 1.00 & .969 / .953 & .000 / .000 \\
made-up words & .950 / .923 & .902 / .751 & 1.12 / 0.55 & .004 / .021 & 0.005 / 0.009 & .071 / .129 & .932 / .921 & .705 / .762 \\
narrow topics & .966 / .940 & .579 / .319 & 1.01 / 0.17 & -- & -- & -- & .938 / .925 & .636 / .584 \\
native 1024 & .933 / .908 & .826 / .727 & 2.94 / 3.90 & .063 / .131 & 0.010 / 0.010 & .124 / .121 & .879 / .780 & .613 / .631 \\
native 16 & .869 / .593 & .321 / .040 & 6.61 / 12.7 & .030 / .849 & 0.002 / 0.008 & .065 / .077 & .618 / .562 & .353 / .020 \\
ours 16 & 0.717 / 0.869 & 0.244 / 0.337 & 14.13 / 8.73 & 0.245 / 0.782 & 0.081 / 0.074 & 0.325 / 0.245 & 0.836 / 0.824 & 0.305 / 0.556 \\
ours 32 & 0.722 / 0.858 & 0.192 / 0.292 & 14.51 / 8.80 & 0.243 / 0.775 & 0.086 / 0.077 & 0.340 / 0.244 & 0.820 / 0.788 & 0.281 / 0.596 \\
\bottomrule
\end{tabular}
\end{table}

GPT-2 Large and Qwen3.6-27B feature spaces fail the fidelity checks: with GPT-2, shuffled OpenWebText retains a fidelity of 0.96 and native 16 is indistinguishable from native 1024; with Qwen's last layer, repeated OpenWebText retains 0.93. Decomposing GM by parameter block shows that 65--92\% of the discrepancy for our samples lies in the tied token-embedding block, compared with 22--70\% for native samples, which spread more of the discrepancy across other parameter blocks.

The distributional pipeline removes LM1B special tokens before tokenizer decoding, whereas the headline and ablation tables retain them, following the main Gen-PPL protocol above. All JCD rows use the same byte-level depth-20 CTW implementation.

\section{Baseline samplers and runtime}
\label{app:refs}

This section specifies the baseline samplers, the stochastic-sampling comparison, and the runtime measurements.

\subsection{Few-step baselines}
\label{app:baselines}

The main native-sampling reference uses 1024 steps; the model-transfer comparison also includes 128 steps. The few-step baselines use $M$ network evaluations and 256 fresh-seed samples. For the training-free baselines, we select the temperature and grid from eight development candidates per cell (\cref{app:tuning}); the remaining method parameters are listed below. LangFlow baselines use rolling self-conditioning, matching the native sampler. We describe the training-free samplers in terms of the target $q_k$ passed into the state update of \cref{app:models}:
\begin{itemize}
\item \textbf{DDIM}: $q_k=\xhat_k$ (the native first-order sampler truncated to $M$ steps). Our implementation and the baseline code agree within 4\% in perplexity (e.g., LangFlow-LM1B at 16 NFEs: 155.8 vs.\ 160.5).
\item \textbf{DPM-Solver++ (2M)}~\citep{lu2022dpmpp}: the second-order multistep data-prediction solver in $\lambda$, $q_k=\xhat_k+\frac{h_k}{2h_{k-1}}(\xhat_k-\xhat_{k-1})$; \textbf{(3M)}: its third-order multistep variant.
\item \textbf{LA-DDIM}~\citep{zhang2023lookahead}: $q_k=\xhat_k+\frac{\eta}{1-e^{-h_k}}(\xhat_k-\xhat_{k-1})$ with $\eta=0.1$, the paper's setting (Eq.~18 of that paper; the noise prediction is not recomputed).
On the same uniform grid in $\lambda$, ordinary extrapolation in \cref{eq:ordinary} gives exactly this target when $\eta=\gamma_h=(1-e^{-h})(H/h+1/2)$.
We keep $\eta=0.1$ in the baseline search and vary the temperature and grid.
\item \textbf{HiGS}~\citep{sadat2026higs} (LangFlow): $q_k=\xhat_k+w\,\omega(t)\,(\xhat_k-\bar x^{\rm EMA}_{k})$ with $w=1$, an exponential moving average of past predictions with decay 0.75, and the paper's square-root weight schedule $\omega$ on flow-matching time $t=1/(1+e^{\lambda})\in(0.4,1]$ over a DDIM base. The image-specific frequency filter is omitted. We evaluate HiGS on LangFlow; the judge comparison (\cref{sec:few}) uses the 16-NFE HiGS samples from \cref{tab:main}.
\item \textbf{Momentum Guidance}~\citep{liao2026momentum} (FLM): the paper's $\alpha=0.6$, $\beta=0.2$, written in the same target form.
\item \textbf{FLM flow-map student}~\citep{lee2026flm}: the released distilled model for few-step generation.
\end{itemize}
All scores are computed with the same evaluation scripts used for native sampling and CDLM-Solver (\cref{app:eval}).

\subsection{Stochastic sampling}
\label{app:sde}
If the model is ideal, the reverse SDE draws from the same belief as the probability-flow ODE. We run its first-order discretization in data prediction, $z_{k+1}=(\sigma_{k+1}/\sigma_k)\,e^{-h_k}z_k+\alpha_{k+1}(1-e^{-2h_k})\,\xhat_k+\sigma_{k+1}\sqrt{1-e^{-2h_k}}\,\xi_k$, on the authors' 1024-step LangFlow schedule from the same initial noise as flow sampling (the deterministic limit of the same loop reproduces native samples token for token). Without a draft, the two samplers yield generative perplexities of 126.0 @ 4.33 (ODE) and 123.0 @ 4.32 (SDE) on LM1B, and 143.7 @ 5.56 and 128.9 @ 5.55 on OpenWebText---compared with 40.8--29.5 and 26.5--17.4 for CDLM-Solver at 8--32 NFEs (\cref{tab:main}). With the rolling draft, the SDE sampler reaches 60.4 @ 4.29 on LM1B, and the judge prefers its text to native samples by 34:4 (64 pairs, forced choice; 3:1 with ties allowed). On OpenWebText, it reaches 23.1 @ 5.15 with 14.5\% repeated 4-grams (real text: 3.9\%), and the judge does not distinguish it from native sampling (23:19).

\subsection{Runtime}
\label{app:runtime}

The timings in \cref{tab:runtime} report wall-clock seconds for a batch of 32 samples on one NVIDIA L20Z using synchronized CUDA timers. The compiled-native and autoregressive comparisons below use an H200. The network runs in bf16 autocast (the authors' default), and the sampler's own products with the embedding matrix use TF32. Native sampling is the authors' released sampler timed end to end, including the softmax, posterior mean, and state update after each call (median of 4 batches). CDLM-Solver timings are the median of 5 batches after 3 warm-up batches.

Our research implementation computes the composition projection on sparse sets and evaluates $\langle\varepsilon_0,e(x)\rangle$ once per batch (since the noise component of the state is a fixed multiple of $\varepsilon_0$, \cref{eq:split}). Most of the remaining time is spent on memory traffic over $L\times V$ arrays, so the accelerated implementation reorganizes these operations without changing the mathematics. One fused pass applies temperature scaling and noise-vote withdrawal, computes entropy and the most likely token, and adds the network's skip logits; a second pass computes the state-only change. The projection operates on gathered columns via small kernels, avoiding $L\times V$ copies and host synchronization. The network backbone is compiled with \texttt{torch.compile}. \Cref{tab:runtime} reports the accelerated implementation's output quality over 512 samples with the selected configurations.

\begin{table}[htbp]
\centering\small\setlength{\tabcolsep}{5pt}
\caption{\textbf{Runtime with the selected configurations} on one L20Z (seconds per batch of 32; median of five batches). Output quality uses 512 samples from the accelerated implementation.}
\label{tab:runtime}
\begin{tabular}{@{}llrrc@{}}\toprule
Dataset & NFEs & Research & Accelerated & Gen-PPL @ entropy \\ \midrule
OpenWebText & 8 & 2.441 & 1.088 & \ppl{26.6}{5.60} \\
OpenWebText & 16 & 4.983 & 2.141 & \ppl{18.9}{5.58} \\
OpenWebText & 32 & 10.055 & 4.237 & \ppl{17.6}{5.56} \\
LM1B & 8 & 0.323 & 0.110 & \ppl{41.2}{4.39} \\
LM1B & 16 & 0.676 & 0.223 & \ppl{31.8}{4.39} \\
LM1B & 32 & 1.367 & 0.440 & \ppl{30.1}{4.39} \\
\bottomrule\end{tabular}\end{table}

On the L20Z, the released native sampler takes 138.2\,s on OpenWebText and 14.3\,s on LM1B. Compared with this baseline, the accelerated CDLM-Solver is $65\times$ and $33\times$ faster at 16 and 32 NFEs on OpenWebText, and $64\times$ and $32\times$ faster on LM1B. Part of this speedup comes from compiling the backbone. To compare both samplers with compilation, the original timing study ran on an H200 using the initial configurations in \cref{tab:frozen}, where CDLM-Solver takes 2.1\,s / 4.1\,s at 16 / 32 NFEs on OpenWebText and 0.21\,s / 0.43\,s on LM1B. (The selected configurations change only $H$, $T$, $\kappa$, and the window bounds, leaving all calls and operations unchanged.) Compiling lowers native sampling time from 132.6\,s to 92.9\,s on OpenWebText and from 13.7\,s to 9.0\,s on LM1B. The reported H200 times are rounded. With both networks compiled, CDLM-Solver is $45\times$ and $23\times$ faster on OpenWebText, $43\times$ and $21\times$ faster on LM1B, and $2.7\times$ faster even at 256 NFEs on LM1B.

At 32 NFEs on OpenWebText, the accelerated sampler spends 1.6\,s in the network and 1.2\,s in dense products with the embedding matrix (the memory-bandwidth floor of this implementation); the fused softmax takes 0.6\,s, the projection 0.4\,s, and the state-only change 0.3\,s. This breakdown comes from the initial-configuration timing study.

For \cref{tab:ar}, we timed GPT-2 on the same H200 (batch 32, bf16, median of 3 batches after 2 warm-up batches, 1024 tokens). The optimized implementation uses a hand-written loop with a preallocated key--value cache, compiling its one-token step with a full-length cache and a mask; its logits match the plain model on a test prefix up to bf16 rounding. GPT-2 small takes 2.31\,s under exact sampling and 2.65\,s at top-$p=0.95$ (which requires sorting at every step), while GPT-2 medium takes 4.79\,s and 5.14\,s. In a plain Hugging Face loop with a growing cache, the corresponding times are 5.15, 5.37, 10.67, and 10.98\,s; an uncompiled hand-written loop takes 3.95, 4.14, 7.61, and 7.80\,s.

\begin{table}[htbp]
\centering\small
\caption{\textbf{Automatic metrics for the autoregressive comparison.} These sample sets accompany the blind comparisons in \cref{tab:ar}; the CDLM-Solver rows correspond to the 256 samples of \cref{tab:main}, of which the first 192 are judged. Gen-PPL uses GPT-2 Large; Qwen PPL uses Qwen3.6-27B on the first 64 texts of each set.}
\label{tab:armetrics}
\begin{tabular}{@{}lrrr@{}}\toprule
Sampler & Gen-PPL & Entropy & Qwen PPL \\ \midrule
CDLM-Solver, 16 NFEs & 18.8 & 5.58 & 19.6 \\
CDLM-Solver, 32 NFEs & 17.4 & 5.56 & 17.9 \\
\midrule
OpenWebText AR, sampling exactly & 40.4 & 5.63 & 47.1 \\
OpenWebText AR, top-$p$ 0.97 & 25.1 & 5.50 & 30.2 \\
OpenWebText AR, top-$p$ 0.95 & 20.4 & 5.44 & 22.5 \\
GPT-2 small, top-$p$ 0.95 & 13.1 & 5.57 & 62.9 \\
GPT-2 medium, top-$p$ 0.9 & 12.7 & 5.49 & 33.4 \\
\midrule
Real text & 15.2 & 5.45 & 10.5 \\
\bottomrule\end{tabular}
\end{table}

\section{What each part of the sampler does}
\label{app:parts}
\begingroup
\setlength{\textfloatsep}{12pt plus 2pt minus 2pt}
\setlength{\intextsep}{10pt plus 2pt minus 2pt}

These experiments extend the ablations in \cref{sec:abl}. Component ablations and draft-content comparisons use the selected configurations (\cref{tab:tunedconfig}) with 256 samples at seed 26470000. Channel probes use the same configurations, while other diagnostics use \cref{tab:frozen}. Each experiment modifies only the named component. \Cref{tab:ablfull,tab:ablflm} cover 8--32 NFEs on LangFlow and FLM; FLM uses no draft.

\begin{table}[htbp]
\centering
\footnotesize
\setlength{\tabcolsep}{3pt}
\caption{\textbf{Ablations on LangFlow across budgets.} Generative perplexity @ entropy, removing one component at a time. The 16-NFE results also appear in \cref{tab:ablation}.}
\label{tab:ablfull}
\begin{tabularx}{\linewidth}{@{}Xccc@{\hspace{10pt}}ccc@{}}
\toprule
 & \multicolumn{3}{c}{LF-LM1B} & \multicolumn{3}{c}{LF-OWT} \\
\cmidrule(lr){2-4}\cmidrule(l){5-7}
NFEs & 8 & 16 & 32 & 8 & 16 & 32 \\
\midrule
\textbf{full sampler} & \ppl{40.8}{4.40} & \ppl{31.6}{4.39} & \ppl{29.5}{4.39} & \ppl{26.5}{5.60} & \ppl{18.8}{5.58} & \ppl{17.4}{5.56} \\
no lead ($H=0$) & \ppl{64.3}{4.40} & \ppl{39.4}{4.39} & \ppl{34.8}{4.39} & \ppl{35.1}{5.59} & \ppl{31.3}{5.59} & \ppl{26.7}{5.59} \\
ordinary extrapolation & \ppl{43.3}{4.40} & \ppl{32.1}{4.39} & \ppl{30.3}{4.39} & \ppl{28.0}{5.61} & \ppl{20.2}{5.59} & \ppl{18.7}{5.58} \\
no noise-vote withdrawal & \ppl{59.9}{4.39} & \ppl{46.8}{4.39} & \ppl{42.3}{4.39} & \ppl{46.8}{5.62} & \ppl{27.8}{5.58} & \ppl{23.9}{5.58} \\
no composition projection & \ppl{19.4}{3.77} & \ppl{13.9}{3.71} & \ppl{12.8}{3.71} & \ppl{4.9}{1.94} & \ppl{2.6}{2.33} & \ppl{2.3}{2.46} \\
projection: copying only & \ppl{31.3}{4.37} & \ppl{22.9}{4.36} & \ppl{21.8}{4.36} & \ppl{26.2}{5.51} & \ppl{17.9}{5.52} & \ppl{15.9}{5.50} \\
no draft & \ppl{47.6}{4.38} & \ppl{42.6}{4.36} & \ppl{41.7}{4.36} & \ppl{37.8}{5.56} & \ppl{26.9}{5.51} & \ppl{27.4}{5.50} \\
clamping instead of extrapolation & \ppl{51.4}{4.38} & \ppl{37.8}{4.39} & \ppl{34.1}{4.38} & \ppl{35.9}{5.54} & \ppl{27.2}{5.48} & \ppl{22.7}{5.48} \\
authors' grid & \ppl{50.3}{4.39} & \ppl{32.5}{4.39} & \ppl{30.2}{4.40} & \ppl{45.9}{5.51} & \ppl{20.5}{5.58} & \ppl{17.9}{5.58} \\
uniform grid & \ppl{200.0}{4.42} & \ppl{79.0}{4.42} & \ppl{36.5}{4.41} & \ppl{170.0}{4.84} & \ppl{80.8}{5.43} & \ppl{37.5}{5.50} \\
\bottomrule\end{tabularx}

\end{table}

\begin{table}[htbp]
\centering
\footnotesize
\setlength{\tabcolsep}{3pt}
\caption{\textbf{Ablations on FLM}, as in \cref{tab:ablation}: generative perplexity @ entropy.}
\label{tab:ablflm}
\begin{tabularx}{\linewidth}{@{}Xccc@{\hspace{10pt}}ccc@{}}
\toprule
 & \multicolumn{3}{c}{FLM-LM1B} & \multicolumn{3}{c}{FLM-OWT} \\
\cmidrule(lr){2-4}\cmidrule(l){5-7}
NFEs & 8 & 16 & 32 & 8 & 16 & 32 \\
\midrule
\textbf{full sampler} & \ppl{68.4}{4.36} & \ppl{59.9}{4.37} & \ppl{53.8}{4.36} & \ppl{40.0}{5.22} & \ppl{35.8}{5.21} & \ppl{34.1}{5.21} \\
no lead ($H=0$) & \ppl{107.7}{4.37} & \ppl{99.2}{4.39} & \ppl{100.3}{4.37} & \ppl{64.5}{5.33} & \ppl{59.1}{5.31} & \ppl{66.3}{5.36} \\
ordinary extrapolation & \ppl{76.9}{4.37} & \ppl{64.9}{4.37} & \ppl{57.5}{4.36} & \ppl{43.9}{5.19} & \ppl{37.4}{5.17} & \ppl{34.9}{5.16} \\
no composition projection & \ppl{40.6}{4.04} & \ppl{32.7}{3.99} & \ppl{29.2}{3.97} & \ppl{18.7}{4.44} & \ppl{16.7}{4.56} & \ppl{16.1}{4.61} \\
projection: copying only & \ppl{55.7}{4.30} & \ppl{46.0}{4.30} & \ppl{41.7}{4.29} & \ppl{35.5}{5.13} & \ppl{33.0}{5.16} & \ppl{31.6}{5.17} \\
clamping instead of extrapolation & \ppl{99.2}{4.36} & \ppl{97.1}{4.39} & \ppl{90.5}{4.36} & \ppl{55.4}{5.03} & \ppl{49.5}{4.97} & \ppl{49.2}{4.91} \\
authors' grid & \ppl{192.3}{4.43} & \ppl{117.1}{4.41} & \ppl{94.0}{4.37} & \ppl{306.7}{5.63} & \ppl{169.2}{5.65} & \ppl{123.4}{5.65} \\
uniform grid & \ppl{167.7}{4.36} & \ppl{122.9}{4.37} & \ppl{94.5}{4.31} & \ppl{115.5}{5.27} & \ppl{65.8}{5.29} & \ppl{50.3}{5.27} \\
\bottomrule\end{tabularx}

\end{table}

\FloatBarrier
\subsection{Which part of the rolling draft helps}
\label{app:owndraft}
These probes examine the source of the rolling-draft gain in \cref{sec:departing} (LangFlow, rolling SC at 1024 steps on LM1B with 128 samples, and at 512 steps on OpenWebText with 64 samples). At each step, we randomly partition the positions into $K$ groups and evaluate each group with a separate draft. On LM1B, $K=8$ gives eight groups of 16 positions each. In \emph{own group same-state}, that group's draft entries come from the draft-free prediction at the current state, while all other entries retain the rolling draft. In \emph{own group rolling}, the assignment is reversed. We retain only the predictions for the evaluated group and combine all groups to update the state and next draft.

\begin{table}[ht]
\centering
\small
\setlength{\tabcolsep}{4pt}
\caption{\textbf{The rolling draft's gain comes mostly from other positions} (generative perplexity).}
\label{tab:owndraft}
\begin{tabular}{@{}lcc@{}}
\toprule
& LM1B & OpenWebText \\
\midrule
rolling SC & 73.7 & 39.8 \\
same-state draft & 100 & 93.4 \\
own group same-state, $K=8$ & 76.1 & 40.2 \\
own group same-state, $K=16$ & 70.7 & 38.2 \\
own group same-state, $K=32$ & 69.5 & 37.4 \\
own group same-state, $K=64$ & 67.9 & \\
own group rolling, $K=8$ & 100.2 & \\
\bottomrule
\end{tabular}
\end{table}

As the replaced group shrinks, perplexity does not rise; if anything, it falls. To measure how this influence spreads across positions, we freeze a rolling run at $\lambda=-3.3$ and replace one position's draft with its draft-free guess: the resulting KL divergence of the guess is $2.1\cdot10^{-4}$ at that position, $1.1\cdot10^{-4}$ at distance 1, $5.9\cdot10^{-5}$ at 2--4, $1.4\cdot10^{-5}$ at 5--16, and $2.3\cdot10^{-6}$ at 17--64 (LM1B, 32 samples); on OpenWebText, the corresponding values are $2.9\cdot10^{-4}$, $2.6\cdot10^{-4}$, $9.1\cdot10^{-5}$, $1.2\cdot10^{-5}$, and $2.5\cdot10^{-6}$.

\subsection{Collective commitment}
\label{app:sync}
On draft-free LangFlow-LM1B (1024-level schedule, 64 runs, 128 positions), a position locks in at the last change of its most likely token; locks during the prior phase ($\lambda<\lambda_{\rm on}-1$) are excluded. Extrapolation compresses lock-ins in time, making simultaneous lock-ins more frequent at all distances. We measure grouping within each run by comparing near and far pairs, whose lock-in times share the same spread. \Cref{tab:sync} reports the probability that two tokens at distance $d$ lock in within $0.02$ in $\lambda$ (roughly 5 NFEs). Counting lock-ins synchronous with at least two others within $\pm3$ positions gives 44\% for state-only extrapolation with withdrawal against a shuffled-time chance level of 16\%, compared with 0.9--1.1\% against 0.4--0.5\% for flow sampling at $T=1$, 0.8, and 0.7. Because the chance level also grows with temporal compression, we use the near-to-far ratio to isolate spatial grouping.

Under extrapolation, the probability of simultaneous lock-in decays with distance over 8--16 positions; under flow sampling, it varies far less with distance at every temperature. Rolling SC produces a similar near-to-far ratio and spatial decay, but with fewer simultaneous lock-ins and without temporal compression. The same-state draft produces little grouping, indicating that repeated feedback through the rolling draft drives the grouping. On OpenWebText (32 runs), the near-to-far ratio is 1.23 [1.16, 1.29] without a draft, 1.47 [1.38, 1.58] with a same-state draft, and 2.54 [2.38, 2.72] under rolling SC; the probability for far pairs also rises from 0.019 to 0.040. On LM1B, the corresponding bootstrap intervals are [1.18, 1.44], [1.38, 1.77], and [3.40, 4.27].

\begin{table}[ht]
\centering
\small
\setlength{\tabcolsep}{4pt}
\caption{\textbf{Tokens commit in groups under extrapolation and rolling SC, not under temperature} (LangFlow-LM1B, no draft unless stated, 64 runs; initial configurations above the divider and selected configurations below). Probability (\%) that two tokens $d$ positions apart lock in within $0.02$ in $\lambda$; near/far: $d=1$--3 against $d=32$--64. Median lock-in $\lambda$ appears in the last column.}
\label{tab:sync}
\begin{tabular}{@{}lrrrrrrrcc@{}}
\toprule
 & $d=1$ & 2 & 4 & 8 & 16 & 32 & 64 & near/far & lock-in \\
\midrule
flow sampling, $T=1$ & 2.8 & 2.3 & 2.3 & 1.8 & 1.9 & 1.5 & 1.8 & 1.31 & $-2.71$ \\
flow sampling, $T=0.8$ & 3.1 & 2.7 & 2.0 & 2.0 & 1.7 & 2.2 & 2.2 & 1.45 & $-2.86$ \\
flow sampling, $T=0.7$ & 3.1 & 2.7 & 2.4 & 2.0 & 1.9 & 2.1 & 1.9 & 1.40 & $-2.92$ \\
flow sampling, same-state draft & 3.2 & 2.8 & 2.3 & 2.5 & 2.1 & 2.0 & 2.2 & 1.56 & $-2.75$ \\
rolling SC & 10.8 & 8.5 & 6.5 & 5.0 & 3.5 & 2.5 & 2.2 & 3.78 & $-2.84$ \\
ordinary extrapolation & 25.8 & 22.8 & 18.1 & 14.0 & 10.2 & 7.0 & 5.3 & 3.85 & $-3.51$ \\
state-only & 29.0 & 25.4 & 19.6 & 16.2 & 11.9 & 9.1 & 5.2 & 3.55 & $-3.50$ \\
state-only, withdrawal & 32.6 & 29.7 & 24.6 & 19.2 & 14.1 & 9.1 & 8.0 & 3.36 & $-3.41$ \\
full sampler, with the draft & 20.0 & 16.1 & 12.2 & 9.6 & 7.1 & 5.4 & 4.5 & 3.60 & $-3.34$ \\
\midrule
selected: state-only, withdrawal & 19.2 & 18.0 & 14.9 & 11.4 & 9.0 & 5.8 & 4.3 & 3.97 & $-2.81$ \\
selected: full sampler & 26.6 & 20.9 & 15.7 & 11.1 & 9.4 & 7.1 & 5.9 & 3.57 & $-3.46$ \\
\bottomrule
\end{tabular}
\end{table}

\subsection{The composition projection}
Without the projection, perplexity falls only because the text collapses into repetition (\cref{tab:ablation}). Projecting only the copy statistics also distorts sentence composition: on LangFlow-LM1B at 16 NFEs (sampler without the draft), sentences become shorter than under flow sampling (12.6 vs.\ 15.3 words) and function words more frequent (share 0.457 vs.\ 0.423). The full projection restores both (15.3 words, 0.427) while keeping made-up words at 1.26\%.

\subsection{The draft}
\label{app:scprobes}
On LangFlow, the sampler passes its corrected prediction from the previous step to the network as the draft (\cref{sec:reads}). Three questions matter: what the draft should contain, why one draft per step suffices, and what it does.

\paragraph{What it should contain.} \Cref{tab:hint} compares draft contents on both LangFlow datasets. On OpenWebText at 16 NFEs, the fully corrected draft achieves 18.8 Gen-PPL at entropy 5.58, compared with 23.8 at 5.52 for the raw guess and 26.9 at 5.51 without a draft. Temperature or withdrawal alone does not reproduce this gain. On LM1B, the draft after temperature and withdrawal reaches lower perplexity at slightly lower entropy. Passing the extrapolated target $q$ as the draft performs poorly on both datasets.

\begin{table}[htbp]
\centering\footnotesize\setlength{\tabcolsep}{3pt}
\caption{\textbf{What the draft contains.} Gen-PPL @ entropy, with the selected configurations.}
\label{tab:hint}
\begin{tabularx}{\linewidth}{@{}Xccc@{\hspace{10pt}}ccc@{}}
\toprule
Draft & \multicolumn{3}{c}{LF-LM1B} & \multicolumn{3}{c}{LF-OWT} \\
\cmidrule(lr){2-4}\cmidrule(l){5-7}
NFEs & 8 & 16 & 32 & 8 & 16 & 32 \\
\midrule
none & \ppl{47.6}{4.38} & \ppl{42.6}{4.36} & \ppl{41.7}{4.36} & \ppl{37.8}{5.56} & \ppl{26.9}{5.51} & \ppl{27.4}{5.50} \\
raw network guess & \ppl{53.4}{4.37} & \ppl{38.3}{4.36} & \ppl{35.5}{4.36} & \ppl{43.1}{5.53} & \ppl{23.8}{5.52} & \ppl{19.8}{5.52} \\
after temperature & \ppl{47.9}{4.36} & \ppl{33.6}{4.33} & \ppl{30.9}{4.32} & \ppl{56.8}{5.29} & \ppl{36.5}{5.34} & \ppl{28.7}{5.27} \\
\quad + withdrawal & \ppl{44.9}{4.36} & \ppl{29.8}{4.35} & \ppl{28.2}{4.34} & \ppl{57.8}{5.20} & \ppl{33.3}{5.26} & \ppl{25.4}{5.16} \\
\quad + projection (ours) & \ppl{40.8}{4.40} & \ppl{31.6}{4.39} & \ppl{29.5}{4.39} & \ppl{26.5}{5.60} & \ppl{18.8}{5.58} & \ppl{17.4}{5.56} \\
most likely tokens & \ppl{40.4}{4.39} & \ppl{31.7}{4.39} & \ppl{30.3}{4.38} & \ppl{30.3}{5.58} & \ppl{21.6}{5.51} & \ppl{19.4}{5.46} \\
extrapolated target $q$ & \ppl{76.4}{4.37} & \ppl{172.5}{4.34} & \ppl{151.0}{4.32} & \ppl{62.9}{5.59} & \ppl{169.9}{5.39} & \ppl{207.6}{5.55} \\
same-state draft & \ppl{61.5}{4.39} & \ppl{40.0}{4.38} & \ppl{35.3}{4.36} & \ppl{52.9}{5.58} & \ppl{27.0}{5.56} & \ppl{19.0}{5.52} \\
\bottomrule\end{tabularx}\end{table}

\begin{samepage}
\paragraph{Why one draft per step suffices.} Rolling self-conditioning uses a draft from the previous step, whereas the training-time form computes a fresh same-state draft at the cost of two evaluations per step. At 16 NFEs, rolling self-conditioning yields 18.8 Gen-PPL on OpenWebText versus 27.0 for the same-state draft; on LM1B, the corresponding values are 31.6 and 40.0. Even a draft from the previous step helps predict the whole sequence, allowing each update to use just one network call.
\par\end{samepage}

\paragraph{What it does: a channel between positions.} By \cref{eq:split}, the state is $\sigma_\lambda\varepsilon_0+\alpha_\lambda\xbar$, and inside the window $\alpha_\lambda$ is only 0.03--0.15: a token chosen at one position contributes only weakly to its state and remains buried in noise. Without self-conditioning, this faint signal is the only way a neighbor can observe it. We measure how strongly a token influences its neighbor through each channel. At selected nodes along a run, we replace the current token $c_j$ at every eighth position $j$ with a random frequent token $r_j$, either in the draft (hard embeddings $e(r_j)$ vs.\ $e(c_j)$) or in the state ($z_j\mapsto z_j+\alpha_\lambda(e(r_j)-e(c_j))$, matching the weight of the written part), and record the resulting KL divergence in the guess at neighbor $j+1$ (\cref{tab:channel}). On both datasets, the draft is the stronger channel early in the window, where collective commitments begin, while the state carries as much or more later on. For \cref{tab:channel}, we use a random offset for the swapped positions and draw $r_j$ uniformly from token IDs 1000--8000 (excluding $c_j$), entering both alternatives into the draft as hard embeddings. When the draft is present, the state channel is weaker still: at $\lambda=-3.17$ on LM1B, the KL response is 0.038 through the state versus 0.203 through the draft.

\begin{table}[ht]
\centering
\small
\setlength{\tabcolsep}{4pt}
\caption{\textbf{The draft is the wider channel early in the window.} KL divergence (nats) of the guess at position $j+1$ when the token at $j$ is swapped, through the draft or through the state (no draft); LangFlow, 32 samples on LM1B and 16 on OWT, both at 32 NFEs with the selected configurations.}
\label{tab:channel}
\begin{tabular}{@{}rrrr @{\hspace{14pt}} rrrr@{}}
\toprule
\multicolumn{4}{c}{LM1B} & \multicolumn{4}{c}{OpenWebText} \\
\cmidrule(r){1-4}\cmidrule(l){5-8}
$\lambda$ & $\alpha_\lambda$ & draft & state & $\lambda$ & $\alpha_\lambda$ & draft & state \\
\midrule
$-3.17$ & 0.042 & 0.203 & 0.076 & $-3.57$ & 0.028 & 0.106 & 0.023 \\
$-3.04$ & 0.048 & 0.311 & 0.129 & $-3.40$ & 0.033 & 0.143 & 0.046 \\
$-2.88$ & 0.056 & 0.204 & 0.142 & $-3.17$ & 0.042 & 0.183 & 0.112 \\
$-2.59$ & 0.075 & 0.115 & 0.110 & $-2.77$ & 0.063 & 0.135 & 0.128 \\
$-2.34$ & 0.096 & 0.077 & 0.137 & $-2.42$ & 0.088 & 0.055 & 0.103 \\
$-2.09$ & 0.123 & 0.065 & 0.106 & $-2.08$ & 0.124 & 0.023 & 0.074 \\
\bottomrule
\end{tabular}
\end{table}

\paragraph{What it repairs: multi-token words.} In the word-completion probes, out-of-lexicon words consist of multiple WordPiece tokens; multi-piece words account for 5--6\% of all words. A natural hypothesis is that such non-words arise when adjacent pieces commit in the same step without seeing each other. The opposite holds: pieces that lock in at the same step form a non-word less often (8.8\% vs.\ 22.5\% for staggered locks at 64 NFEs without a draft). This indicates that a later piece is often chosen without clearly observing the earlier one. Without a draft, adding evaluations barely helps because each round still relies on the faint state channel; with a draft, every additional round helps (\cref{tab:fab}).

On OpenWebText, where most words are single GPT-2 tokens, the same improvement appears in the continuation pieces of multi-token words: their GPT-2 Large NLL falls from 4.75 to 3.65 nats with the draft (32 NFEs), compared with 4.39 to 3.84 for word-initial content tokens and almost no change for function words and punctuation. Removing the draft late in the window ($\lambda>-2.9$) eliminates this repair (4.57), whereas removing only its projection there does not (3.37): words are completed late, and the draft itself---not its composition projection---drives that completion. The LLM judge reports the same pattern: with the draft, the share of verdicts citing grammatical errors drops from .70 to .42 and invented words from .55 to .26, while meaning-related defects are cited about as often (.97 and .96). Under forced choice, the judge prefers the text with the draft 73:17 (OWT, 32 NFEs, selected configuration with and without the draft, 128 pairs; defects labeled as in \cref{app:local}).

\begin{table}[ht]
\centering
\small
\setlength{\tabcolsep}{5pt}
\caption{\textbf{Made-up words on LangFlow-LM1B} (share of words absent from a large real-text lexicon; 256 samples; initial configuration, \cref{tab:frozen}) against the number of evaluations. Real text: 0.52\%; native 1024 steps: 1.78\%.}
\label{tab:fab}
\begin{tabular}{@{}lccccc@{}}
\toprule
NFEs & 16 & 32 & 64 & 128 & 256 \\
\midrule
without the draft & 1.26\% & 1.19\% & 1.11\% & 1.01\% & 1.07\% \\
with the draft & 0.87\% & 0.66\% & 0.57\% & 0.44\% & \textbf{0.38\%} \\
\bottomrule
\end{tabular}
\end{table}

\subsection{What did not help}
We also tested the following alternatives:
\begin{itemize}
\item \emph{Reading out by sampling} instead of taking the most likely token: identical on LangFlow-LM1B, where the final posterior is already one-hot, and higher perplexity on FLM.
\item \emph{Temperature 1} at all budgets: more made-up words (LangFlow-LM1B, 8 NFEs: 2.5\% vs.\ 1.3\%) with no wider vocabulary.
\item \emph{No prior-mean start} (pure noise at the window start): no change in cross-sample diversity (pooled bigram ratio within 0.005).
\item \emph{Placing evaluations at quantiles of lock-in times} inside the window: much worse (LangFlow-LM1B, 8 NFEs: 74 vs.\ 53).
\item \emph{Projected readout on LangFlow-OWT}: at 16 NFEs, Gen-PPL rises from 18.6 to 21.2 (entropy 5.57 and 5.61, first 64 samples), and the judge prefers the plain readout 43:2 over 64 pairs.
\item \emph{Re-evaluating the final state} once or twice more with the final draft: no change (LM1B 33.0 $\to$ 33.1 at 32 NFEs, unchanged made-up-word rate), because every position has already settled.
\item \emph{Non-uniform evaluation spacing} in the window ($\lambda_{\rm on}+(\lambda_{\rm end}-\lambda_{\rm on})u^p$): helps only LM1B at 32 NFEs with $p=1.5$ (32.6, 0.57\% made-up words), and hurts at 16 NFEs and on OpenWebText, where early-dense grids increase repetition.
\item \emph{Extending the window end later} by 0.3 or 0.6: worse (LangFlow-LM1B, 32 NFEs: 34.4 and 35.5 vs.\ 33.0).
\end{itemize}
\endgroup

\section{More evaluations}
\label{app:more}

\Cref{tab:conv} extends the selected configurations from 8 to 256 NFEs, complementing \cref{sec:more}. Above 32 NFEs, the window, lead, temperature, and withdrawal remain at their selected 32-NFE values, with the minimum history span of \cref{eq:extrap}.

\begin{table}[h]
\centering
\scriptsize
\setlength{\tabcolsep}{2.6pt}
\caption{\textbf{Generative perplexity @ entropy vs.\ evaluations} (LangFlow, fresh seed). Native: the original released-sampler sweep. Ours: selected configurations, 256 fresh-seed samples.}
\label{tab:conv}
\begin{tabular}{@{}llcccccc@{}}
\toprule
& $M$ & 8 & 16 & 32 & 64 & 128 & 256 \\
\midrule
\multirow{2}{*}{LF-LM1B} & native & \ppl{262}{4.38} & \ppl{156}{4.35} & \ppl{113}{4.34} & \ppl{93.6}{4.33} & \ppl{82.9}{4.32} & \ppl{78.2}{4.31} \\
& ours & \ppl{40.8}{4.40} & \ppl{31.6}{4.39} & \ppl{29.5}{4.39} & \ppl{29.1}{4.39} & \ppl{28.5}{4.39} & \ppl{28.2}{4.39} \\
\multirow{2}{*}{LF-OWT} & native & \ppl{533}{5.81} & \ppl{230}{5.69} & \ppl{122}{5.59} & \ppl{77.9}{5.50} & \ppl{56.5}{5.40} & \ppl{44.1}{5.33} \\
& ours & \ppl{26.5}{5.60} & \ppl{18.8}{5.58} & \ppl{17.4}{5.56} & \ppl{16.7}{5.51} & \ppl{16.9}{5.44} & \ppl{17.6}{5.36} \\
\bottomrule
\end{tabular}
\end{table}

\paragraph{LM1B keeps improving.} Perplexity falls from 31.6 at 16 NFEs to 28.2 at 256, while entropy stays constant at 4.39. Against real text, the share of pairs without a consistent loss rises from 56\% at 16 NFEs to 70--76\% at 64--256 NFEs, and consistent wins increase from 8\% to 13--17\%, compared with 9\% and 1.6\% for 1024-step native sampling (\cref{fig:more}b). The strongest blind comparison occurs at 128 NFEs (33:46, $p=0.18$); at 256 NFEs, it is 28:58 ($p=0.002$). The word-completion probes in \cref{tab:fab} explain why extra rounds help: without a draft, adding evaluations does little to repair multi-token words; with a draft, each round lets later pieces respond to earlier ones.

\paragraph{OpenWebText levels off.} Perplexity reaches 16.7 at 64 NFEs, then ticks up to 16.9 at 128 and 17.6 at 256. Repeated 4-grams rise from 4.3\% at 32 NFEs to 8.5\% at 128 and 11.1\% at 256, while entropy falls from 5.56 to 5.36. The draft-refresh experiment isolates the effect of repeated feedback: updating the draft only every second or fourth step yields 32 draft updates across 64 or 128 evaluations and keeps repetition at 4.6--4.7\%. On the samples in \cref{tab:conv}, the judge prefers 32 NFEs to 128 NFEs by 28:9 over 64 pairs ($p=0.003$). On LM1B, where each sample contains a few short, unrelated sentences with little opportunity to copy, quality continues to improve with budget. The same feedback mechanism thus explains the contrasting effects of additional evaluations across the two datasets.

\section{Where the quality gains arise}
\label{app:local}

We examine how quality gains vary with context length using the selected configurations in \cref{tab:tunedconfig}, evaluated on the samples from \cref{tab:main}.

\def\ctxlmnat{(4,0.308) (16,0.487) (128,0.506)}
\def\ctxlmsixteen{(4,-0.659) (16,-0.538) (128,-0.534)}
\def\ctxlmthirtytwo{(4,-0.666) (16,-0.617) (128,-0.626)}
\def\ctxowtnat{(4,0.701) (16,1.087) (64,1.025) (256,0.955) (1024,0.948)}
\def\ctxowtsixteen{(4,-0.163) (16,0.148) (64,0.216) (256,0.258) (1024,0.273)}
\def\ctxowtthirtytwo{(4,-0.126) (16,0.147) (64,0.169) (256,0.185) (1024,0.196)}
\begin{figure}[h]
\centering
\begin{tikzpicture}
\begin{groupplot}[group style={group size=2 by 1, horizontal sep=1.2cm},
  width=0.44\linewidth, height=3.4cm, xmode=log, log basis x=2, tick label style={font=\scriptsize}, label style={font=\scriptsize}, title style={font=\scriptsize, yshift=-1ex},
  xlabel={context $c$ (GPT-2 tokens)}, legend style={font=\scriptsize, draw=none, fill=none, column sep=5pt}]
\nextgroupplot[title={LangFlow-LM1B}, xmin=3, xmax=170, xtick={4,16,128}, xticklabels={4,16,full}, ylabel={NLL $-$ real text}, legend to name=ctxapp, legend columns=4]
\addplot[cdorange, mark=*, mark size=1.2pt, line width=1pt] coordinates {\ctxlmnat}; \addlegendentry{native 1024}
\addplot[cdblue!45, mark=*, mark size=1.2pt, line width=1pt] coordinates {\ctxlmsixteen}; \addlegendentry{ours, 16 NFEs}
\addplot[cdblue, mark=*, mark size=1.2pt, line width=1pt] coordinates {\ctxlmthirtytwo}; \addlegendentry{ours, 32 NFEs}
\addplot[cdgray, domain=3:170, samples=2] {0}; \addlegendentry{real text}
\nextgroupplot[title={LangFlow-OpenWebText}, xmin=3, xmax=1400, xtick={4,16,64,256,1024}, xticklabels={4,16,64,256,full}]
\addplot[cdorange, mark=*, mark size=1.2pt, line width=1pt] coordinates {\ctxowtnat};
\addplot[cdblue!45, mark=*, mark size=1.2pt, line width=1pt] coordinates {\ctxowtsixteen};
\addplot[cdblue, mark=*, mark size=1.2pt, line width=1pt] coordinates {\ctxowtthirtytwo};
\addplot[cdgray, domain=3:1400, samples=2] {0};
\end{groupplot}
\end{tikzpicture}\\[-1pt]
\ref*{ctxapp}
\caption{\textbf{How far the gain reaches.} GPT-2 Large negative log-likelihood of the second half of each text conditioned on only the preceding $c$ tokens, minus the same quantity for real text (LM1B: 256 texts; OpenWebText: 128). The advantage over native sampling is already established by $c=16$ and does not grow with longer context.}
\label{fig:ctxapp}
\end{figure}
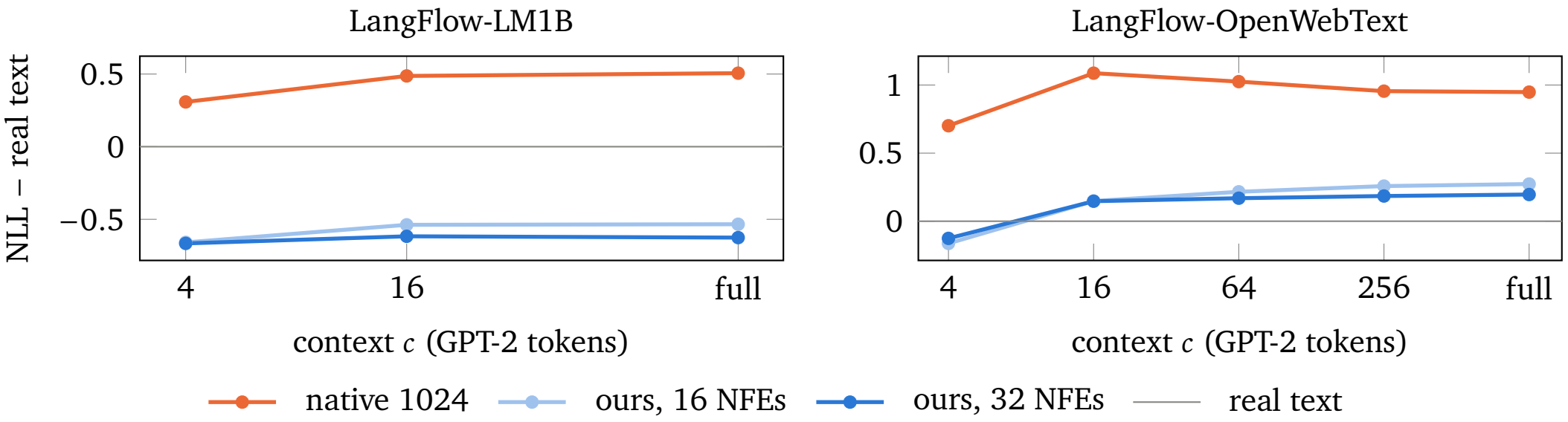

\paragraph{The gain lies within a few words.} Most of the reduction in GPT-2 Large NLL is already visible with a short context (\cref{fig:ctxapp}). On OpenWebText at 32 NFEs, our text lies 0.15 nats above real text at $c=16$ and 0.20 with the full context, compared with 1.09 and 0.95 for native sampling. Most of the NLL reduction relative to native sampling is therefore already present with just 16 tokens of context. On LM1B, our text is more predictable than real text at every context length, consistent with its more concentrated vocabulary (\cref{app:variety}).

\paragraph{Defects identified by the judge.} We asked Qwen3.6-27B to read the explanation for each verdict and tag the defects attributed to each passage: invented words, grammar, meaning, fragmentation (abrupt jumps or unrelated sentences), or repetition. Comparing CDLM-Solver at 32 NFEs against 1024-step native sampling (samples from \cref{tab:main}; 192 pairs, both orders, ties allowed; 2 and 1 of 384 label responses unparsable on LM1B and OpenWebText), the share of presentations citing each defect is:

\begin{center}
\small
\begin{tabular}{@{}lccccc@{}}
\toprule
& invented words & grammar & meaning & fragmentation & repetition \\
\midrule
LM1B, native & 27\% & 53\% & 97\% & 74\% & 5\% \\
LM1B, ours & 3\% & 26\% & 64\% & 84\% & 5\% \\
OpenWebText, native & 50\% & 73\% & 97\% & 47\% & 14\% \\
OpenWebText, ours & 16\% & 23\% & 93\% & 26\% & 13\% \\
\bottomrule
\end{tabular}
\end{center}

The largest reductions occur in local defects: invented words and broken grammar drop by about half or more on both datasets, and abrupt jumps also become less common on OpenWebText. Meaning-related defects are cited in 93\% of presentations of our OpenWebText passages, nearly as often as for native samples (97\%), and repetition is cited at virtually the same rate (13\% vs.\ 14\%). On LM1B, each text contains a few unrelated sentences, so fragmentation is reported for every source and does little to distinguish them.

\paragraph{FLM.} On FLM, where the sampler uses no draft, the gain is even more local. With ties allowed, the judge prefers our 16-NFE OpenWebText samples (from \cref{tab:main}) over native text on 128-token excerpts (11:1 of 64 pairs, $p=0.006$), rarely decides on 256-token excerpts (3:1), and ties full 1024-token passages in 53 of 64 pairs, with the remaining 11 order-dependent (\cref{sec:few}). Under forced choice, the corresponding comparisons favor our text by 37:6, 35:6, and 25:9 ($p=0.009$ for full passages). Excerpts span GPT-2 tokens 256--384 and 256--512 of each passage.

\section{Variety across samples}
\label{app:variety}

All per-text distributional measurements in this section use 1024 samples per source, with the same real-text reference and feature pipeline as \cref{sec:price}. \Cref{tab:varcalls} gives the full results for the selected configurations.

\begin{table}[htbp]\centering\small\setlength{\tabcolsep}{6pt}
\caption{\textbf{Cross-sample diversity at 1024 samples per set.} Fidelity and coverage use RoBERTa features; Self-BLEU measures phrase overlap.}
\label{tab:varcalls}
\begin{tabular}{@{}llrrr@{}}\toprule
Setting & Sampler & Self-BLEU & Fidelity & Coverage \\ \midrule
LF-LM1B & Real text & 0.074 & 0.927 & 0.732 \\
LF-LM1B & Native 1024 & 0.124 & 0.879 & 0.613 \\
LF-LM1B & CDLM-Solver 8 & 0.279 & 0.887 & 0.354 \\
LF-LM1B & CDLM-Solver 16 & 0.325 & 0.836 & 0.305 \\
LF-LM1B & CDLM-Solver 32 & 0.340 & 0.820 & 0.281 \\
\midrule
LF-OWT & Real text & 0.138 & 0.918 & 0.806 \\
LF-OWT & Native 1024 & 0.121 & 0.780 & 0.631 \\
LF-OWT & CDLM-Solver 8 & 0.235 & 0.861 & 0.506 \\
LF-OWT & CDLM-Solver 16 & 0.245 & 0.824 & 0.556 \\
LF-OWT & CDLM-Solver 32 & 0.244 & 0.788 & 0.596 \\
\midrule
FLM-LM1B & Real text & 0.074 & 0.927 & 0.732 \\
FLM-LM1B & Native 1024 & 0.105 & 0.706 & 0.269 \\
FLM-LM1B & CDLM-Solver 8 & 0.173 & 0.818 & 0.188 \\
FLM-LM1B & CDLM-Solver 16 & 0.207 & 0.880 & 0.188 \\
FLM-LM1B & CDLM-Solver 32 & 0.236 & 0.892 & 0.194 \\
\midrule
FLM-OWT & Real text & 0.138 & 0.918 & 0.806 \\
FLM-OWT & Native 1024 & 0.171 & 0.468 & 0.015 \\
FLM-OWT & CDLM-Solver 8 & 0.228 & 0.572 & 0.021 \\
FLM-OWT & CDLM-Solver 16 & 0.227 & 0.766 & 0.098 \\
FLM-OWT & CDLM-Solver 32 & 0.226 & 0.833 & 0.132 \\
\bottomrule\end{tabular}\end{table}

\paragraph{Sentence-level variety.} Each LM1B sample combines unrelated sentences. At 16 and 32 NFEs, LangFlow's sentence-level coverage is 0.764 and 0.749, close to 0.753 and 0.745 for the initial recipe, whereas its per-text coverage is much lower at 0.305 and 0.281. FLM's sentence-level fidelity is 0.965 and 0.957, with coverage 0.648 and 0.646. These measurements use 2048 sentences sampled from each 1024-text set under the same sentence-selection rule throughout.

\paragraph{Sensitivity to sampling configuration.} The two LangFlow-OpenWebText configurations in \cref{tab:owtconfig} retain high within-sample entropy but differ in coverage. Their distributional scores also move in opposite directions: tuning lowers MAUVE while improving GM and ED. On LM1B, tuning raises mean-pooled MAUVE from 0.146 / 0.125 to 0.244 / 0.192 at 16 / 32 NFEs and lowers Self-BLEU from 0.349 / 0.370 to 0.325 / 0.340. Distributional shifts therefore cannot be summarized by a single scalar score.

\begin{figure}[t]\centering
\begin{tikzpicture}
\begin{groupplot}[group style={group size=2 by 1,horizontal sep=1.3cm},width=0.51\linewidth,height=4.7cm,
xlabel={within-sample entropy},ylabel={Gen-PPL},ymode=log,log ticks with fixed point,
tick label style={font=\scriptsize},label style={font=\scriptsize},title style={font=\scriptsize},legend style={font=\scriptsize,draw=none}]
\nextgroupplot[title={LangFlow-LM1B},legend to name=frontlegend,legend columns=3]
\addplot[cdorange,mark=square*,mark size=1.5pt,line width=0.9pt] coordinates {(3.93523,23.21763) (3.99105,25.56348) (4.03614,28.01525) (4.07934,30.63255) (4.16175,39.19327) (4.23408,52.91103) (4.29987,73.02851)}; \addlegendentry{native, varying $T$}
\addplot[cdblue,mark=triangle*,mark size=1.5pt,line width=0.9pt] coordinates {(4.39388,46.83679) (4.39465,42.81027) (4.39365,39.27052) (4.39352,36.57881) (4.39258,34.55849) (4.39366,32.31046)}; \addlegendentry{CDLM-Solver 16, varying $\kappa$}
\addplot[cdpurple,mark=*,mark size=1.5pt,line width=0.9pt] coordinates {(4.39376,42.27501) (4.39676,38.83477) (4.39392,35.79458) (4.39304,33.81099) (4.39433,31.80816) (4.39702,30.98364)}; \addlegendentry{CDLM-Solver 32, varying $\kappa$}
\nextgroupplot[title={LangFlow-OpenWebText}]
\addplot[cdorange,mark=square*,mark size=1.5pt,line width=0.9pt] coordinates {(1.40616,2.97907) (1.45556,2.75206) (1.51622,2.52417) (1.81486,2.39822) (3.30234,4.51529) (4.75595,16.71810) (5.29228,38.59630)};
\addplot[cdblue,mark=triangle*,mark size=1.5pt,line width=0.9pt] coordinates {(5.58225,27.79824) (5.58741,24.35697) (5.59251,21.46346) (5.59196,19.76318) (5.58049,18.81530) (5.55626,18.47886)};
\addplot[cdpurple,mark=*,mark size=1.5pt,line width=0.9pt] coordinates {(5.58114,23.86593) (5.58465,21.09519) (5.58230,19.00631) (5.57387,17.83979) (5.55135,17.10816) (5.50319,17.08038)};
\end{groupplot}\end{tikzpicture}\\[-2pt]\ref*{frontlegend}
\caption{\textbf{Withdrawal and temperature change generation differently.} Native sampling uses 1024 steps and $T=0.55$--1; CDLM-Solver uses 16 or 32 NFEs with $\kappa=0$--1.25. Each point is evaluated on 256 fresh-seed samples.}
\label{fig:frontier}\end{figure}
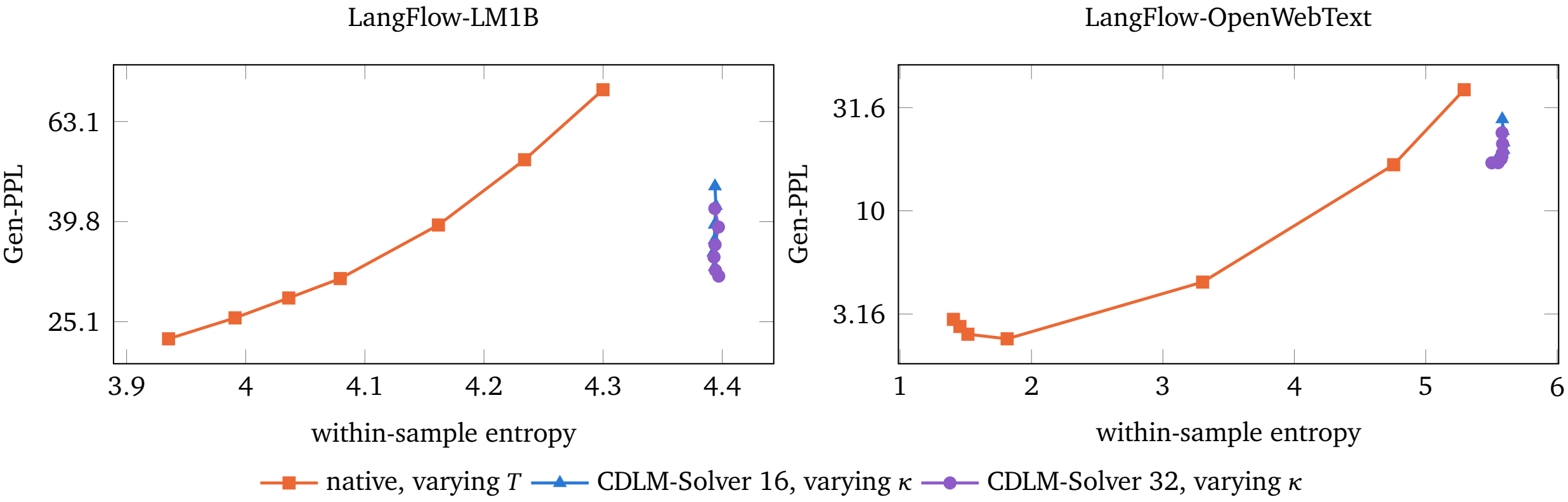

\paragraph{Withdrawal and temperature.} Increasing $\kappa$ lowers LangFlow's Gen-PPL with little change in within-sample entropy (\cref{fig:frontier}). On LM1B at 16 NFEs, $\kappa=0$ yields 46.8 at entropy 4.39, compared with 32.3 at 4.39 for $\kappa=1.25$; on OpenWebText, the corresponding values are 27.8 at 5.58 and 18.5 at 5.56. Lowering native temperature also reduces perplexity, but with a much sharper impact on entropy and repetition (\cref{tab:matched}).

\begin{table}[htbp]\centering\small\setlength{\tabcolsep}{5pt}
\caption{\textbf{Temperature controls} (LangFlow, 256 fresh-seed samples). Gen-PPL, within-sample entropy, and Rep4; cross-sample measurements are reported separately at 1024 samples per set.}
\label{tab:matched}
\begin{tabular}{@{}llrrr@{}}\toprule
Dataset & Sampler & Gen-PPL & Entropy & Rep4 (\%) \\ \midrule
LM1B & Native, $T=1$ & 73.0 & 4.30 & 0.18 \\
LM1B & Native, $T=0.65$ & 28.0 & 4.04 & 1.00 \\
LM1B & CDLM-Solver, 32 NFEs & 29.5 & 4.39 & 0.03 \\
OpenWebText & Native, $T=1$ & 38.6 & 5.29 & 8.38 \\
OpenWebText & Native, $T=0.9$ & 16.7 & 4.76 & 18.53 \\
OpenWebText & CDLM-Solver, 32 NFEs & 17.4 & 5.56 & 4.33 \\
\bottomrule\end{tabular}\end{table}

\paragraph{Within each text.} For LangFlow-OpenWebText, ED falls from 0.821 / 0.822 for the initial 16/32-NFE recipe to 0.782 / 0.775 after tuning. In the initial recipe's surface-statistic decomposition, matching each statistic's spread to real text leaves ED at 0.77, whereas matching its mean reduces ED to 0.03. Much of that distance therefore reflects shifts in average surface statistics: the composition projection caps preferences amplified by early commitment, but does not restore those weakened by it.

\paragraph{Word statistics.} At 16 / 32 NFEs, words absent from the rebuilt LM1B lexicon account for 0.31 / 0.29\% of LangFlow output, compared with 0.72\% for real text. LangFlow uses 4438 / 4242 distinct content-word types over a matched budget of 13,468 content words, versus 6141 in real text, with content-word entropy 7.29 / 7.26 versus 8.28. On OpenWebText, the corresponding type counts are 10,173 / 10,057 versus 12,922 over 97,408 content words. These are corpus-level counts, distinct from the within-sample token-histogram entropy. Lexicon construction and scoring details appear in \cref{app:eval}.

\section{A preliminary test on Block-CDLM}
\label{app:block}

As a preliminary test of conditional generation, we apply CDLM-Solver to Block-CDLM~\citep{blockcdlm}, which generates 128-token texts from left to right in 8 blocks of 16 tokens by diffusing each block conditioned on the preceding clean text (OpenWebText subset). Its native sampler takes 128 Euler steps per block with rolling SC, which our evaluation harness reproduces token for token. We apply CDLM-Solver's LangFlow-OpenWebText recipe ($H=1$, $\kappa=0.75$, $T=0.8$, no draft) and re-measure the prior mean, composition records, and commitment window ($[-3.10,-2.25]$, shared across all 8 blocks).

The copy sets include tokens from the preceding blocks, and the composition records are collected from native sampling with rolling SC. Because this model uses self-conditioning with probability 0.5 during training, its draft-free reference sampler has a perplexity of 330.

\begin{table}[h]
\centering
\small
\setlength{\tabcolsep}{5pt}
\caption{\textbf{Block-CDLM} (256 samples). Evaluations are per block. Judge: Qwen3.6-27B, both orders, 128 pairs, our wins : native wins.}
\label{tab:block}
\begin{tabular}{@{}lccc@{}}
\toprule
& Gen-PPL @ entropy & rep.\ 4-grams & judge vs.\ native \\
\midrule
CDLM-Solver, 8 NFEs & \ppl{45.9}{4.14} & & \\
CDLM-Solver, 16 NFEs & \ppl{34.7}{4.17} & 0.6\% & 45:29 ($p=0.08$) \\
CDLM-Solver, 32 NFEs & \ppl{30.0}{4.18} & 0.7\% & \textbf{49:22} ($p=0.002$) \\
native, 128 steps & \ppl{43.1}{4.20} & 1.7\% & \\
native, 1024 steps & \ppl{25.5}{4.12} & 3.0\% & \\
real text & \ppl{25.5}{4.28} & 1.5\% & \\
\bottomrule
\end{tabular}
\end{table}

At 32 evaluations per block, the judge prefers CDLM-Solver to the 128-step native sampler by 49:22; the 16-NFE comparison is 45:29. Increasing the native sampler's step count continues to lower perplexity, but also lowers entropy and raises the repeated 4-gram rate to twice that of real text. Adding a draft to the few-step sampler raises perplexity to 160--225 at 16--32 NFEs, so we use the draft-free recipe in this test.

\section{Unselected samples}
\label{app:samples}
Each group shows the first sample from each sampler at seed 26470000. CDLM-Solver uses the configurations in \cref{tab:tunedconfig}. Within each model, all samplers start from the same initial noise. ``/'' marks sentence boundaries on LM1B and \P{} a document boundary on OpenWebText; the OpenWebText excerpts show the first 170 words. Native 16 steps is the released sampler with 16 steps on the authors' grid. LangFlow uses the corrected draft and the minimum span at 32 NFEs; FLM uses no draft. Characters that the tokenizer produces as broken byte sequences are shown as ``?''.

\paragraph{LangFlow-LM1B}
\begin{description}[leftmargin=0pt,font=\normalfont\itshape]
\item[native, 1024 steps:] {\small {with nhtsa, which said it is monitoring safety records following accidents that killed eight people in 2003. / he said : '' we were sitting next to a saleswoman who knocked on the hawk and decided to lift the apron so everything was hurt. / a full deal of agreement also emerged under elections. / the travel commission ' s report rankings 359 private rooms, the carrier segment, business sites and contract owners ' traffic and travel locations. / for now i ' m doing good... any by now. / the order was speculative, with both companies claiming they were trying to score the creative contenders by adding two or two}}
\item[native, 16 steps:] {\small {senators imos, which said it is monitoring catastrophic records containing devices harmful tracees, in 2003 where it had not been inspected by the products due to a salesover and brake on taxes, and decided to track the beverage constitution what was appropriate. / a full deal of jurisdiction also agreed under elections. / the travel organization ' s investor responsibilities will benefit finance rooms, the carrier segment, business sites and contract members ' operations and travel locations. / far as i ' m personally lucky... any by now. / the order was speculative, with both companies claiming they were unable to produce. / he was a student and married}}
\item[ours, 8 NFEs:] {\small {in the scheme, which will cost more than \pounds{}200, 000 to educate the residents.. '' / he had been told he didn ' t have a clue of what happened on the plane but declined to answer the truth about what went wrong. / the joint venture signed by the federal deposit finance corporation create one of america ' s largest commercial and commercial banking associations including providing transportation parts, lending products and services for automobile rail and freight customers. / long : i ' m doing it. / when contacted by the white house last week, mrs meier pointed out that they were unable to disclose the true details of her two children.}}
\item[ours, 16 NFEs:] {\small {for the scheme, which will cost more than \pounds{}200, 000, according to councillors. / '' it has always been argued we don ' t have a negative impact on people on the streets or not to drink at all, '' he said. / the bill, passed by the house of representatives representing some of the nation ' s largest banks and investment institutions, would regulate hedge funds, brokerages and mutual funds for individuals and commercial banks. / new york ( ap ) - u. s. stocks fell sharply friday in early trading as upbeat earnings reports reassured investors that they were ready to step up borrowing costs amid rising interest rates stemming}}
\item[ours, 32 NFEs:] {\small {for the scheme, which will cost more than \pounds{}200, 000, according to councillors. / '' it has always shown that we don ' t have a negative impact on our lives without ever being able to cope at all, '' he said. / a joint venture of jpmorgan chase \& co. is the nation ' s largest savings and casualty company, providing customized brokerage, brokerage and advisory services to individuals and institutional clients. / new york ( ap ) - u. s. stock futures fell for a second session as wall street brusheded expectations that banks are ready to step up borrowing costs by lowering interest rates to}}
\end{description}

\paragraph{FLM-LM1B}
\begin{description}[leftmargin=0pt,font=\normalfont\itshape]
\item[native, 1024 steps:] {\small {their lives are so easily drawn out. / he doesn ' t talk to quarterbacks, either, who built their entire solely on being the two - team though. / it also said the 2007 hits '' it ' s almost bush, '' '' no. 2, '' '' put another planet '' and '' must, '' '' cold case, '' also turned into one of this year ' s biggest hotcan categories. / red bull put its euros search operations into the french alps sector after fishermen put off drilling in the same region of the channel in october, and it added that staff in the area ' s hotels walked out.}}
\item[ours, 8 NFEs:] {\small {because they were so stupid, someone once said he couldn ' t mind? / 20 for republicans, who see their playoff woes being a two - team game. / it also features young women from songs i ' ve got talent, like '' no. 3, '' '' imagine my best '' and '' fearless, '' while neither case me '' seems yet also one of this year ' s biggest pop hit singles. / redbox see its expansion plans go into effect knowing that it may be seen offline in every second half of the day or show, but it could be released in the company ' s first three seasons.}}
\item[ours, 16 NFEs:] {\small {their next home game. / cowlin said he doesn ' t plan to disparwn williams, who was named a web site by the fox news team monday. let plenty of new young songs from songs i ' ve got back, like '' no. 3, '' '' imagine my best '' and '' fearless, down while just made me '' also are also one of this year ' s biggest chart hit singles. / toyota has put its expansion plans, despite the possibility that it may be taken off production in the second half of the decade in 2011, but it could be delayed in the company ' s first three quarters.}}
\item[ours, 32 NFEs:] {\small {notre ole assistant coach jim schaeaf said he wasn ' t going to keep coach joe ryan, who has been a head coach during the two - team game. / although underwood follows young women from '' i ' ve got you, like '' to your baby, when you get my best '' and '' er, '' '' cold case me '' fans are also one of this year ' s biggest chart hit singles. / as part of its expansion plans, apple announced today that it must be seen offline in the second half of the u. s, and it will be available in europe late in the first quarter of 2011.}}
\end{description}

\clearpage
\begingroup
\linespread{0.97}\selectfont
\paragraph{LangFlow-OpenWebText (first 170 words)}
\begin{description}[leftmargin=0pt,font=\normalfont\itshape]
\item[native, 1024 steps:] {\small {\P{} /L/A/2HL Defense: Defence/Toots Down: W/A/B Height: A/A \#3: 6'4'' Position: IPW/KHL Acquired Acquired, the 19th overall in the 2003 NHL Entry Draft, Pittsburgh Bruins 2-4 Was in the Draft \#35, the 5th overall in the 2007 NHL Draft Weight: 174 pound (64, 208 lbs, 2005) STATM: Haigno is one of the top prospects in the 2016 United States Entry Prospects. A freshman at Dartmouth, Haigno wasn't exactly finished to call up stock in the first round. After being a junior, Haigno showed the ability to play an aggressive role making it a rough year for the defensemen. With his OCHL in the mix, Haigno shows the ability to line up and push opposing forwards. In addition to his skating, he will only be called within his strength at the time, but won't have a question at the top level because of his ability to work half the puck off the ice. In the OCHL, Haigno shows the ability to play around the crease and fit toward opposing forward. However, with \dots}}
\item[native, 16 steps:] {\small {\P{} RI (O\#5) Schatler from the Asia Coast 2015 lanler, Hong ``FKIE'' Aseol Han ?jin``-ung Raeje ``K`` Sch Kyren A Schatler filled in to the UK Coast 2013 their team MAX and ended up defeating Tian in the Spring IUE, which set world record for the previous year. NOTE Since deep trade form at specific conbers, 2015 brings the crop of mid laner as fan- top role. Generally precise, ``StepRS'' A freshman at farming, ``Joni'' ran underdarr with a maker in the first season. He was a Th?rover. A cold motivation time was an experimental roster picking struggles to HuK for the team once he hosted the CLPOL in the semifinal of a Spring Series ByGL 1 tieout Coast. In medium trip to great summon, HuK's gameplay displayed strength at the time, but didn't have a significant impact as everyone was approaching. His both managed things at the same level and weren't playing the same with each other. Despite the rewards the two European both exposed, the composition powerhouse decided to \dots}}
\item[ours, 8 NFEs:] {\small {\P{} OLI/AFP/Getty Images Draftedman from the National Hockey League last season by Erik ``Vergi'' Larsson's Finland' Finnish Elite Team. Nick spelling: ``Vurgi Karlsson'' The 19th overall pick the 2011 Boston Bruins (USHL Entry Draft) made his professional debut in the National Hockey League, which saw him drafted in the 2013 draft. Video: https://www.facebook.com/radsson/photos/Haulssonholm started his rookie season as a ?EUR?Big Tener'' prospect. Prior to Sweden, he wasn't even picked up with a spot in the first round. He was a four-year Finn who showed great potential to become an NHL player and has had rough time in the playoffs where he didn't come into the lineup, and he took a step on his left foot to regain his muscle. In addition to his injury, Gustavkosstrom excelled on his strength during the season, but hasn't had a significant impact on the game either. He also struggled to reach the neutral zone and hasn't shown a goal at any position. With the Stanley Cup in place, however, and now only 24 years old, \dots}}
\item[ours, 16 NFEs:] {\small {\P{} IMADAN: (RW) Hitizenship: Right Wing Height: 6'11''1 (185 cm --- 180 lbs) Acquired: 4/5 Scouting: QMJHL Alexander Nylander was originally the 10th overall draft pick by the Edmonton Oilers in the 2015 Draft. He spent his rookie year in the National Hockey League, and was then drafted in the second round of the draft. During his junior year at Michigan State University, Nylander was one of the league's top defensive prospects. When he was selected to the Junior League at the University of Alberta, Canada, he wasn't quite ready to earn a spot in the collegiate ranks. Despite being a 19-year-old junior, Nylander had an impressive season while playing a strong role in the NCAA tournament. Although he played very poorly in the AHL, Nylander showed some improvement in the defensive zone. It's important to note that Nylander's game was improved throughout last season, but won't have any significant impact on his offensive production. He shows excellent mobility in the neutral zone but doesn't play very well against opposing players. \dots}}
\item[ours, 32 NFEs:] {\small {\P{} SKY, CANTSONARY Skoots --- Right-Wing Born: 6'3'' Toots: 5'1'' Shoots : 4 pounds Visionion : 10 points (20\%) Sevidier was drafted 13th-round pick by the Montreal Canadiens in the 2015 NHL Draft and spent his first season in the National Hockey League, before being originally selected in the second round of the draft. During his senior year at Northeastern University, Sevidier had a solid reputation as a two-way defenseman. Despite only being named to the national team at the 2014 Junior Championships, Sevidier wasn't quite able to find much success at his collegiate level. After being a 20-year-old prospect, Sevidier made the transition after playing a little bit during his sophomore year. Although he played fairly well in junior hockey, Sevidier found himself a bit more comfortable in his offensive zone. In addition to his size, Sevidier also has some great stride along the cycle, yet doesn't put too much pressure on the linemates. He has good positioning on certain areas, but won't perform very well against opposing lines. He \dots}}
\end{description}

\endgroup
\paragraph{FLM-OpenWebText (first 170 words)}
\begin{description}[leftmargin=0pt,font=\normalfont\itshape]
\item[native, 1024 steps:] {\small {\P{} knew football coach would be gone, he asked a friend to meet with some friends and support him. Instead, he turned it back to the whole staff made daily in his new club, including from very senior players. At least, football wasn't the target. His heart had been for so far too long, and it was very much open. His heart had been injured near home by his hand but he couldn't afford not to lose his mind again. I said then that technology was out of the bottle so like hitting the ball with a knife! Three days' sleep is runninging way through Jack's professional life. All of those distractions has actually helped him game. Right here in Toronto's Mayfair, was attacked from outside by a local sports club and had an ACL tattoo on his shoulder. He kept on winning. ``I keep fighting to make us lose a game,'' recalls explained. After losing his lost season days after winning the game, it was home in 2010. He immediately \dots}}
\item[ours, 8 NFEs:] {\small {\P{} good his club would be back, he wanted a high enough people to stick around and support him. Instead, he turned it back to the friends he made around in his new hometown, including from Estes and Ainsley, nephews' ``F*** me back'' --- he said, because it was very much. ``I had been living near home,'' but he hadn't been able to reach his dream again. He said then that he was one of the first few people their town to get a break. Some days' time is running out, but doesn't seem anymore. All of those time has actually brought him home. This, though he's only 19, was blindosted by a local hockey player and had an extra impact on his hands. He keeps on forever. ``I always tried to make us build a brand, don't know. But now because of the number of people, there's no doubt,'' he says to him after game. Now, it's working his side on the tournament. There were just eight women here when \dots}}
\item[ours, 16 NFEs:] {\small {\P{} knew his hours would be cut, he asked a high enough people to come around and support him. Eventually, he gave it back to the whole new staff, and his new manager, David, told me he would `love me.' ``He invited me back'' --- he says, and it was very much. ``I had been willing to look behind it, but I wasn't asked not to sign with the guy. I said then that I was one of the first few like so lucky to get a raise. But I'm here to party, I don't think so. All of those wanted me here.'' Early in Obama's May, Smith was approached from outside by a local TV player and had an eagle tattoo on his hands. He vowed to win. ``I just wanted to make us build a wall, don't have to wait. Because of the number of people, there's no limit.'' He said that before, only maybe anyone in the whole country was working his side on the floor. There were \dots}}
\item[ours, 32 NFEs:] {\small {\P{} knew his license would be read, he boarded a bus to stay with some food and hot water. Instead, he took it back to the Goldenide Hotel, where his new girlfriend was recovering from a birthday party. Once there, she couldn't find a bed again. ``Way too long ago,'' Nguyen says. ``I had been nowhere near home anyhow, but I hadn't been able to live with my family.'' And back then that number was felt more by family members like their best friend and oldest ones. ``But our house is running out. I don't know now. I didn't question.'' Back in Baldwin's business, Daniels was approached from outside by a local bar club and had an eviction tattoo on his hands. He kept on camera. ``I just wanted to make a living. Some things don't have that effect. But by the number of people, there's no limit.'' ``When there's nothing in the code, I'm just a little nervous,'' Nguyen says, when he had little if even major personal connection to \dots}}
\end{description}

\end{document}